\documentclass[a4paper,fleqn]{cas-sc}

\usepackage{graphicx}%
\usepackage{multirow}%
\usepackage{amsmath,amssymb,amsfonts}%
\usepackage{amsthm}%
\usepackage{mathrsfs}%
\usepackage[title]{appendix}%
\usepackage{xcolor}%
\usepackage{textcomp}%
\usepackage{manyfoot}%
\usepackage{booktabs}%
\usepackage{enumitem}
\usepackage{algorithm}%
\usepackage{algorithmicx}%
\usepackage{algpseudocode}%
\usepackage{listings}%
\usepackage{adjustbox}
\usepackage{subcaption}
\usepackage[section]{placeins}
\usepackage{lineno}

\usepackage[numbers,sort&compress]{natbib}

\def\tsc#1{\csdef{#1}{\textsc{\lowercase{#1}}\xspace}}
\tsc{WGM}
\tsc{QE}

\begin{document}
\let\WriteBookmarks\relax
\renewcommand{\floatpagefraction}{.6}
\renewcommand{\textfraction}{.07}
\setcounter{topnumber}{3}
\setcounter{totalnumber}{5}

\newif\ifblind
\blindfalse

\shorttitle{SLIM for Manufacturable Shape Optimization}

\ifblind
\shortauthors{Anonymous}
\else
\shortauthors{Y. Kwon and N. Kang}
\fi

\title [mode = title]{Spatially-Localized Implicit Manifold for Manufacturable Shape Optimization}  

\ifblind\else
\author[1,2]{Yongmin Kwon}
\ead{kymin1002@kaist.ac.kr}
\credit{Conceptualization, Data curation, Formal analysis, Investigation, Methodology, Resources, Software, Validation, Visualization, Writing -- original draft}

\author[2,3]{Namwoo Kang}
\cormark[1]
\ead{nwkang@kaist.ac.kr}
\credit{Project administration, Supervision, Investigation, Funding acquisition, Writing -- review \& editing}

\affiliation[1]{organization={Cho Chun Shik Graduate School of Mobility, Korea Advanced Institute of Science and Technology},
            addressline={193 Munji-ro, Yuseong-gu},
            city={Daejeon},
            postcode={34051},
            country={Republic of Korea}}

\affiliation[2]{organization={Narnia Labs},
            addressline={193 Munji-ro, Yuseong-gu},
            city={Daejeon},
            postcode={34051},
            country={Republic of Korea}}

\affiliation[3]{organization={Department of Mechanical Engineering, Korea Advanced Institute of Science and Technology},
            city={Daejeon},
            postcode={34141},
            country={Republic of Korea}}

\cortext[1]{Corresponding author.}
\fi

\begin{abstract}
Design for manufacturability requires manufacturing constraints early in design, but most generative design methods control a shape through a single global latent vector, which couples all regions.
This study presents a spatially-localized implicit manifold for manufacturable shape optimization. Latent vectors on a spatial grid are interpolated so that each region of the decoded signed distance field has its own design variables; the grid adds design freedom to a pretrained decoder without retraining, and the optimization changes the regions that require it.
Manufacturing rules, which are detected by non-differentiable geometric checks, are converted into interchangeable, differentiable penalty modules that act on the field directly or, through the implicit function theorem, on the extracted mesh, so that manufacturability and structural performance are optimized together by gradient descent.
The shape model is learned from jet-engine brackets generated without regard to manufacturing, few of which are machinable as they are. Explicit manufacturing guidance nevertheless steers this prior toward designs that are manufacturable by three-axis machining and keep their assembly interfaces, a form of semantic extrapolation beyond the training data; on 150 brackets, the latent grid raised the fraction of such designs from 50.0\% to 62.7\%.
Because the modules are independent of the shape prior, replacing them extends the framework to additive manufacturing, where the latent grid likewise increased the fraction of feasible designs with a largely reduced geometric support measure.
Finite element analysis and a tool-path simulation verified the designs, and a slicer confirmed the reduction of the support volume.
\end{abstract}


\maketitle

\section{Introduction} \label{sec1}

In concurrent engineering, designers develop a conceptual design that meets customer needs, and manufacturing engineers then revise it into a manufacturable design.
This practice is still common in industry, but it has several limitations: redesign cycles are long, the outcome depends on expert knowledge and experience, manual work introduces inconsistencies and errors, and manufacturing constraints are considered too late \cite{sohlenius1992concurrent,boothroyd2010product}.
This motivates methods that generate manufacturable designs directly.

Design for manufacturability (DfM) considers the production process from the early stages of product development to improve manufacturing efficiency, cost, and quality \cite{boothroyd2010product, fernandes2018modeling, lynch2020challenges, thompson2016design, gibson2020design}.
Each process has its own constraints, such as support structures in additive manufacturing (AM); for a bracket machined on a three-axis computer numerical control (CNC) machine, the key geometric factors are tool accessibility, the minimum cutter radius, and undercuts.

Unlike continuous quantities such as stress, tool accessibility is a discrete, set-based condition, which makes its sensitivity difficult to compute.
Penalty functions, Heaviside approximations, and density-based methods have been used to address this difficulty, but they often converge to local optima or leave constraints violated \cite{harzheim2006review,guo2014doing,langelaar2016topology}.

Generative artificial intelligence (AI) offers an alternative.
Generative adversarial networks (GANs), variational autoencoders (VAEs), and diffusion models learn design patterns from data and generate new designs without explicit gradient-based optimization of physical objectives \cite{goodfellow2014generative, kingma2013auto, ho2020denoising}.
Several studies have applied them to engineering design, either to generate structures that meet performance criteria or to predict manufacturability \cite{tezsezen2024ai, oh2019deep, wang2025mcgan, chan2021metaset, lee2023t}.
Generative DfM approaches learn design practice from data, explore many alternatives quickly, and, when optimized in a latent space, tend to yield feasible designs with smooth surfaces \cite{iyer2024pato, hertlein2021generative, regenwetter2022deep}.

For three-dimensional (3D) shapes, implicit neural representations (INRs) have become a widely used approach.
An INR defines a shape as a continuous field parameterized by a neural network.
It is independent of resolution and handles changes of topology naturally, which allows complex, high-quality 3D structures to be represented.

Two limitations remain.
First, few INR studies consider manufacturability; most focus on visual quality or reconstruction accuracy \cite{kwon2025three,sun2024recent,tran2024shapeformer,liu2023meshdiffusion, chou2023diffusion}.
Second, the control mechanism of generative models does not match the local nature of manufacturing constraints.
A generative model usually maps a single global latent vector to the whole geometry, so a change of the vector affects the entire shape.
This is useful for exploring overall forms but makes it difficult to modify one region without affecting others.
DfM constraints such as undercuts, thin walls, and overhangs, in contrast, arise in particular regions of a part and must be resolved there.
A latent representation with more design variables, distributed over space, is therefore needed, with sufficient design freedom to accommodate the manufacturing constraints at hand. The term ``spatially-localized'' refers to this structure, in which every design variable is tied to a position in space.
Grids of local latent codes have been used to reconstruct detailed objects and scenes \cite{jiang2020local, chabra2020deep, peng2020convolutional}, whereas manufacturing-aware design methods operate on density fields, explicit meshes, or global latent spaces.
What is missing is a representation that keeps the learned shape prior and the topological flexibility of an implicit model and still allows manufacturing violations to be corrected region by region by gradient-based optimization.

This study introduces the spatially-localized implicit manifold (SLIM) to fill this gap.
Its contributions are the following:

\begin{enumerate}[label=\textbf{\arabic*)}]
    \item \textbf{Latent code as a spatial variable:}
    Instead of one latent vector per shape, SLIM treats the latent code as a field over space, defined on a regular grid and interpolated trilinearly. An auto-decoder trained with one global code per shape is reused without retraining. The grid is initialized with the code of the input shape, so the optimization starts exactly from the input design, and different regions can then be changed differently (Section~\ref{sec:latent_grid}). The grid thereby multiplies the number of design variables within the learned shape space (from 128 to 3,456 and 16,000 in this study) without retraining the decoder and without a measurable increase of the cost per iteration; experiments with matched numbers of variables indicate that this added design freedom is the main source of the gains (Section~\ref{sec:ablation}).
    \item \textbf{Manufacturing knowledge as explicit, interchangeable modules:}
    Each manufacturing rule is implemented as a detection module and a differentiable penalty. Undercut and tool-collision penalties act directly on the signed distance field (SDF), and mesh-based penalties reach the latent grid through the implicit function theorem (IFT) (Sections~\ref{sec:mfg_losses} and~\ref{sec:deepmesh}).
    \item \textbf{A feasibility-oriented optimization procedure:}
    Staged constraints, a learning-rate floor while violations remain, a volume budget, feasibility-first selection, and a short repair phase return a manufacturable design whenever a feasible iterate is found (Section~\ref{sec:procedure}).
    \item \textbf{Statistical evaluation and process transfer:}
    SLIM is compared with a baseline that uses a single latent vector on 150 randomly sampled brackets, with paired statistical tests and finite element (FE) analysis of all designs, with ablations that match the number of design variables, and is transferred to AM by replacing the modules and the objective and adapting a few procedure settings (Section~\ref{sec4}).
\end{enumerate}

SLIM combines two kinds of knowledge that are usually held by different people: knowledge of plausible shapes, which is learned from data and stored in the implicit manifold, and process knowledge, which is written explicitly as modules that can be inspected, parameterized for a given tool or machine, and replaced when the process changes.
The latent grid links the two by mapping each violation to the latent vectors of the affected region.
The main study targets three-axis CNC machining, whose undercut, tool-access, and thickness constraints are geometrically heterogeneous; AM serves as a secondary study.

\section{Related Works}\label{sec2}
\subsection{Generative Models and Latent Space Optimization}

VAEs and GANs learn shape representations by compressing high-dimensional data into low-dimensional latent spaces \cite{kingma2013auto, goodfellow2014generative}.
Diffusion models generate high-quality shapes through progressive noise removal \cite{ho2020denoising,song2020denoising, chou2023diffusion}.
When the learned latent space is used for design, its vectors serve as design variables.
Latent space optimization has been successful for one- and two-dimensional (2D) problems \cite{oh2019deep, wang2025mcgan, lee2023t, kim2022deep, chan2021metaset, chitturi2023capturing, jang2022generative, rosset2023interactive, regenwetter2022deep, kang2025generative}.
Topology optimization (TO) results and metamaterial structures on structured 2D meshes resemble images \cite{oh2019deep, chan2021metaset, lee2023t}, so existing convolutional neural network (CNN) architectures can be used directly.
Physically meaningful parts, however, are 3D.

In 3D, the choice of representation matters \cite{regenwetter2022deep,park2019deepsdf, kwon2025three}: voxels are memory-intensive and blocky at coarse resolutions \cite{maturana2015voxnet}, point clouds carry no connectivity and cannot produce watertight surfaces \cite{qi2017pointnet,qi2017pointnet++}, and meshes handle changes of topology poorly \cite{huang2021arapreg}.

Implicit representations avoid these problems but have one fundamental limitation: iso-surface extraction by Marching Cubes is not differentiable \cite{lorensen1998marching}.
Because of its discrete case table, gradients cannot be propagated from the mesh vertices, or from FE results and surrogate models evaluated on the mesh, back to the SDF network.
Most 3D studies have therefore relied on gradient-free optimization \cite{abbas2023deepmorpher, durasov2021debosh, kwon2025three}.

DeepMesh \cite{guillard2024deepmesh} removed this limitation by applying the IFT in the backward pass, so that gradients flow from mesh vertices to the parameters of the implicit field.

\subsection{Implicit Neural Representations and Local Latent Codes}

An INR represents a 3D shape as a continuous function $F_\theta: \mathbb{R}^3 \to \mathbb{R}$, and the shape $\mathcal{S}$ is the zero-level set of this function \cite{park2019deepsdf, chen2019learning,mildenhall2021nerf}:

\begin{equation}
\mathcal{S} = \{\textbf{x} \in \mathbb{R}^3 : F_\theta(\textbf{x}) = 0\}
\end{equation}

where $\theta$ denotes the network parameters.
DeepSDF \cite{park2019deepsdf} conditions the network on a per-shape latent code and trains codes and network jointly as an auto-decoder, which makes the latent space a natural design space for latent space optimization.

Two lines of improvement are relevant to this study.
The first concerns the regularity of the learned field.
Because the gradient of a signed distance function has unit norm, the Eikonal loss \cite{gropp2020implicit} penalizes deviations of $\|\nabla F_\theta\|$ from one:

\begin{equation}
\mathcal{L}_{\text{Eikonal}} = \mathbb{E}_{\textbf{x}} \left[ \left( \| \nabla F_\theta(\textbf{x}) \| - 1 \right)^2 \right]
\label{eq:eik}
\end{equation}

To make the decoder smooth with respect to its inputs, including the latent code, a Lipschitz regularization \cite{liu2022learning} normalizes the weight matrix $W_i$ of each linear layer, with input $\textbf{u}$ and output $\textbf{y}$, with a trainable bound $k_i$:

\begin{equation}
\textbf{y} = \text{ReLU}(\hat{W}_{i}\textbf{u} + \textbf{b}_{i}), \quad \hat{W}_{i} = \text{normalization}(W_{i}, \ln(1 + e^{k_{i}}))
\label{eqn:lip}
\end{equation}

and minimizes the product of the bounds, which upper-bounds the Lipschitz constant of the network:

\begin{equation}
\mathcal{L}_{\text{Lipschitz}} = \prod_{l=1}^{L} \ln(1 + e^{k_{l}})
\label{eqn:lip_loss}
\end{equation}

where $L$ is the number of decoder layers.
This bound is central to SLIM: it limits how much the decoded field can change when the latent input changes, which is what keeps the field well behaved when the latent code varies in space.

The second line concerns locality.
A single global code tends to reconstruct overly smooth surfaces and scales poorly to large or detailed scenes.
Local Implicit Grids \cite{jiang2020local} and Deep Local Shapes \cite{chabra2020deep} therefore store latent codes on a regular grid of local patches, and Convolutional Occupancy Networks \cite{peng2020convolutional} produce spatially varying features with a convolutional encoder and interpolate them at query points.
Their purpose, however, is reconstruction: the decoders are trained with local codes on patches of many shapes, and the codes are fitted to one observed instance at a time, without an engineering objective or constraint.
SLIM differs in three respects: it uses a decoder trained only with global codes, extends it to a spatially varying code without retraining, and uses this code as the design variables of an optimization under manufacturing constraints and a performance objective.
Applying spatially varying codes to a decoder trained only with global codes has four practical advantages over these local representations.
First, no retraining and no patch-level training data are needed: the decoder of an existing global model is reused as it is, which matters for engineering datasets of a few thousand shapes such as the 2,138 brackets used here.
Second, the optimization starts exactly from the input design, because a grid whose vectors all equal the code of the input shape reproduces that shape; a local representation would first have to be fitted to it.
Third, every grid vector remains a code of a whole bracket rather than of a local patch, so each vector moves in the latent space of whole shapes on which the decoder was trained.
Fourth, the number of design variables can be chosen after training, by the resolution of the grid, without a measurable increase of the cost per iteration.
The price is that the decoder is evaluated with spatially varying codes, that is, outside its training regime; the validity of the resulting fields is therefore measured in Section~\ref{sec:validity}.

\subsection{Design for Manufacturability}

DfM refers to designing components that satisfy the requirements of a specific manufacturing process \cite{sohlenius1992concurrent, liu2016survey,boothroyd2010product}.
Computational approaches that modify part geometry to satisfy them have been reviewed in \cite{liu2016survey}.
For casting, a virtual thermal diffusion problem has been used to impose castability conditions, such as the absence of undercuts and cavities along the withdrawal or milling directions \cite{li2018topology}.
For 2.5D machining, feature-fitting algorithms have been integrated into level-set TO \cite{liu20153d}.
For multi-axis machining, tool accessibility maps identify unreachable regions and modify the optimization sensitivities so that such regions do not form \cite{ranjan2017integration, mirzendehdel2020topology}, and multi-axis constraints have been compared within TO \cite{wang2023comparison}.
For AM, neural surrogate models have been used to predict the maximum shear strain and thus the risk of cracking \cite{iyer2024pato}, and overhang constraints keep downward-facing surfaces self-supporting so that sacrificial support is reduced or avoided \cite{gaynor2016topology, langelaar2016topology}.

These TO methods share three limitations.
First, they operate on a fixed grid of voxels or finite elements, so the boundaries are jagged, and obtaining a computer-aided design (CAD) model requires costly and error-prone post-processing such as smoothing or surface reconstruction \cite{kim2022matlab}.
Second, high resolution and smooth surfaces require dense meshes, which increase the cost of FE analysis sharply \cite{shin2023topology}.
Third, constraints such as undercut elimination are often enforced by global filters or projections that act on the entire design domain, which can degrade the structural performance or the convergence \cite{shin2023topology}.

Deep generative models have also been combined with DfM.
One approach constrains the data representation so that generated designs have no overhangs \cite{kim2024deep}, and another integrates manufacturability into the loss of a probabilistic TO framework \cite{bekbolat2025diffusion}; both embed DfM in the generation rather than checking it afterwards.
For metamaterials, performance regressors and manufacturability discriminators have been connected to the latent space of a VAE, which is then optimized with the non-dominated sorting genetic algorithm II \cite{wang2024manufacturability, deb2002fast}.
A latent diffusion model combined with a VAE has also been biased toward manufacturable designs through physical and geometric losses, without modeling manufacturability explicitly \cite{lutheran2025latent}.

Learning-based methods have also been applied to machining.
DeepMill \cite{zhong2025deepmill} predicts cutter accessibility and occlusion with a neural network instead of a costly geometric analysis.
Such predictors evaluate manufacturability but do not modify the shape; they are complementary to SLIM, whose detection modules could be replaced by learned predictors of this kind.

\subsection{Research Gap}
\label{sec:gap}

Table~\ref{tab:gap} summarizes the approaches discussed above with respect to the requirements of this study.
SLIM addresses these requirements together, with a learned implicit shape prior, region-wise control of that prior, and explicit manufacturing rules within one gradient-based optimization. Its central element is the spatial partition of a global latent code, which supplies the design freedom that a single latent vector lacks while every variable remains a code of the pretrained shape model.

\begin{table}[pos=htbp]
\caption{Comparison of related approaches with respect to the requirements of this study. \checkmark: supported; $\circ$: partially supported; --: not supported.}
\label{tab:gap}
\renewcommand{\arraystretch}{1.2}
\centering
\begin{adjustbox}{max width=\textwidth}
\begin{tabular}{@{}lccccc@{}}
\toprule
Approach & Learned shape prior & Region-wise control & Explicit DfM rules & Topology change & Smooth surface \\
\midrule
TO with manufacturing constraints \cite{gaynor2016topology, langelaar2016topology, mirzendehdel2020topology} & -- & \checkmark & \checkmark & \checkmark & -- \\
Generative design with DfM \cite{wang2024manufacturability, lutheran2025latent, kim2024deep} & \checkmark & -- & $\circ$ & \checkmark & $\circ$ \\
Local latent representations \cite{jiang2020local, chabra2020deep, peng2020convolutional} & \checkmark & \checkmark & -- & \checkmark & \checkmark \\
Differentiable mesh extraction \cite{guillard2024deepmesh} & \checkmark & -- & -- & \checkmark & \checkmark \\
Learned accessibility prediction \cite{zhong2025deepmill} & -- & -- & $\circ$ & -- & -- \\
SLIM (this work) & \checkmark & \checkmark & \checkmark & \checkmark & \checkmark \\
\bottomrule
\end{tabular}
\end{adjustbox}
\end{table}

\section{Methodology}\label{sec3}

\begin{figure}[pos=htbp]
    \centerline{\includegraphics[width=1.0\textwidth]{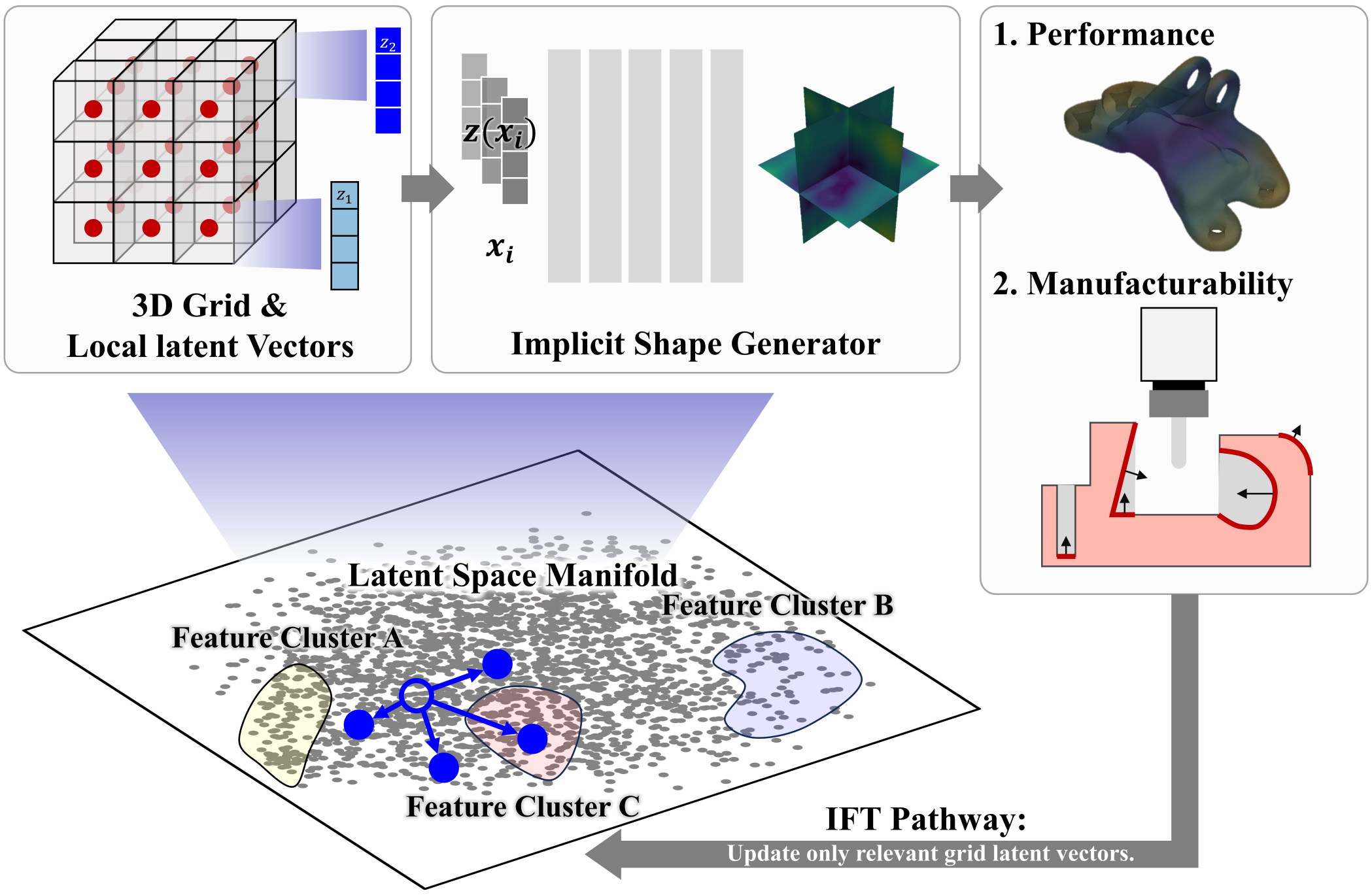}}
    \caption{Overview of SLIM. A grid of local latent vectors is decoded by a pretrained implicit shape generator into an SDF. The extracted mesh and the SDF are evaluated by the performance surrogate and the manufacturing modules, and the gradients are propagated back to the latent vectors of the affected cells, through the IFT for the mesh-based terms}
    \label{fig:overall_framework}
\end{figure}

An overview of SLIM is shown in Figure~\ref{fig:overall_framework}.
A grid of local latent vectors is decoded by a pretrained implicit shape generator into an SDF, from which a surface mesh is extracted.
The mesh and the SDF are evaluated by a performance surrogate and by manufacturing modules, and the resulting penalties are propagated back to the latent grid.

\subsection{Spatially-Localized Latent Grid}
\label{sec:latent_grid}

\begin{figure}[pos=htbp]
    \makebox[\textwidth][c]{                
                \begin{subfigure}{0.5\textwidth}
                    \includegraphics[width=\textwidth]{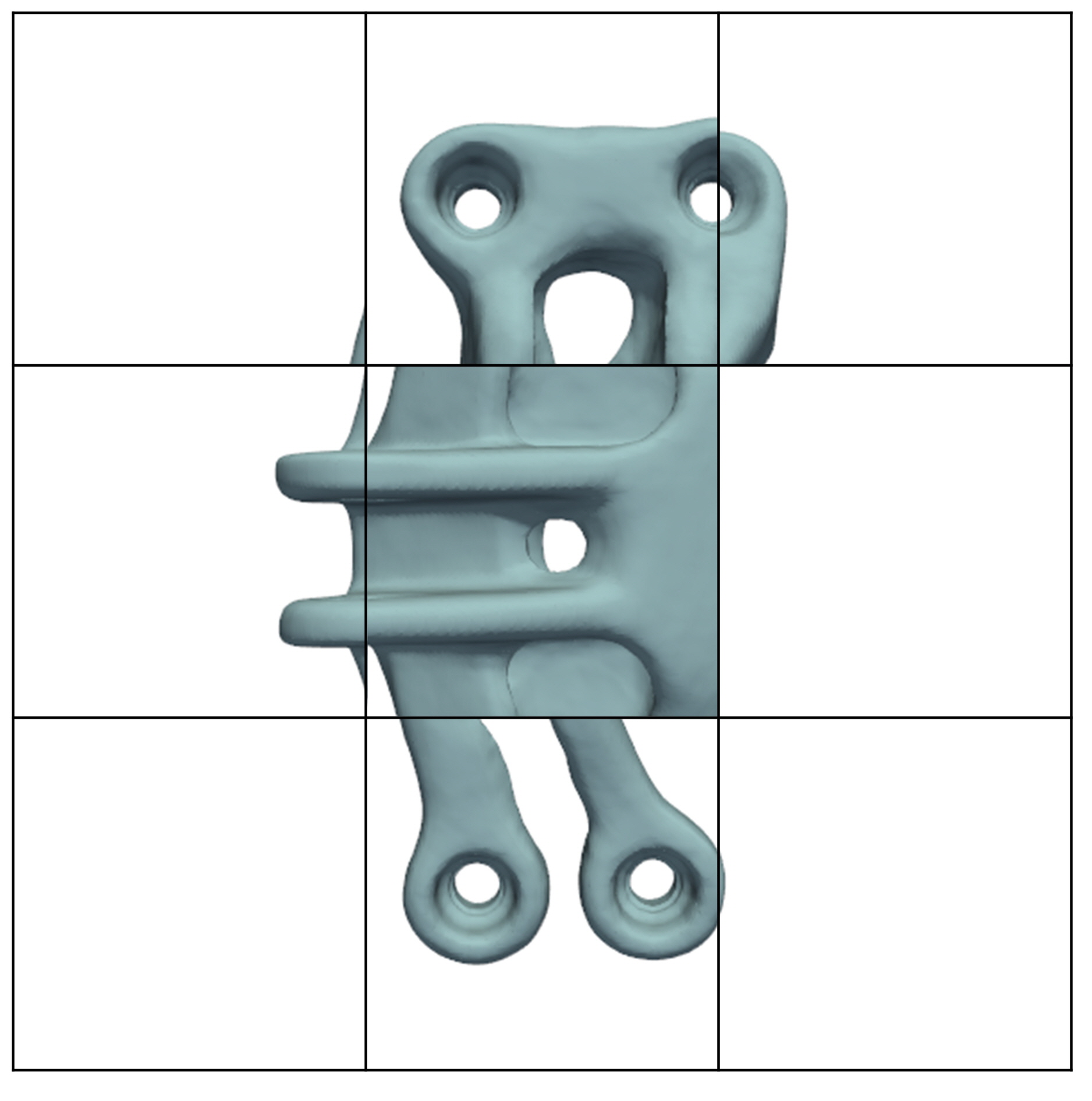}
                    \caption{Discontinuities at boundaries from spatially joining explicit representations}
                    \label{fig:spatial_partition_exp}
                \end{subfigure}
                
                \begin{subfigure}{0.5\textwidth}
                    \includegraphics[width=\textwidth]{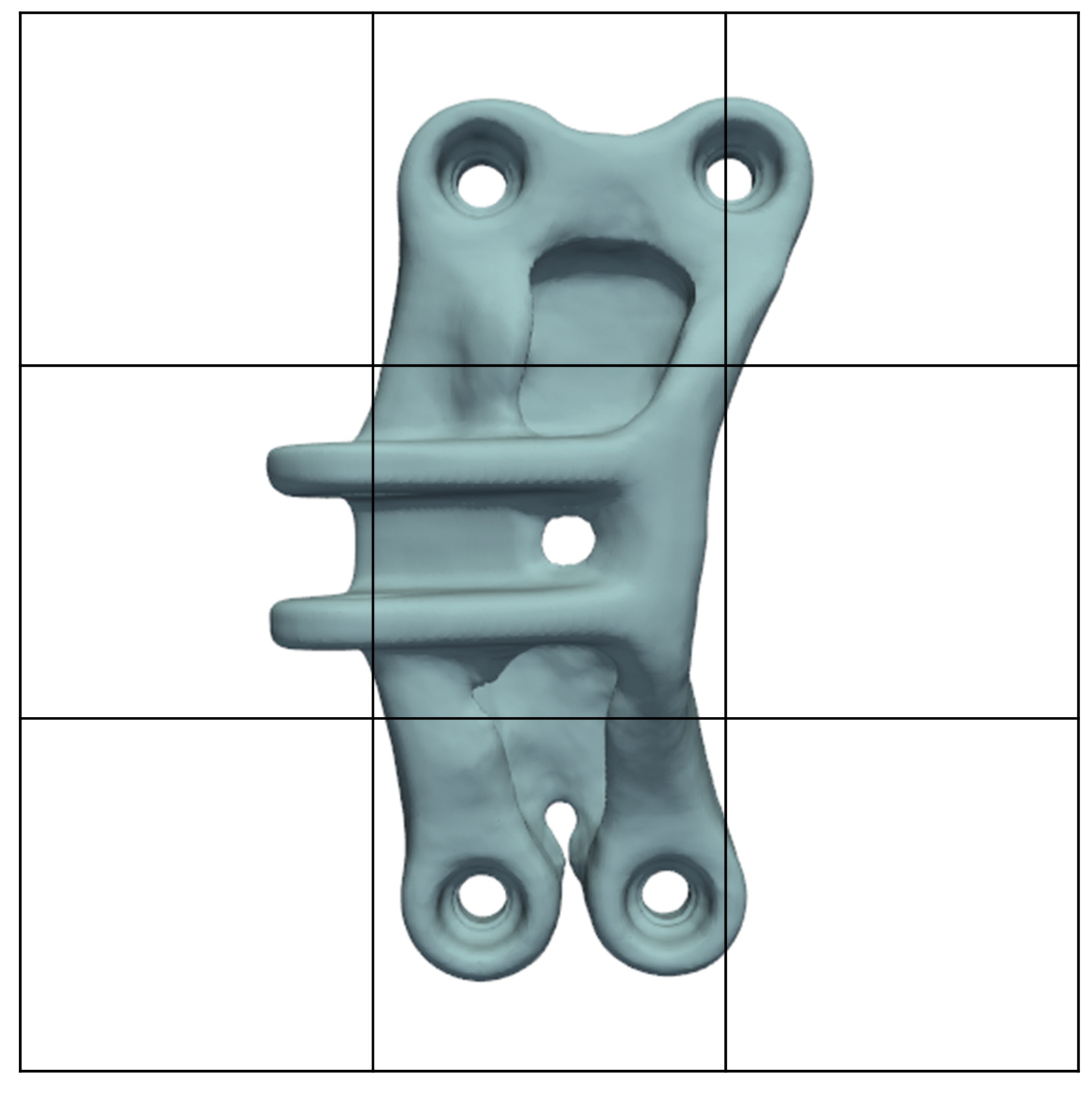}
                    \caption{Continuity at boundaries from spatially interpolating implicit representations}
                    \label{fig:spatial_partition_imp}
                \end{subfigure}}
    \caption{Spatial partition of the latent code. (a) Joining surfaces generated separately for each region leaves discontinuities at the partition boundaries. (b) Interpolating the latent code of an implicit representation keeps the field, and thus the surface, continuous across the boundaries}
    \label{fig:model_arch}
\end{figure}

In an explicit generative representation $\textbf{x} = f(\textbf{z}; \theta)$, a single latent vector $\textbf{z}$ determines all surface coordinates at once, so that partitioning the output to control a region separately produces discontinuities at the partition boundaries (Figure~\ref{fig:spatial_partition_exp}).
In an implicit representation, the shape is the zero-level set $\{\textbf{x} \in \mathbb{R}^3 \mid F(\textbf{x},\textbf{z}; \theta) = 0\}$ of an SDF approximated by a neural network, and the query coordinate $\textbf{x}$ and the latent code $\textbf{z}$ enter the network as separate inputs.
The latent code can therefore be made a function of space, $\textbf{z}(\textbf{x})$, without modifying the network, and the field remains continuous as long as $\textbf{z}(\textbf{x})$ is continuous (Figure~\ref{fig:spatial_partition_imp}).

SLIM defines $\textbf{z}(\textbf{x})$ on a regular grid.
The decoder operates in a normalized cube $[-1,1]^3$, which contains every shape of the dataset after a fixed affine transformation; the grid is aligned with this cube and is therefore the same for all shapes.
A grid of resolution $G$ (denoted $Grid=G$) has $G$ vertices along each axis, and a latent vector $\textbf{z}_j \in \mathbb{R}^{128}$ is assigned to each of the $G^3$ vertices, giving $128\,G^3$ design variables: 128 for $Grid=1$, 3,456 for $Grid=3$, and 16,000 for $Grid=5$.
For a query point $\textbf{x}$, the latent vector is obtained by trilinear interpolation of the vertex vectors of the cell containing $\textbf{x}$:

\begin{equation}
\mathbf{z}(\mathbf{x}) = \sum_{k=1}^{8} w_k(\mathbf{x}) \, \mathbf{z}_k
\label{eq:trilinear}
\end{equation}

where $\mathbf{z}_k$ denotes the latent vector at the $k$-th vertex of the cell, and $w_k(\mathbf{x}) \in [0, 1]$ are the trilinear weights with $\sum_{k=1}^{8} w_k(\mathbf{x}) = 1$.
The latent field is continuous across cell boundaries and trilinear within each cell; its spatial derivatives can be discontinuous across cell faces.
$Grid=1$ corresponds to a single latent vector for the whole domain and is the baseline of this study.

All grid vectors are initialized with the latent code that the auto-decoder learned for the input shape, $\textbf{z}_j = \textbf{z}^{\text{shape}}$ for all $j$.
The initial latent field is therefore constant, and the initial decoded geometry is exactly the reconstruction of the input design.

\subsection{Implicit Shape Generator}
\label{sec:generator}

\begin{figure}[pos=htbp]
    \makebox[\textwidth][c]{                
                \begin{subfigure}{0.5\textwidth}
                    \includegraphics[width=\textwidth]{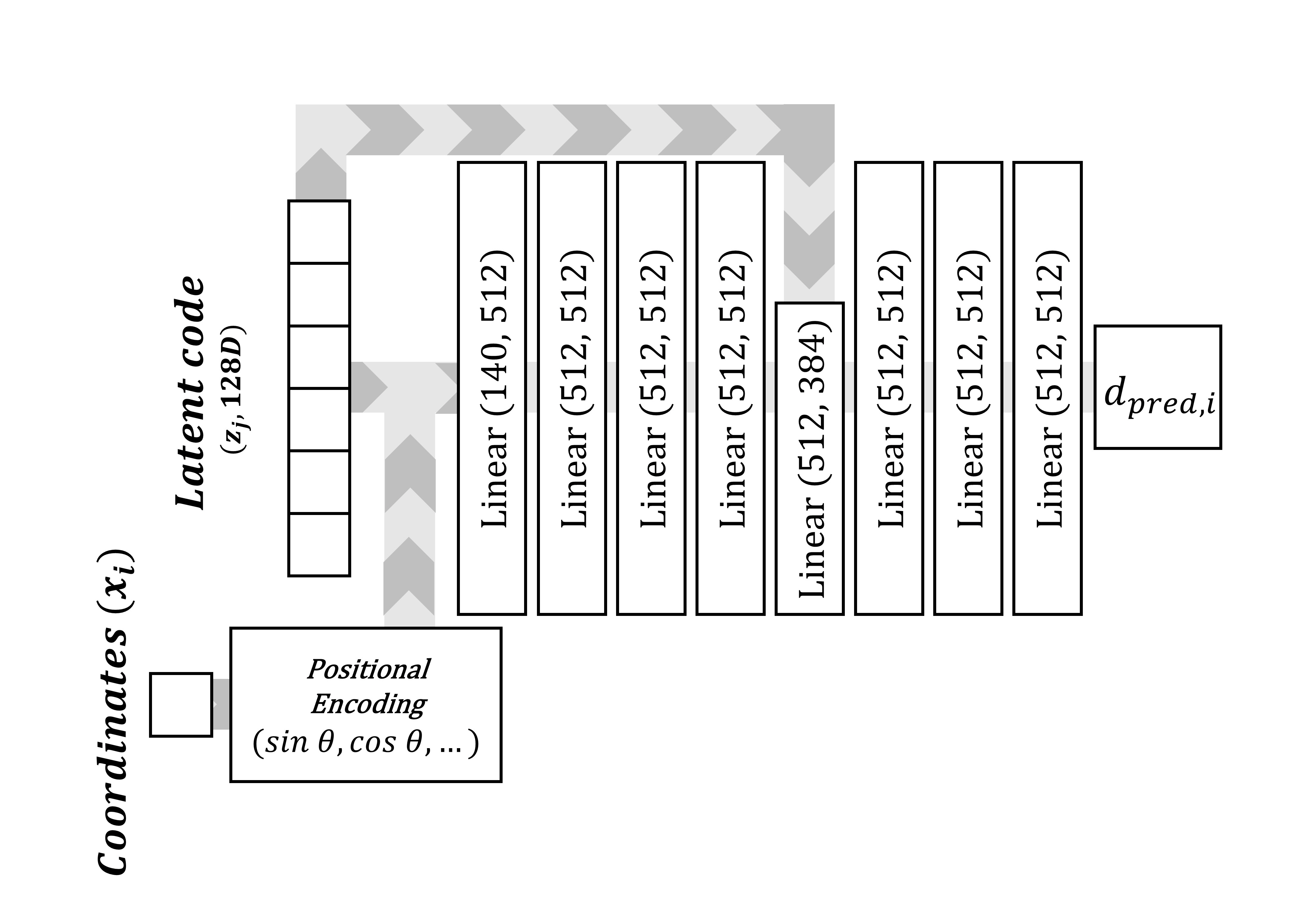}
                    \caption{Training with one global code per shape}
                    \label{fig:ad_t}
                \end{subfigure}
                
                \begin{subfigure}{0.5\textwidth}
                    \includegraphics[width=\textwidth]{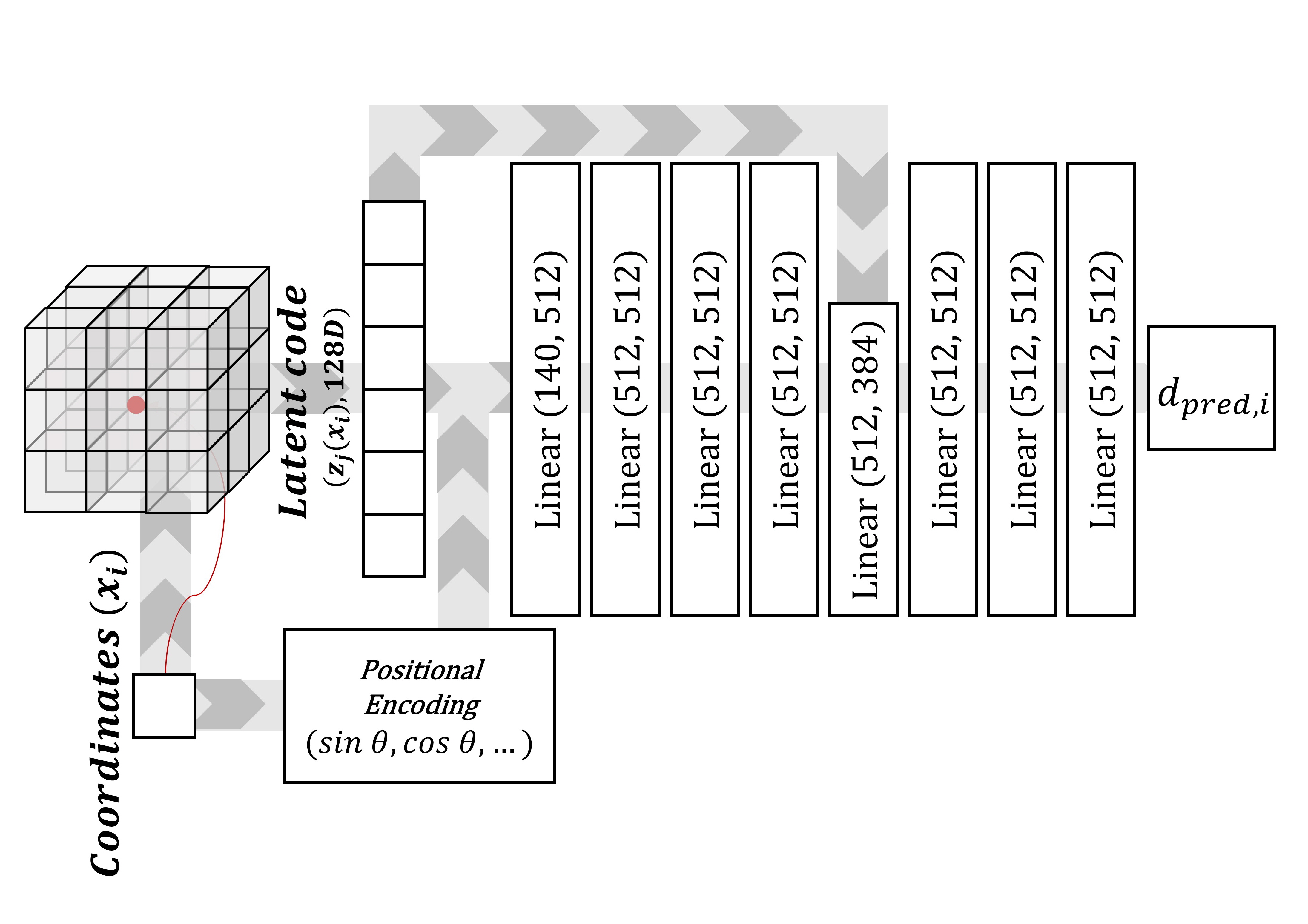}
                    \caption{Optimization with a spatially varying code}
                    \label{fig:ad_i}
                \end{subfigure}}
    \caption{Auto-decoder. (a) During training, each shape has one global latent code, which is optimized together with the decoder. (b) During optimization, the decoder is fixed and evaluated at each query point with the latent code interpolated from the grid}
    \label{fig:ad}
\end{figure}

The generator is an auto-decoder \cite{park2019deepsdf, kwon2025three,morita2024vehiclesdf}, which suits engineering data sets of limited size and keeps the latent space low-dimensional.
It is trained with one global latent code per shape (Figure~\ref{fig:ad_t}) and used with the spatially varying field of Eq.~(\ref{eq:trilinear}) during optimization (Figure~\ref{fig:ad_i}).
The decoder is a multilayer perceptron with 8 layers of 512 units and a positional encoding of the input coordinates with 2 frequencies; the latent dimension is 128.
It is trained on the 2,138 shapes of the DeepJEB dataset (Section~\ref{dataset}), with 8,192 SDF samples per shape, for 2,000 epochs, using \textit{Adam} with learning rates of $10^{-3}$ for the network and $10^{-4}$ for the latent codes and a plateau scheduler (factor 0.8, patience 30).
The samples are drawn near the surface: in each iteration, 4,096 points outside and 4,096 points inside the shape are taken from a pool of surface points perturbed by isotropic Gaussian noise (standard deviation 0.07 in the normalized cube $[-1,1]^3$, about 7\,mm).
Four losses are used.
The clamped SDF loss is the reconstruction objective:

\begin{equation}
\mathcal{L}_{\text{clamped}} = \frac{1}{N} \sum_{i=1}^{N} \begin{cases}
|d_{\text{pred},i} - d_{\text{gt},i}| & \text{if } -\tau_{\text{c}} < d_{\text{gt},i} < \tau_{\text{c}} \\
\tau_{\text{c}} - \min(d_{\text{pred},i}, \tau_{\text{c}}) & \text{if } d_{\text{gt},i} \geq \tau_{\text{c}} \\
\max(d_{\text{pred},i}, -\tau_{\text{c}}) + \tau_{\text{c}} & \text{if } d_{\text{gt},i} \leq -\tau_{\text{c}}
\end{cases}
\label{eqn:clamped}
\end{equation}

where $d_{\text{pred}}$ and $d_{\text{gt}}$ are the predicted and true SDF values and $\tau_{\text{c}}=0.1$ (about 10\,mm in physical units) concentrates the reconstruction effort near the surface.
The Eikonal loss (Eq.~\ref{eq:eik}) keeps the gradient norm close to one, the Lipschitz loss (Eq.~\ref{eqn:lip_loss}) bounds the sensitivity of the decoder to its inputs, and the latent regularization

\begin{equation}
\mathcal{L}_{\text{latent}} = \frac{1}{N_{\text{s}}} \sum_{s=1}^{N_{\text{s}}} \|\mathbf{z}^{(s)}\|_2
\label{eqn:lat}
\end{equation}

over the $N_{\text{s}}$ shape codes $\mathbf{z}^{(s)}$ keeps the codes compact around the origin.
The trained auto-decoder reconstructs the dataset with a mean Chamfer distance of $5.061 \times 10^{-5}$ (median $4.525 \times 10^{-5}$), measured in the normalized cube.

\paragraph{Coordinates and units.}
The meshes extracted from the decoder are mapped from the normalized cube to physical coordinates by a fixed affine transformation (a uniform scale of 102.7 and a translation) that is shared by all shapes.
In physical coordinates, the brackets have the size of the original jet-engine bracket (e.g., approximately $179 \times 107 \times 65$\,mm for the first sample), and all manufacturing parameters below are given in millimeters in this frame.
SDF values returned by the decoder are converted to millimeters with the same scale factor.

\subsection{Manufacturing Modules for CNC Machining}
\label{sec:mfg_losses}

Each manufacturing rule is implemented as a module with two parts.
A \emph{detection} part, which may be non-differentiable (e.g., ray casting), identifies the violations on the current geometry and determines what should change.
A \emph{penalty} part converts this decision into a differentiable loss.
Two kinds of penalties are used.
SDF-point penalties prescribe the sign of the SDF at sample points in space; they depend on the latent grid directly through $F(\textbf{p}, \textbf{z}(\textbf{p}))$ and require no mesh.
Vertex penalties prescribe target positions for mesh vertices; their gradients are transferred to the latent grid through the IFT (Section~\ref{sec:deepmesh}).
In both cases the detection results are recomputed at every iteration and treated as constants within it.
Because a penalty cannot anticipate how the detection will change, the procedure includes safeguards against oscillating masks.

The target process is three-axis CNC machining with two setups, from $+z$ and from $-z$.
Undercut is a visibility condition along the machining axis; tool accessibility is a non-local volumetric condition between the tool and possibly distant parts of the geometry; axial thickness is a distance condition along the machining axis.
The bolt seats and the clevis bore are assumed to be finished in separate operations.
Their boundary-condition regions, within three times the hole radius of the bolt and clevis axes, are therefore excluded from all modules, and the gradients of their vertices are set to zero.
Because the latent vectors are shared between neighboring regions, this exclusion alone does not fix the geometry of these regions (ablation in Section~\ref{sec:interface}).
The interfaces are therefore preserved explicitly by a term that penalizes the deviation of the field from its initial values near the interfaces,
\begin{equation}
\mathcal{L}_{\text{if}} = \frac{1}{|\mathcal{P}_{\text{if}}|} \sum_{\textbf{p} \in \mathcal{P}_{\text{if}}} \big( F(\textbf{p}) - F_0(\textbf{p}) \big)^2 ,
\label{eq:cnc_if}
\end{equation}
where $F_0$ is the initial field and $\mathcal{P}_{\text{if}}$ are points on the initial surface within $r_{\text{c}} + 12$\,mm of the clevis bore axis and within $r_{\text{b}} + 8$\,mm of the bolt axes ($r_{\text{c}}$ and $r_{\text{b}}$ are the bore and bolt-hole radii; at most 4,000 surface points), offset by 0, $\pm 1$, and $\pm 2$\,mm along the surface normal.
This is an SDF-point penalty and restricts the search to designs whose interfaces stay close to the initial ones.

\subsubsection{Undercut Module}
\label{sec:undercut}

\begin{figure}[pos=htbp]
    \centering
    \begin{subfigure}[t]{0.32\textwidth}\centering\includegraphics[width=\textwidth]{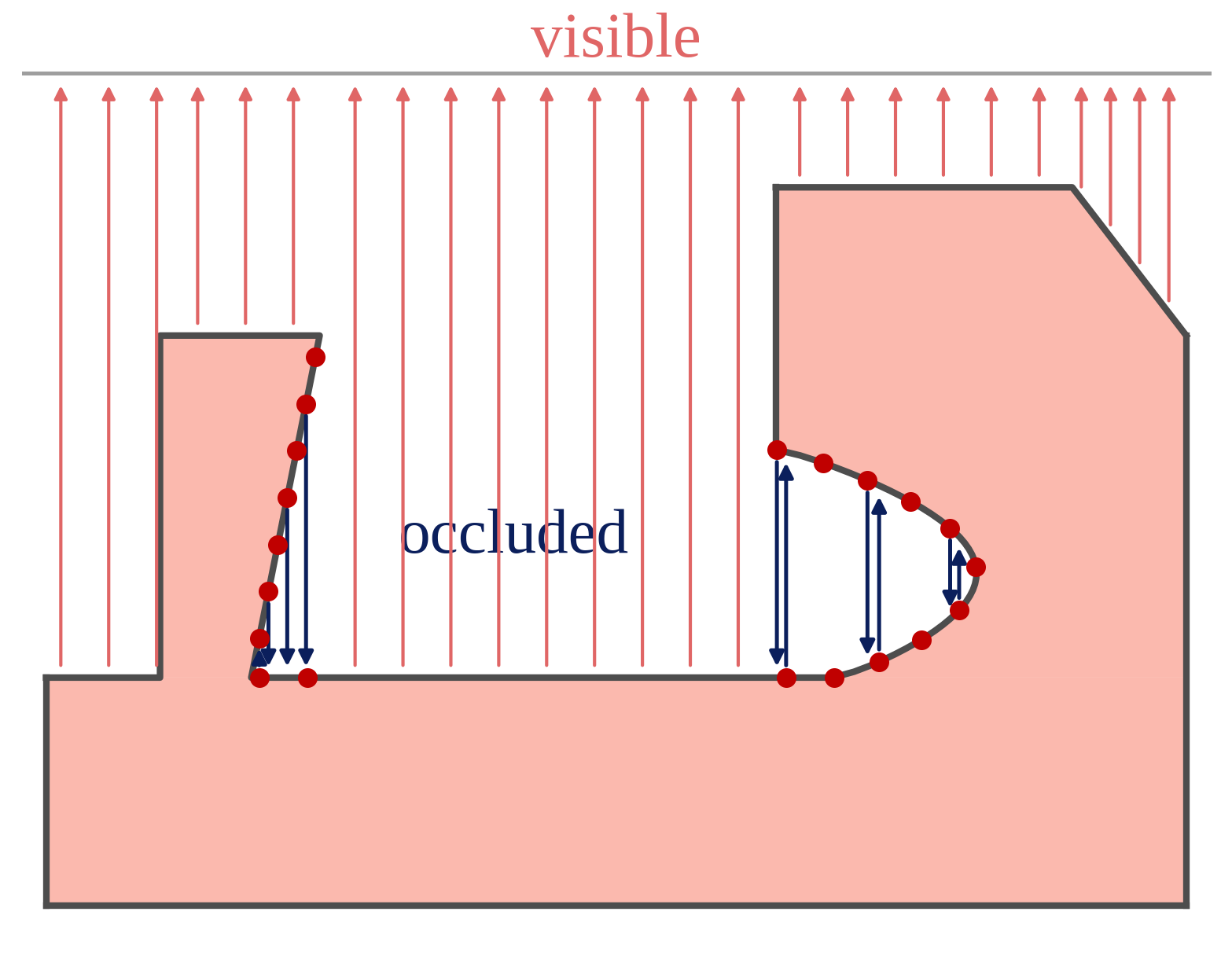}\caption{Visibility test along $\pm z$}\label{fig:uc_a}\end{subfigure}\hfill
    \begin{subfigure}[t]{0.32\textwidth}\centering\includegraphics[width=\textwidth]{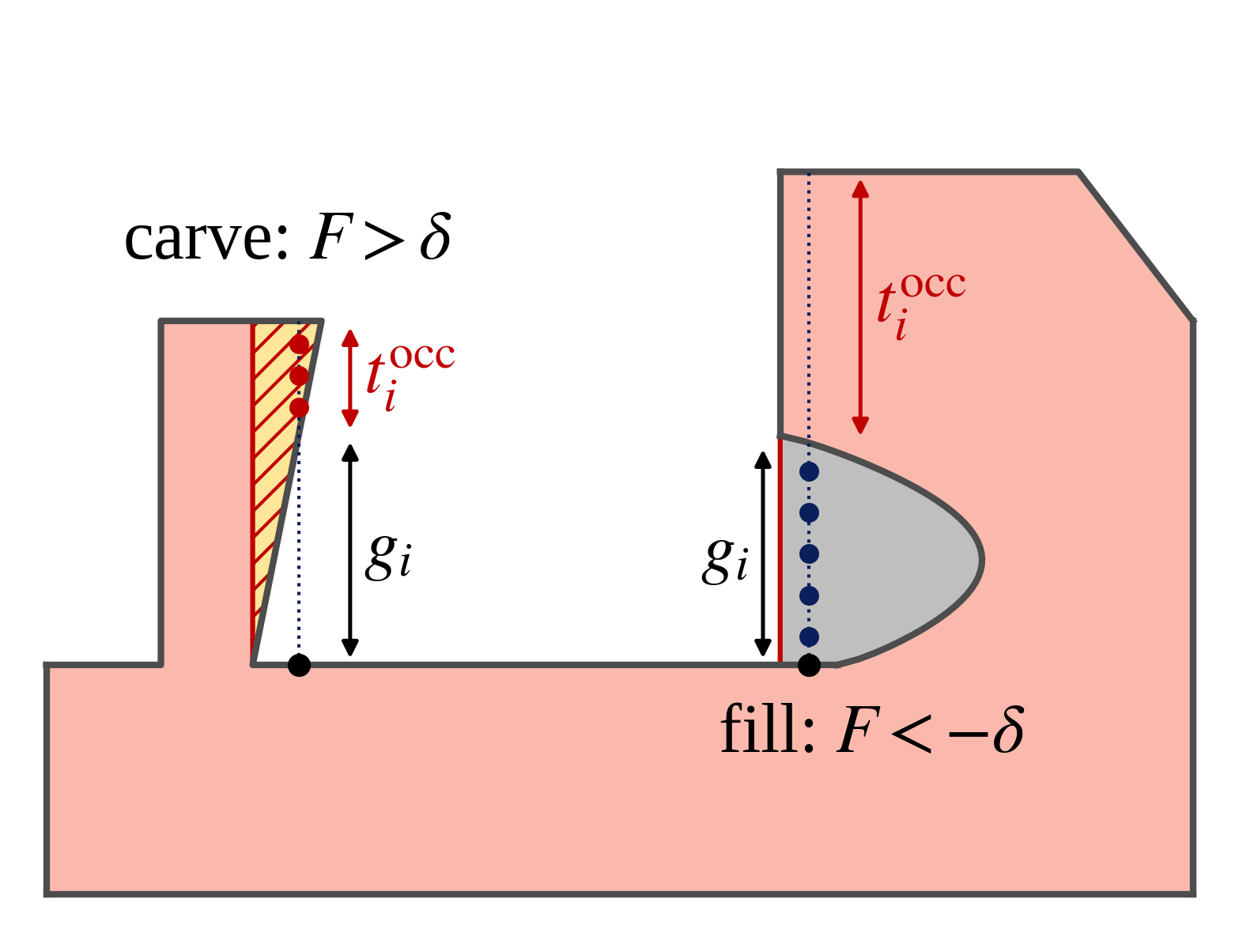}\caption{Fill ($g_i \leq t^{\text{occ}}_i$) or carve ($g_i > t^{\text{occ}}_i$)}\label{fig:uc_b}\end{subfigure}\hfill
    \begin{subfigure}[t]{0.32\textwidth}\centering\includegraphics[width=\textwidth]{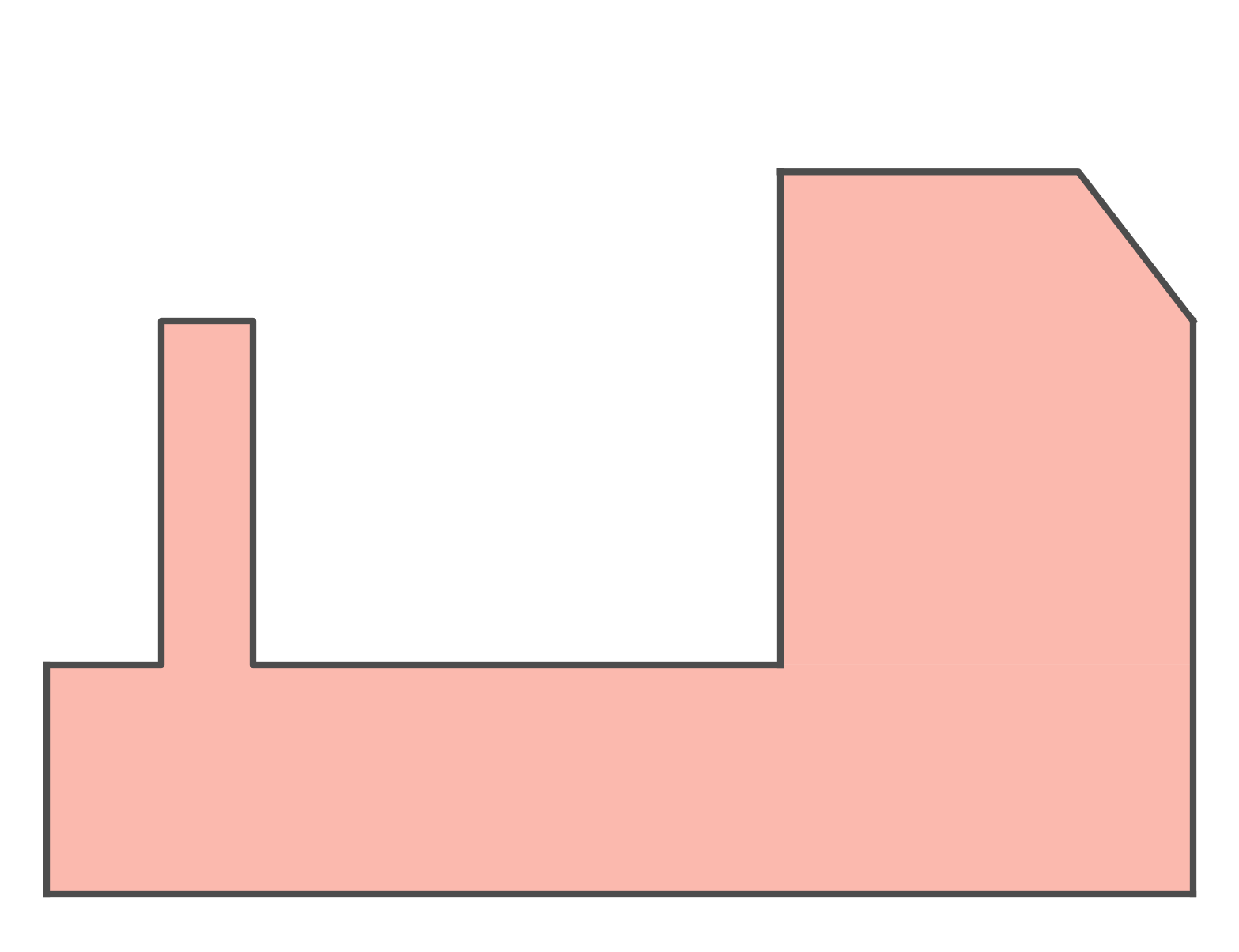}\caption{Geometry without undercuts}\label{fig:uc_c}\end{subfigure}
    \caption{Undercut module in a vertical cross-section. (a) A ray is cast from each surface vertex along the machining direction that the vertex faces; vertices whose rays hit the part are undercuts (red dots). (b) For an undercut vertex (black dot), the gap $g_i$ along its ray is compared with the thickness $t^{\text{occ}}_i$ of the occluding material: the gap is filled ($F < -\delta$ at the sample points on the ray, gray) if $g_i \leq t^{\text{occ}}_i$, and the occluder is carved ($F > \delta$ at the sample points inside it, hatched) otherwise. (c) Resulting geometry without undercuts.}
    \label{fig:undercut_module}
\end{figure}

\textbf{Detection.}
Let $\textbf{v}_i$ be a mesh vertex with unit outward normal $\textbf{n}_i$.
Figure~\ref{fig:undercut_module} illustrates the module.
A vertex with $(\textbf{n}_i)_z > \epsilon_z$ faces the $+z$ setup; a ray is cast from $\textbf{v}_i + \eta(\textbf{n}_i + \hat{\textbf{z}})$ in the $+\hat{\textbf{z}}$ direction, and the vertex is an undercut if the ray hits the part.
Down-facing vertices are tested in the same way with $-\hat{\textbf{z}}$, and near-vertical vertices ($|(\textbf{n}_i)_z| \le \epsilon_z$) are undercuts if they are occluded in both directions.
The rays start at the vertex itself and extend over the whole part, with a small offset $\eta = 0.2$\,mm that avoids self-intersection; $\epsilon_z = 0.02$.

\textbf{Penalty.}
For an undercut vertex with machining direction $\textbf{d} \in \{+\hat{\textbf{z}}, -\hat{\textbf{z}}\}$, two further ray casts give the gap $g_i$ between the vertex and the occluding material and the thickness $t^{\text{occ}}_i$ of the occluding material.
The undercut can be removed either by filling the gap, which adds a volume proportional to $g_i$, or by carving the occluder, which removes a volume proportional to $t^{\text{occ}}_i$, and the cheaper option is chosen:
if $g_i \le t^{\text{occ}}_i$, points $\textbf{p}$ are sampled on the segment $[\textbf{v}_i, \textbf{v}_i + g_i\textbf{d}]$ with spacing 0.8\,mm and the SDF is required to be negative there (fill, set $\mathcal{P}_{\text{fill}}$); otherwise points are sampled inside the occluder and the SDF is required to be positive (carve, set $\mathcal{P}_{\text{carve}}$).
With $F$ in millimeters and a margin $\delta = 0.5$\,mm on the SDF,

\begin{equation}
\mathcal{L}_{\text{undercut}} = \frac{1}{|\mathcal{P}|} \Big( \sum_{\textbf{p} \in \mathcal{P}_{\text{fill}}} \text{ReLU}\big(F(\textbf{p}) + \delta\big)^2 + \sum_{\textbf{p} \in \mathcal{P}_{\text{carve}}} \text{ReLU}\big(\delta - F(\textbf{p})\big)^2 \Big)
\label{eq:undercut_loss}
\end{equation}

where $\mathcal{P} = \mathcal{P}_{\text{fill}} \cup \mathcal{P}_{\text{carve}}$; the choice between the two sets is made by comparing $g_i$ with $t^{\text{occ}}_i$ as defined above, and neither quantity enters the loss itself.
It cannot create a new occlusion along the same ray, because the segment it fills or carves becomes either solid or empty along the whole machining direction.
It can, however, create new downward- or upward-facing surfaces elsewhere, which are detected and treated at the next iteration.

\subsubsection{Tool Accessibility Module}
\label{sec:tool}

\begin{figure}[pos=htbp]
    \centering
    \begin{subfigure}[t]{0.32\textwidth}\centering\includegraphics[width=\textwidth]{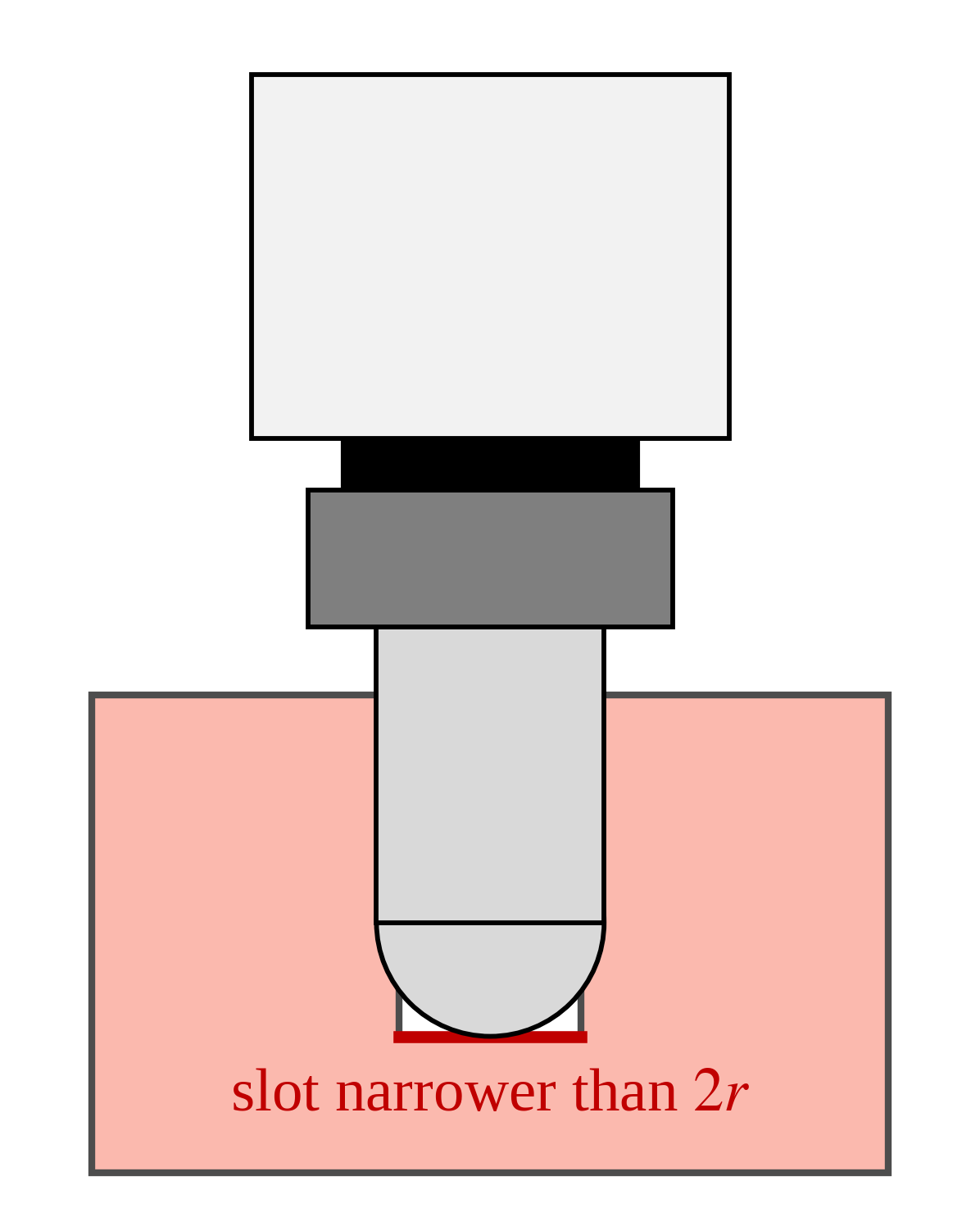}\caption{Ball-end mill and a narrow slot}\end{subfigure}\hfill
    \begin{subfigure}[t]{0.27\textwidth}\centering\includegraphics[width=\textwidth]{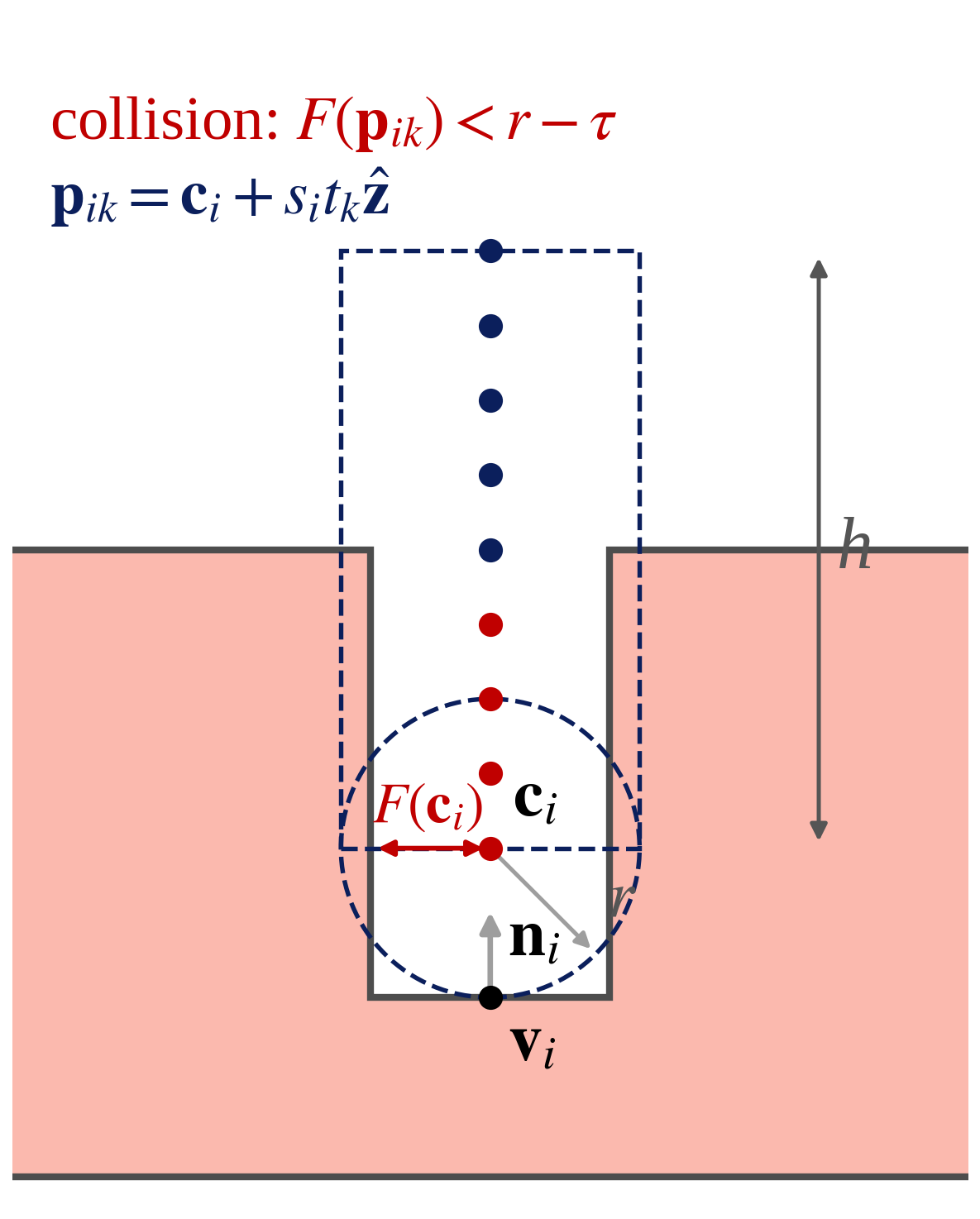}\caption{Collision test on the SDF}\end{subfigure}\hfill
    \begin{subfigure}[t]{0.27\textwidth}\centering\includegraphics[width=\textwidth]{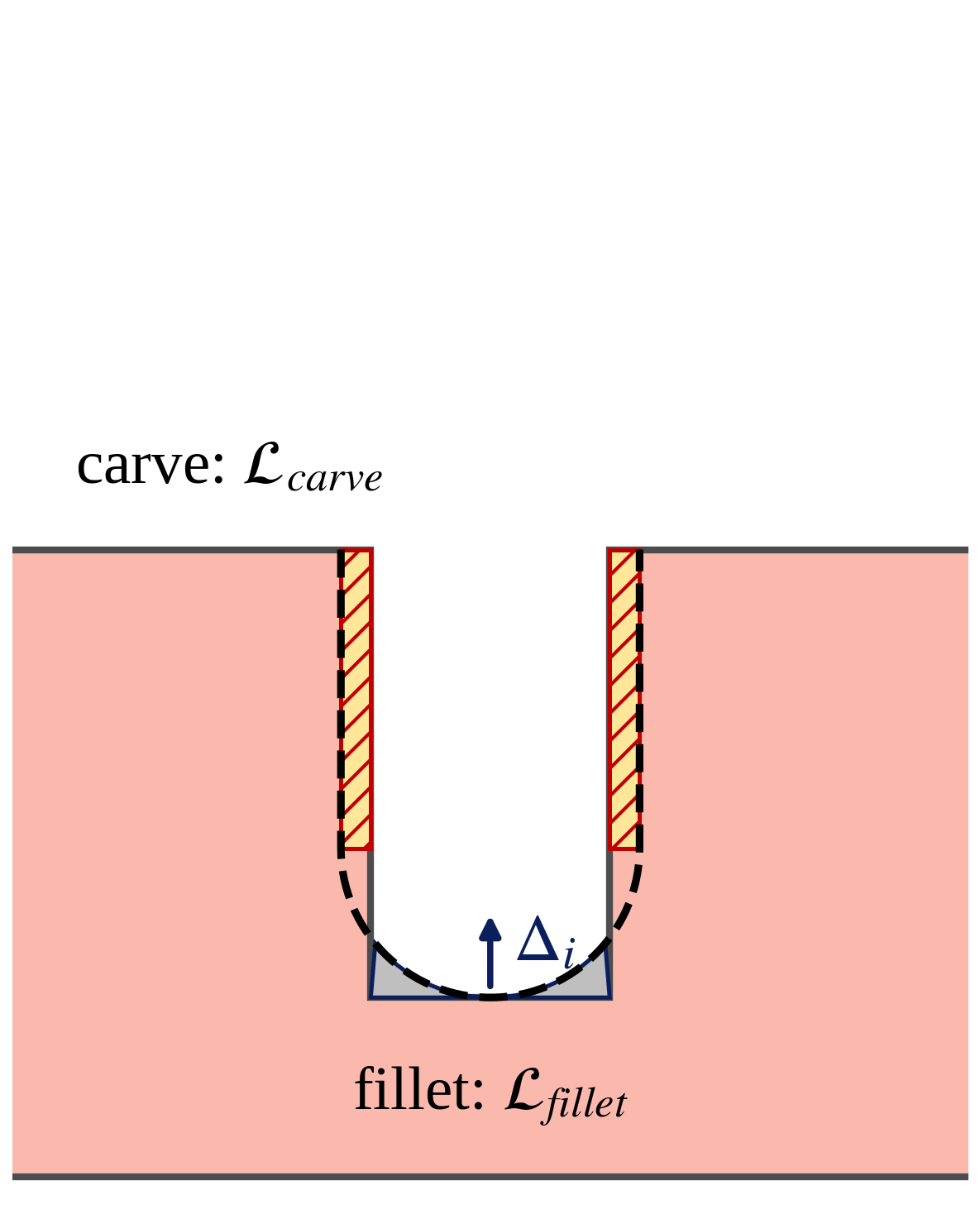}\caption{Carve and fillet}\end{subfigure}
    \caption{Tool accessibility module in a vertical cross-section. (a) A ball-end mill of radius $r$ cannot reach the bottom of a slot narrower than $2r$. (b) For a vertex $\mathbf{v}_i$, the ball center $\mathbf{c}_i = \mathbf{v}_i + r\mathbf{n}_i$ and points $\mathbf{p}_{ik}$ on the tool axis up to the shank length $h$ are tested against the SDF; points with $F(\mathbf{p}_{ik}) < r - \tau_{\text{tool}}$ collide (red). (c) Material that blocks the shank is carved (hatched, $\mathcal{L}_{\text{carve}}$), and the concave region that the ball cannot reach is filled by moving the vertex outward by the deficit $\Delta_i$ (gray, $\mathcal{L}_{\text{fillet}}$); the dashed line is the resulting tool-accessible profile.}
    \label{fig:tool_module}
\end{figure}

\textbf{Detection.}
The tool is a ball-end mill with radius $r$ and a cylindrical shank of the same radius and length $h$ along the machining axis (Figure~\ref{fig:tool_module}).
For each vertex that is not an undercut, the ball center is placed at $\textbf{c}_i = \textbf{v}_i + r\,\textbf{n}_i$, and points $\textbf{p}_{ik} = \textbf{c}_i + s_i a_k \hat{\textbf{z}}$ are sampled along the tool axis for $a_k \in \{0, r/2, r, \dots, h\}$, where $s_i = +1$ for the $+z$ setup and $-1$ for the $-z$ setup.
The tool collides with the part at $\textbf{p}_{ik}$ if

\begin{equation}
F(\textbf{p}_{ik}) < r - \tau_{\text{tool}}
\label{eq:tool_collision}
\end{equation}

i.e., if the part comes closer to the tool axis than the tool radius.
The setup is the one the vertex faces; for near-vertical walls ($|(\textbf{n}_i)_z| \le 0.1$), which can be machined from either side, the setup with fewer collisions is used.
The tolerance $\tau_{\text{tool}} = \max(0.1r, 0.25\,\text{mm})$ is chosen above the approximation error of the SDF network near the surface, which is of the order of 0.1\,mm, so that the check does not report collisions caused by network noise.
Collisions within $r + 3$\,mm of a boundary-condition region are ignored, since these regions are finished separately.
A vertex violates tool accessibility if any of its axis points collides.
For speed, detection evaluates $F$ by trilinear interpolation of the $128^3$ SDF grid already computed for mesh extraction, whose spacing is about 1.6\,mm in physical units.
The 1\,mm tool radius and the 0.25\,mm tolerance are therefore resolved only through this interpolation; the resulting decisions are compared with an independent tool-path simulation (Section~\ref{sec:cam}).

\textbf{Penalty.}
Collisions are of two kinds.
A collision of the shank ($a_k > 0$) means that material blocks the tool path above the surface; it is removed by carving with an SDF-point penalty that pushes the material out of the tool volume:

\begin{equation}
\mathcal{L}_{\text{carve}} = \frac{1}{|\mathcal{P}_{\text{shank}}|} \sum_{\textbf{p} \in \mathcal{P}_{\text{shank}}} \text{ReLU}\big(r - F(\textbf{p})\big)^2
\label{eq:carve_loss}
\end{equation}

where the network is re-evaluated at the colliding points so that the gradient reaches the latent grid.
A collision of the ball itself ($a_k = 0$) means that the surface has a concave region narrower than the tool, i.e., a corner that the ball cannot reach.
Carving such regions would deepen them; instead, the vertex is moved outward by the deficit $\Delta_i = r - F(\textbf{c}_i)$, which rounds the concave corner in the way a fillet of radius $r$ would:

\begin{equation}
\mathcal{L}_{\text{fillet}} = \sum_{i \in \mathcal{V}_{\text{tip}}} \big\| \textbf{v}_i - (\bar{\textbf{v}}_i + \Delta_i \textbf{n}_i) \big\|_2^2
\label{eq:fillet_loss}
\end{equation}

where $\bar{\textbf{v}}_i$ is the current position treated as a constant.
The tool accessibility loss is $\mathcal{L}_{\text{tool}} = \lambda_{\text{carve}} \mathcal{L}_{\text{carve}} + \mathcal{L}_{\text{fillet}}$ with $\lambda_{\text{carve}}=0.1$, which balances the two terms that are measured on different sets (SDF points and vertices).
The formulation extends to other tool shapes by replacing the constant radius with a radius profile $r(a)$ along the axis.

\subsubsection{Axial Thickness Module}
\label{sec:thickness}

\begin{figure}[pos=htbp]
    \centering
    \begin{subfigure}[t]{0.32\textwidth}\centering\includegraphics[width=\textwidth]{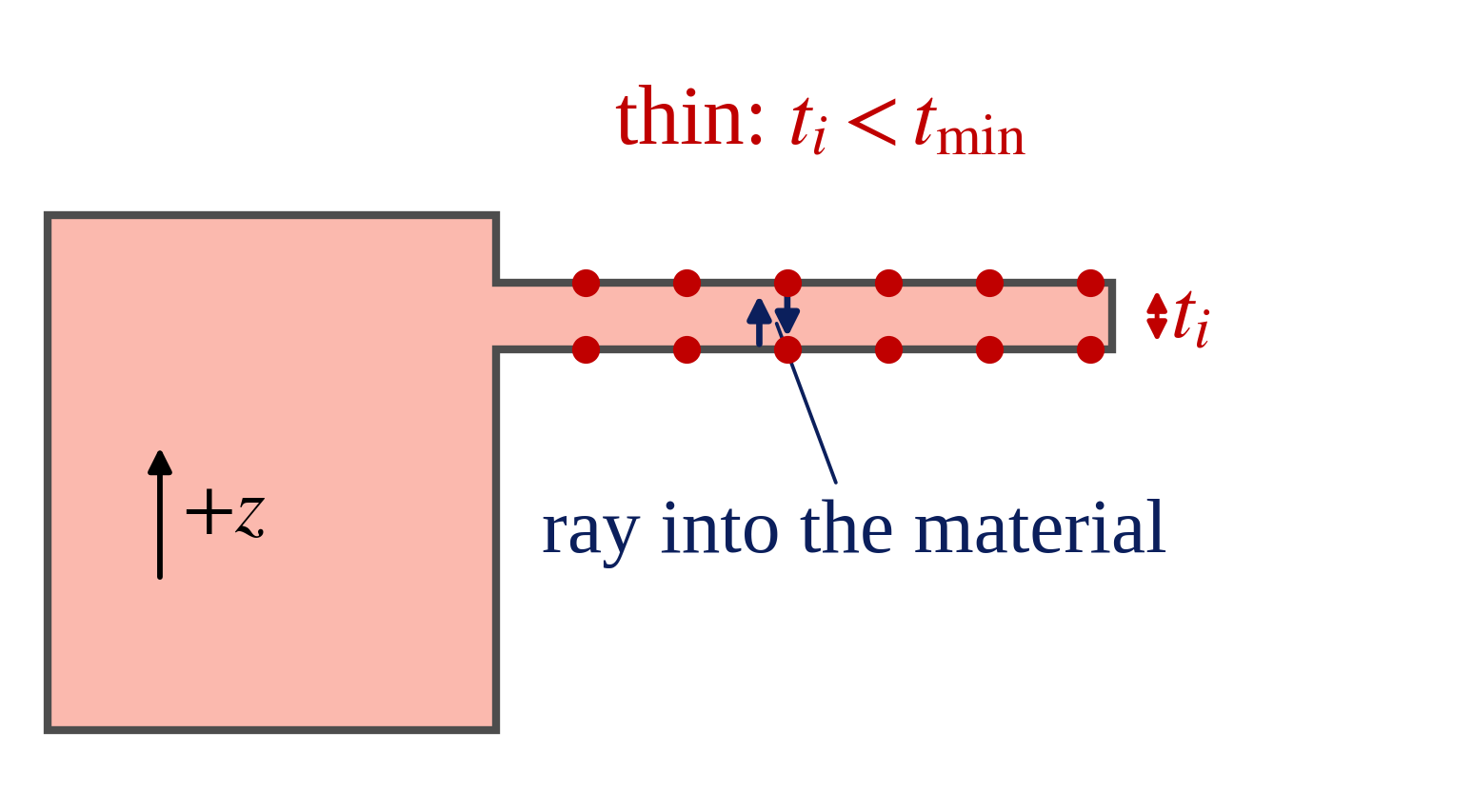}\caption{Thickness along the machining axis}\label{fig:thick1}\end{subfigure}\hfill
    \begin{subfigure}[t]{0.32\textwidth}\centering\includegraphics[width=\textwidth]{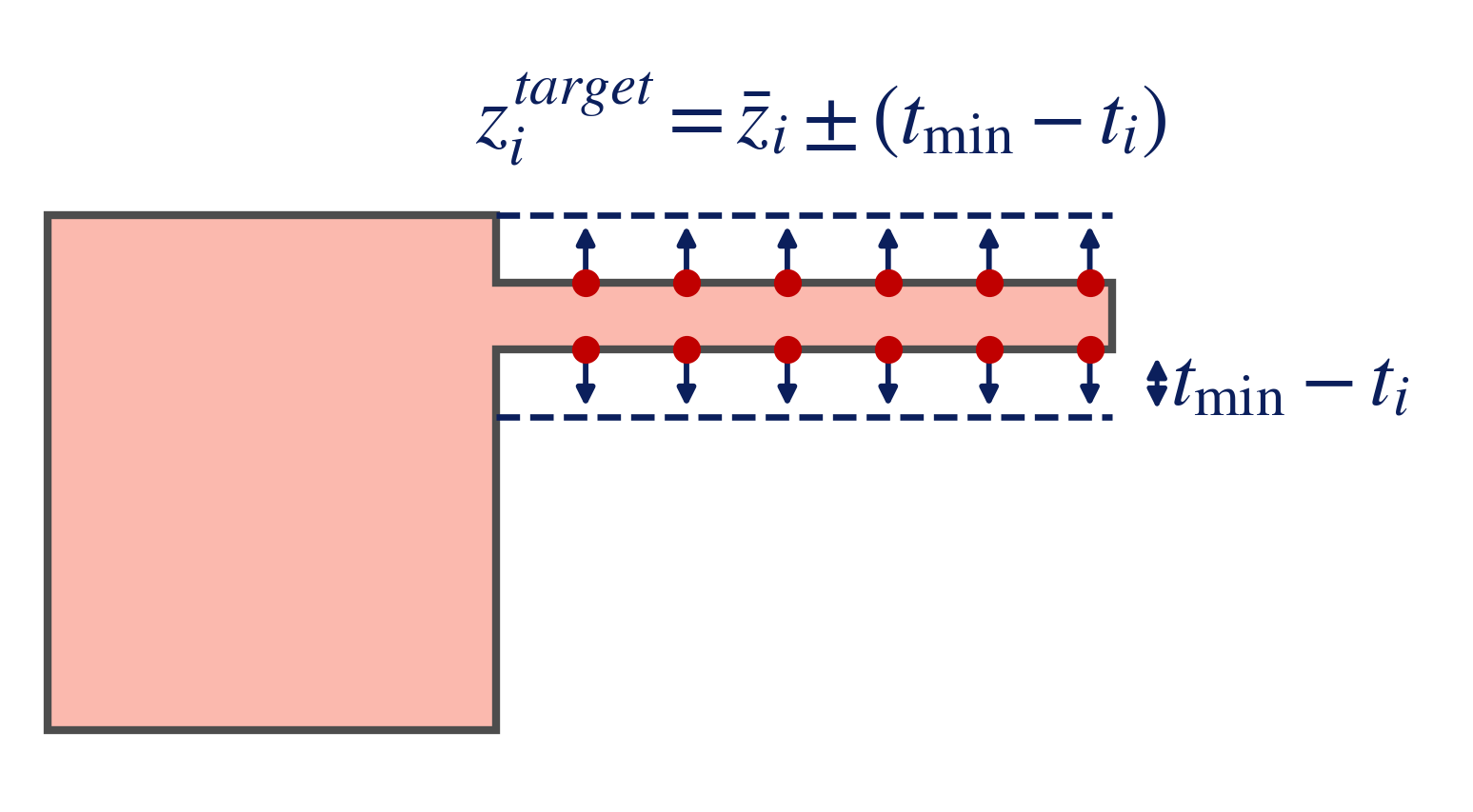}\caption{Target heights}\label{fig:thick2}\end{subfigure}\hfill
    \begin{subfigure}[t]{0.32\textwidth}\centering\includegraphics[width=\textwidth]{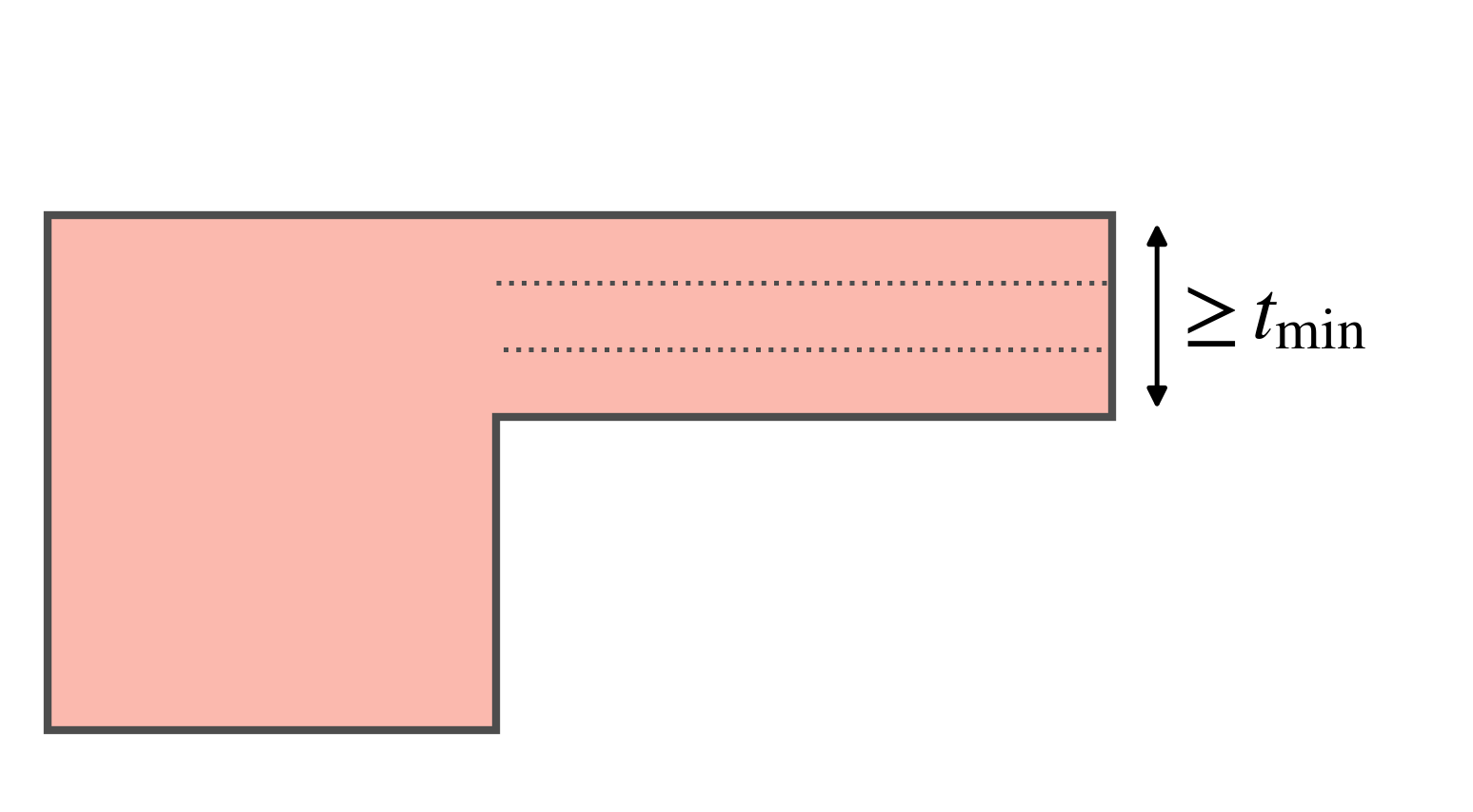}\caption{Thickened region}\label{fig:thick3}\end{subfigure}
    \caption{Axial thickness module in a vertical cross-section. (a) From each vertex, a ray is cast into the material along the machining axis; vertices whose thickness $t_i$ is below $t_{\min}$ are thin (red). (b) Each thin vertex is assigned a target height that moves it outward along the axis by the deficit $t_{\min} - t_i$ (dashed). (c) Resulting region with a thickness of at least $t_{\min}$; the dotted lines show the initial surfaces.}
    \label{fig:thick}
\end{figure}

\textbf{Detection.}
The thickness $t_i$ at each vertex is measured by a ray cast from the vertex into the material along the machining axis, $t_i = \text{Raycast}(\textbf{v}_i, -\text{sign}((\textbf{n}_i)_z)\,\hat{\textbf{z}})$ (Figure~\ref{fig:thick1}).
Vertices with $t_i < t_{\min}$ form the set $\mathcal{V}_{\text{thin}}$.

\textbf{Penalty.}
Each thin vertex is assigned a target height that restores the minimum thickness (Figure~\ref{fig:thick2}),
$z_i^{\text{target}} = \bar{z}_i + \max(0,\, t_{\min} - t_i)\,\text{sign}((\textbf{n}_i)_z)$,
and the loss is the Euclidean norm of the remaining displacements:

\begin{equation}
\mathcal{L}_{\text{thickness}} = \Big( \sum_{\textbf{v}_i \in \mathcal{V}_{\text{thin}}} \big( z_i - z_i^{\text{target}} \big)^2 \Big)^{1/2}
\label{eq:thick_loss}
\end{equation}

\subsubsection{Objective and Procedure for CNC}
\label{sec:cnc_proc}

The performance objective $\mathcal{L}_{\text{perf}}$ is the top-decile mean displacement $P$ predicted by the surrogate (Eq.~(\ref{eq:perf})), and the total loss is
\begin{equation}
\mathcal{L}_{\text{total}} = w_{\text{m}} \big( \lambda_{\text{u}} \mathcal{L}_{\text{undercut}} + \lambda_{\text{a}} \mathcal{L}_{\text{tool}} + \lambda_{\text{t}} \mathcal{L}_{\text{thickness}} {} + \lambda_{\text{if}} \mathcal{L}_{\text{if}} \big) + w_{\text{p}} \mathcal{L}_{\text{perf}} + \mathcal{L}_{\text{vol}}
\label{eq:total_loss}
\end{equation}
with $w_{\text{m}} = 100$, $\lambda_{\text{u}} = \lambda_{\text{a}} = \lambda_{\text{t}} = 100$, $\lambda_{\text{if}} = 1000$ (with $F$ in millimeters), and $w_{\text{p}} = 1$; $\mathcal{L}_{\text{vol}}$ is the volume term of Section~\ref{sec:volume}.
The manufacturing terms vanish once the constraints are satisfied, so their large weight determines the priority of feasibility during the early iterations rather than the final balance. The interface term does not vanish but stays small while the interfaces remain within the tolerance, and it acts throughout the optimization.
After the violations are removed, the performance term is the only remaining term besides the volume and the interface term, and since \textit{Adam} normalizes the step by the magnitude of the gradient, it drives the update despite its small weight.

The tool accessibility term is activated once the undercut count has reached zero, or at iteration 100 at the latest, since undercut removal changes the geometry substantially and tool collisions computed on the intermediate geometry would otherwise be partly obsolete.
While violations remain after all constraints are active, the learning rate is kept above $0.3 \times 10^{-3}$, because a decayed learning rate was observed to leave a few residual violations unresolved.
A CNC iterate is \emph{feasible} if it has no undercut, tool, or thickness violation, no interface point that has moved by more than 1\,mm, and its volume increase is within the budget, and the feasible iterate with the best performance is reported.
If no feasible iterate has been found when the optimization stops, a repair phase restarts from the iterate with the fewest violations.
It uses a new optimizer state, the initial learning rate, and a performance weight reduced to $w_{\text{p}} = 0.1$, runs for at most 150 iterations, and ends 10 iterations after the first feasible iterate.
If no feasible iterate is found at all, the iterate with the fewest violations is reported and counted as a failure.

\subsection{Manufacturing Modules for Additive Manufacturing}
\label{sec:am_loss}

\begin{figure}[pos=htbp]
    \centering
    \begin{subfigure}[t]{0.32\textwidth}\centering\includegraphics[width=\textwidth]{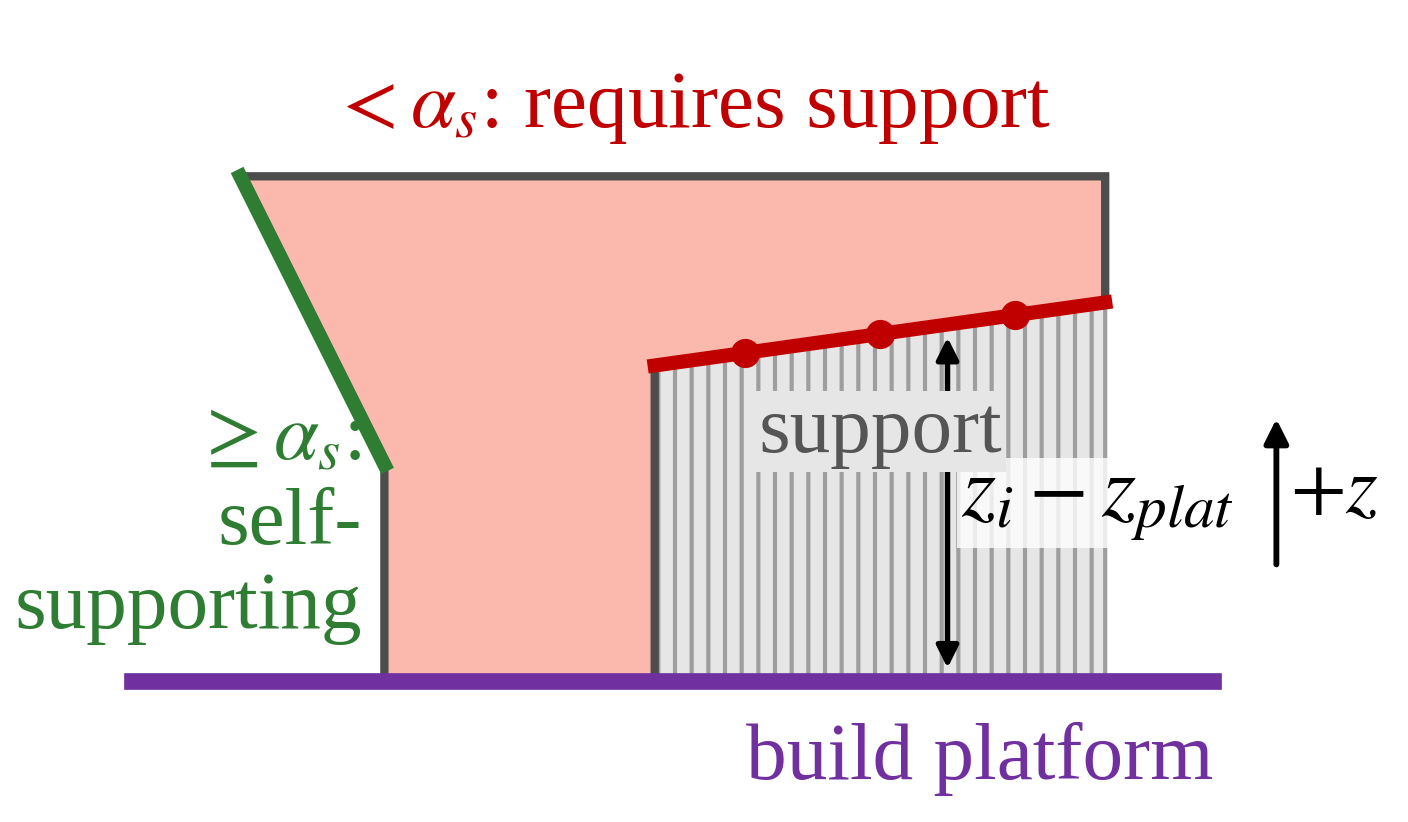}\caption{Support measure}\label{fig:am_mod_a}\end{subfigure}\hfill
    \begin{subfigure}[t]{0.32\textwidth}\centering\includegraphics[width=\textwidth]{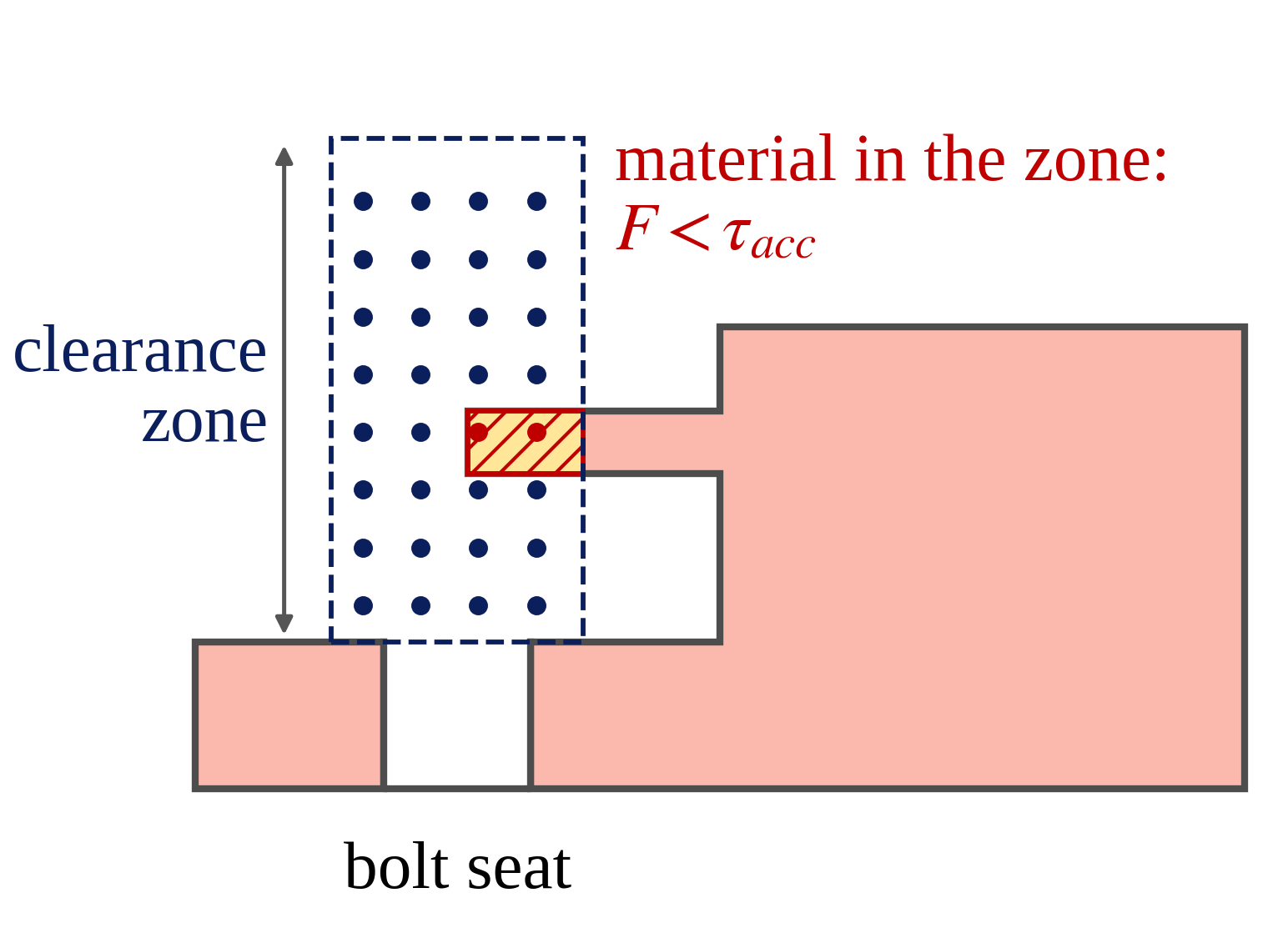}\caption{Post-machining access}\label{fig:am_mod_b}\end{subfigure}\hfill
    \begin{subfigure}[t]{0.32\textwidth}\centering\includegraphics[width=\textwidth]{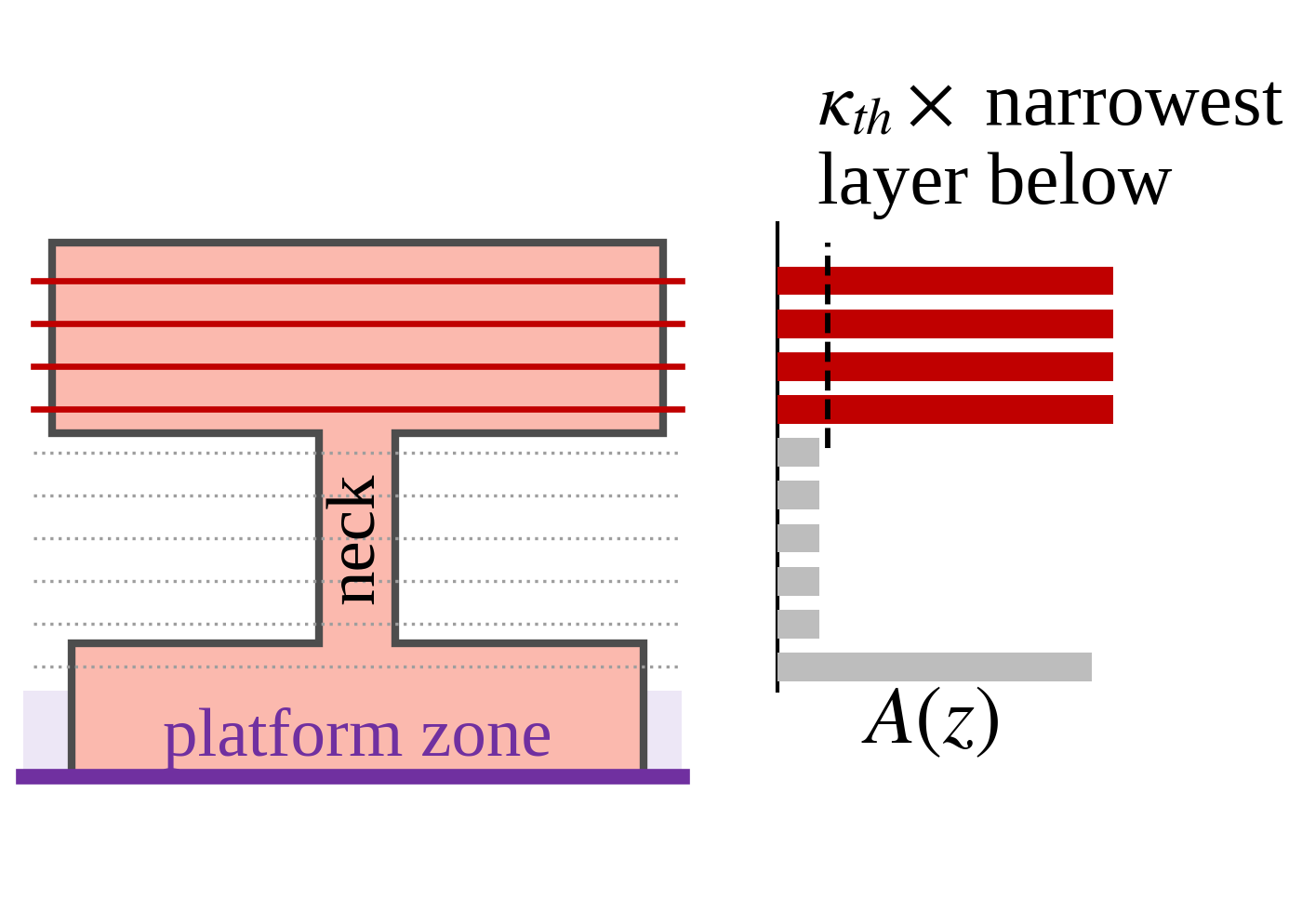}\caption{Thermal bottleneck}\label{fig:am_mod_c}\end{subfigure}
    \caption{AM modules in a vertical cross-section, with the build direction $+z$. (a) Downward-facing surfaces inclined less than the self-support angle $\alpha_s$ from the build platform require support (red); the support column below each such vertex, of height $z_i - z_{\text{plat}}$, approximates its support volume (hatched), whereas steeper surfaces support themselves (green). (b) A clearance zone above each bolt seat (dashed) is sampled by points; points at which the field is below $\tau_{\text{acc}}$ lie in material (red) and are carved. (c) The cross-sectional area $A(z)$ of each layer above the platform zone is compared with $\kappa_{\text{th}}$ times the narrowest layer below it; layers above a narrow neck that exceed this bound are thermal bottlenecks (red).}
    \label{fig:am_module}
\end{figure}

To show that the framework is not tied to subtractive manufacturing, the CNC modules are replaced with three modules for metal powder-bed AM followed by finish machining of the interfaces: support material, post-machining access, and thermal bottlenecks (Figure~\ref{fig:am_module}).
In AM, downward-facing surfaces that are inclined too shallowly with respect to the build platform cannot support themselves and require sacrificial support material, which must be removed after printing \cite{gaynor2016topology, langelaar2016topology}.
Support costs material, printing time, and surface quality, but some support is usually acceptable in practice, so a geometric measure of the support is minimized as an objective rather than forbidden.

Let the build direction be $+\hat{\mathbf{z}}$ and the self-support angle $\alpha_s = 45^\circ$.
A downward-facing vertex $\textbf{v}_i$ with unit outward normal $\textbf{n}_i$ requires support if its surface is inclined less than $\alpha_s$ from the build platform, that is, if $-(\textbf{n}_i)_z > \cos\alpha_s$.
Such vertices are counted whether their support would rest on the platform or on the part, since the support has to be removed in either case.
Vertices within 4\,mm of the build platform and in the boundary-condition regions are excluded.
For the resulting set $\mathcal{V}_{\text{s}}$, the height of the column below each vertex indicates how much support it needs.
The sum of these heights, $S = \sum_{\textbf{v}_i \in \mathcal{V}_{\text{s}}} (z_i - z_{\text{plat}})_{+}$, is used as the support measure for evaluation.
It is computed directly from the mesh geometry, not predicted by a learned model; it approximates the support only geometrically.
It has the unit of length rather than volume, does not account for other surfaces below a vertex, and depends on the vertex density; it is therefore compared only relative to the initial design and checked against the support volume generated by a slicer (Section~\ref{sec:slicer}).
The mean height over $\mathcal{V}_{\text{s}}$ is used as the loss:

\begin{equation}
\mathcal{L}_{\text{AM}} = \frac{1}{|\mathcal{V}_{\text{s}}|} \sum_{\textbf{v}_i \in \mathcal{V}_{\text{s}}} \left( z_i - z_{\text{plat}} \right)_{+}
\label{eq:am_loss}
\end{equation}

where $z_{\text{plat}}$ is the build platform height, fixed to the minimum $z$-coordinate of the initial geometry, and $(\cdot)_{+} = \max(\cdot, 0)$.
As with the CNC losses, the set $\mathcal{V}_{\text{s}}$ is treated as a constant and only $z_i$ carries gradients; the loss is zero when no vertex requires support.
The mean is used as the loss because it does not grow with the number of vertices, which changes as the surface is reshaped; the sum is used for selection and evaluation.
Minimizing $\mathcal{L}_{\text{AM}}$ through the IFT pathway reduces the support measure either by removing material that needs it or by growing material downward until the surface supports itself; both are valid AM design changes.

\textbf{Post-machining access.}
As-printed surfaces do not meet the tolerances of the interfaces, so the bolt seats and the clevis bore are finish-machined after printing.
The machining tool, and later the bolt and pin heads, need free space around them.
Clearance zones are therefore defined from the initial design.
Above each bolt seat, the zone is a column of radius $r_{\text{b}} + 2$\,mm up to 5\,mm above the part.
For the clevis, it is the bore path of radius $r_{\text{c}} + 1$\,mm through both lugs and the gap between them, extended by 20\,mm beyond the outer lug faces.
With $\mathcal{P}_{\text{acc}}$ the sample points of these zones at which the field is below a tolerance $\tau_{\text{acc}} = 0.25$\,mm,
\begin{equation}
\mathcal{L}_{\text{access}} = \frac{1}{|\mathcal{P}_{\text{acc}}|} \sum_{\textbf{p} \in \mathcal{P}_{\text{acc}}} \text{ReLU}\big( \tau_{\text{acc}} - F(\textbf{p}) \big)^2 ,
\label{eq:am_access}
\end{equation}
an SDF-point penalty like the carving term of the tool module, and every zone point inside the material counts as a violation.

\textbf{Thermal bottlenecks.}
This module is a geometric indicator of thermal risk, computed from the layer areas, rather than a thermal model.
A wide cross-section printed above a narrow neck cannot dissipate heat fast enough and is prone to local overheating, which causes defects such as porosity, as well as distortion and residual stress, even when every downward face is self-supporting \cite{adam2014design, ranjan2023overheating}.
With $A(z)$ the cross-sectional area at height $z$, evaluated from the field on slices 1.5\,mm apart above the 4\,mm platform zone, the constraint is
\begin{equation}
A(z) \le \kappa_{\text{th}} \min_{z' < z} A(z'), \qquad \kappa_{\text{th}} = 1.2 ,
\label{eq:am_neck_c}
\end{equation}
that is, no layer may be more than 20\% wider than the narrowest layer below it; $\kappa_{\text{th}} = 1.2$ serves as an example threshold and can be set for a given material and process.
The clevis (the region within $r_{\text{c}} + 12$\,mm of the bore axis over the span of the lugs) is excluded from the areas, since it is a prescribed interface.
The areas are made differentiable with a soft occupancy $\sigma(-F/\tau_{\text{th}})$, $\tau_{\text{th}} = 0.5$\,mm, and the loss
\begin{equation}
\mathcal{L}_{\text{neck}} = \sum_{z} \left( \frac{\text{ReLU}\big( \tilde{A}(z) - (1 - m)\, \kappa_{\text{th}} \min_{z' < z} \tilde{A}(z') \big)}{A_{\text{ref}}} \right)^2
\label{eq:am_neck}
\end{equation}
acts on the latent grid directly, where $\tilde{A}$ are the soft areas, $A_{\text{ref}}$ is the largest initial layer area, and the margin $m = 0.05$ keeps the iterates away from the boundary.
Each layer that violates Eq.~(\ref{eq:am_neck_c}) with the hard areas counts as a violation.

\textbf{Interfaces.}
As in the CNC study, the boundary-condition regions are excluded from the modules and the gradients of their vertices are set to zero.
Because growing material downward and removing support can also change the interfaces, the deviation of the field from its initial values is penalized near the clevis with the term of Eq.~(\ref{eq:cnc_if}), restricted to the points within $r_{\text{c}} + 12$\,mm of the bore axis.

\textbf{Objective and feasibility.}
In the AM study, the support loss and the performance measure are minimized together, each relative to its value for the initial design:
\begin{equation}
J_{\text{AM}} = w_{\text{s}} \frac{\mathcal{L}_{\text{AM}}}{\mathcal{L}_{\text{AM},0}} + \frac{\mathcal{L}_{\text{perf}}}{\mathcal{L}_{\text{perf},0}} ,
\label{eq:am_objective}
\end{equation}
so that $w_{\text{s}}$ weights a relative reduction of the mean support height against a relative reduction of displacement; $w_{\text{s}} = 5$.
The reference values are clamped from below ($\mathcal{L}_{\text{AM},0} \ge 1$\,mm) so that the objective is defined for designs that initially need no support.
The total loss is
\begin{equation}
\mathcal{L}_{\text{total}}^{\text{AM}} = w_{\text{J}}\, J_{\text{AM}} + w_{\text{acc}} \mathcal{L}_{\text{access}} + w_{\text{th}} \mathcal{L}_{\text{neck}} + w_{\text{if}} \mathcal{L}_{\text{if}} + \mathcal{L}_{\text{vol}} ,
\label{eq:am_total}
\end{equation}
with $w_{\text{J}} = 10^4$, $w_{\text{acc}} = 10^4$, $w_{\text{th}} = 10^5$, and $w_{\text{if}} = 10^4$.
These weights bring the terms to comparable magnitudes.
The volume handling of Section~\ref{sec:volume} is used with one addition: while the volume is inside the band, the multipliers $\mu$ are multiplied by 0.8 in every iteration.
The downward growth of material can push the volume temporarily above the budget, and without this decay the accumulated multiplier would keep removing material after the volume has returned into the band.
Because the support measure decreases gradually over many iterations, the early-stopping patience is 80 iterations instead of 50.
An AM design is feasible if it has no material in the clearance zones, no thermal-bottleneck layer, and a volume within the budget; the support measure is an objective, not a constraint.
The reported design is the feasible iterate with the smallest $J_{\text{AM}}$, evaluated with the support measure $S/S_0$ in place of $\mathcal{L}_{\text{AM}}/\mathcal{L}_{\text{AM},0}$.
A design is counted as successful if it is feasible and its support measure is reduced by at least 90\%.
The 12 brackets whose initial support measure is zero keep a measure of zero in all optimized designs and are counted as a full reduction.

\subsection{Common Optimization Framework}
\label{sec:common}

The following parts are shared by the CNC and AM studies: the gradient pathway from the mesh to the latent grid, the volume budget, and the optimizer with its stopping and selection rules.

\subsubsection{Gradient Propagation through the Implicit Function Theorem}
\label{sec:deepmesh}

Vertex penalties and the performance objective depend on the mesh, which is obtained by Marching Cubes and is not differentiable with respect to the latent field.
SLIM uses the approach of DeepMesh \cite{guillard2024deepmesh} to obtain these gradients.
With the spatially varying code, the field is $F(\textbf{x}, \textbf{z}(\textbf{x}))$, and it is zero at a mesh vertex $\textbf{v}$, which lies on the zero-level set.
A perturbation of the latent field moves the vertex such that the field remains zero, and, if the vertex moves along the surface normal, the implicit function theorem gives

\begin{equation}
\frac{\partial \textbf{v}}{\partial \textbf{z}} = -\frac{\nabla_{\textbf{x}} F}{\|\nabla_{\textbf{x}} F\|^2} \, \frac{\partial F(\textbf{v}, \textbf{z})}{\partial \textbf{z}}
\label{eq:ift}
\end{equation}

where $\nabla_{\textbf{x}} F$ is the spatial gradient of the field at $\textbf{v}$, which is normal to the surface.
It includes the dependence of the interpolated code on $\textbf{x}$, $\partial F/\partial \textbf{x} + (\partial \textbf{z}/\partial \textbf{x})^{\top} \partial F/\partial \textbf{z}$, and is computed by automatic differentiation through the interpolation.
With $\mathcal{V}$ the set of mesh vertices, the gradient of a vertex loss $\mathcal{L}$ with respect to the latent grid is then

\begin{equation}
\frac{\partial \mathcal{L}}{\partial \textbf{z}} = \sum_{\textbf{v} \in \mathcal{V}} \frac{\partial \mathcal{L}}{\partial \textbf{v}} \, \frac{\partial \textbf{v}}{\partial \textbf{z}}
\label{eq:chain}
\end{equation}

The implementation uses the unit normal $\textbf{n} = \nabla_{\textbf{x}} F / \|\nabla_{\textbf{x}} F\|$ in place of $\nabla_{\textbf{x}} F / \|\nabla_{\textbf{x}} F\|^2$, which is exact when $\|\nabla_{\textbf{x}} F\| = 1$.
For a field that satisfies the Eikonal condition only approximately, the two differ by the factor $\|\nabla_{\textbf{x}} F\|$, which rescales the step of each vertex but does not change its direction.
The losses are evaluated on the cleaned and smoothed mesh, whereas the IFT is evaluated at the vertices produced by Marching Cubes, which lie on the zero-level set.
The smoothing is not differentiated: the gradient of each smoothed vertex is assigned to the corresponding Marching Cubes vertex, which approximates the exact chain rule through the smoothing.
The Laplacian smoothing is a linear map of the vertex positions, $\textbf{V}' = M \textbf{V}$, so the exact gradient with respect to the unsmoothed vertices would be $M^{\top} \partial \mathcal{L} / \partial \textbf{V}'$; the implementation replaces $M^{\top}$ by the identity.
Because the five smoothing iterations couple a vertex only to the vertices within five edges, the approximation affects the gradient at the scale of a few mesh edges, below the cell size of the latent grid; its error was not measured separately.
In Eq.~(\ref{eq:chain}), the gradient with respect to $\textbf{z}$ is distributed to the grid vertices by the trilinear weights of Eq.~(\ref{eq:trilinear}), so that each vertex loss affects only the latent vectors of its own cell.

\subsubsection{Volume Budget}
\label{sec:volume}

The penalties above can be satisfied by adding material, which would make performance comparisons unfair, since a heavier part is usually stiffer.
The volume $V$ of the extracted mesh, computed with the divergence theorem from the vertex positions and therefore differentiable through the IFT, is constrained relative to the initial volume $V_0$,
\begin{equation}
-\kappa_{\text{lo}} \le \gamma(V) \le \kappa, \qquad \gamma(V) = V / V_0 - 1,
\label{eq:vol_band}
\end{equation}
with $\kappa = 0.05$ and $\kappa_{\text{lo}} = 0.05$.
The upper bound is part of the feasibility criterion, whereas the lower bound is a soft target that discourages excessive material removal.
Both bounds are imposed from the first iteration by an augmented Lagrangian \cite{nocedal2006numerical},
\begin{equation}
\mathcal{L}_{\text{vol}} = \frac{\big(\mu + \rho\, c(V)\big)_{+}^2 - \mu^2}{2\rho}, \qquad \mu \leftarrow \big(\mu + \rho\, c(V)\big)_{+},
\label{eq:vol_loss}
\end{equation}
applied to $c(V) = \gamma(V) - (\kappa - \delta_V)$ for the upper bound and to $c(V) = -\gamma(V) - (\kappa_{\text{lo}} - \delta_V)$ for the lower bound, each with its own multiplier $\mu$, with $\rho = 5 \times 10^4$ and a margin $\delta_V = 0.005$ that keeps the iterates slightly inside the band.
The multiplier grows while a bound is violated and the term vanishes once the bound is satisfied with $\mu = 0$, so that a design inside the band is not penalized.

In addition, two projections of the vertex gradient suppress volume growth during the optimization.
Let $\textbf{g}_V = \partial V / \partial \textbf{v}$ be the volume gradient with respect to the mesh vertices.
First, the volume-increasing component is removed from the gradient of the performance objective,
\begin{equation}
\textbf{g}_{\text{perf}} \leftarrow \textbf{g}_{\text{perf}} - \frac{\min\big(0,\ \langle \textbf{g}_{\text{perf}}, \textbf{g}_V \rangle\big)}{\|\textbf{g}_V\|^2}\, \textbf{g}_V ,
\label{eq:perf_proj}
\end{equation}
so that the performance gradient does not increase the volume to first order in the vertex positions.
Second, while the volume is above the budget, the same projection is applied to the complete vertex gradient.
The projections act in the space of the mesh vertices, whereas the update is made on the shared latent vectors through the IFT and \textit{Adam}.
They therefore suppress volume growth heuristically rather than guarantee a non-increasing volume; the budget is enforced by the augmented Lagrangian and checked on the selected design.
The SDF-point terms act on the latent grid directly and are bounded by the augmented Lagrangian only.

\subsubsection{Optimizer, Stopping, and Selection}
\label{sec:procedure}

The latent grid is optimized with \textit{Adam} (learning rate $10^{-3}$) and a plateau scheduler on the total loss (factor 0.8, patience 20) for at most 300 iterations.
Because the detection masks are recomputed at every iteration and can oscillate, the reported design is the best feasible iterate rather than the last one, which makes the result independent of oscillations in later iterations.
The optimization stops early when, for a given number of iterations, neither the number of violations has decreased nor the objective of the best feasible iterate has improved (50 iterations for CNC and 80 for AM).

\section{Experiments}\label{sec4}

\subsection{Experimental Design} \label{exp_design}

\subsubsection{Dataset: DeepJEB} \label{dataset}

\begin{figure}[pos=htbp]
    \centerline{\includegraphics[width=0.5\textwidth]{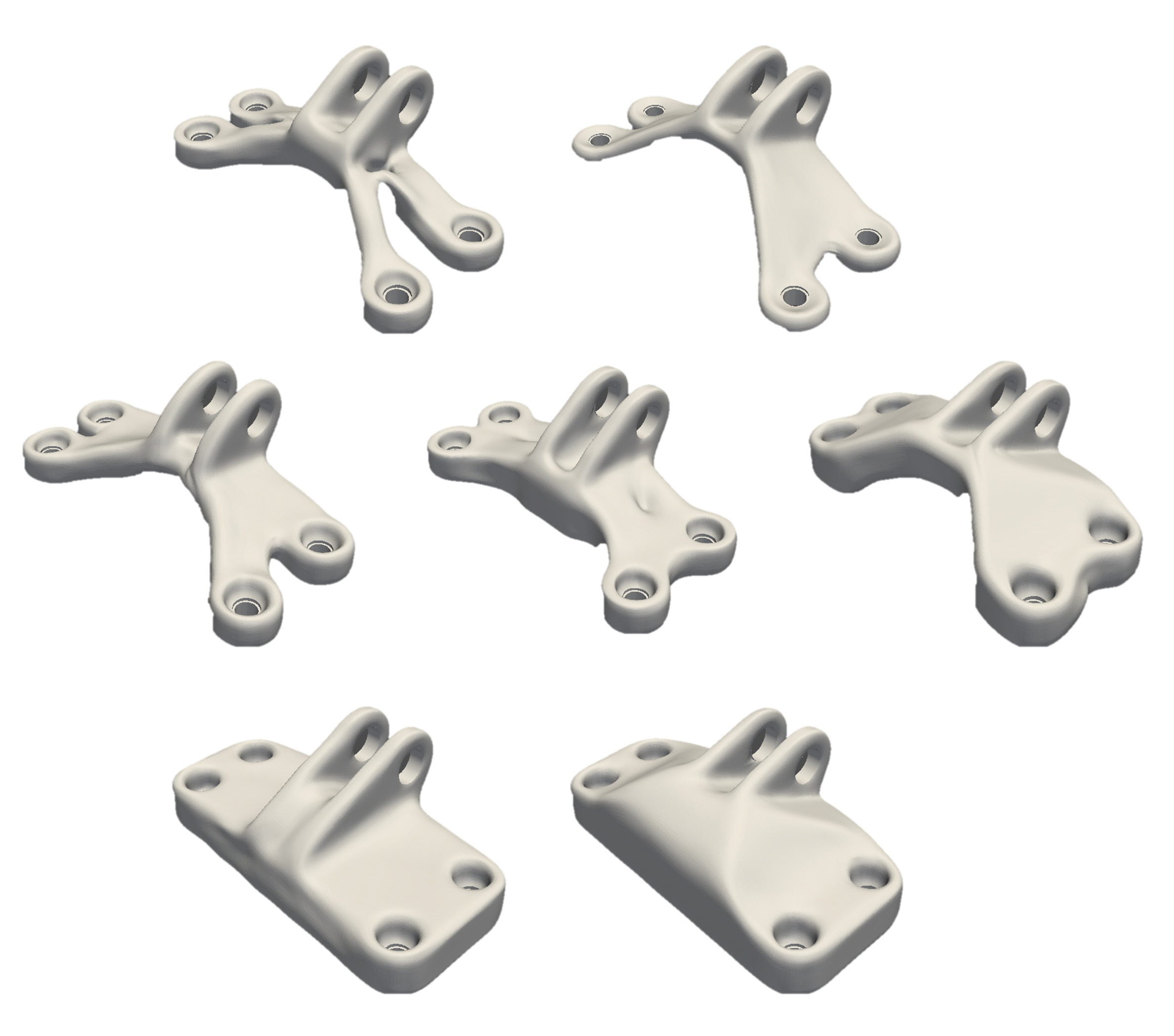}}
    \caption{Example brackets of the DeepJEB dataset, which were synthesized by generative models without regard to manufacturing}
    \label{fig:deepjeb}
\end{figure}

The experiments use DeepJEB, a synthetic jet-engine bracket dataset \cite{hong2025deepjeb} (Figure~\ref{fig:deepjeb}) of 2,138 geometries generated with implicit generative models, each with FE results for four static load cases (horizontal, vertical, diagonal, and torsional) and a modal analysis.
All geometries share the interface layout of the original bracket: four bolt seats and a clevis with two lugs at the same positions.
The geometries were synthesized without regard to manufacturing and contain free-form cavities, overhanging webs, and thin features: of the 150 brackets evaluated here, only 7 are free of the CNC violations considered in this study, and 138 require support for AM.
This is the situation that SLIM addresses: a design that performs well but cannot be produced, which has to be revised into a manufacturable one with little loss of performance.
Large CAD datasets such as ABC \cite{koch2019abc}, Fusion 360 Gallery \cite{willis2021fusion}, and DeepCAD \cite{wu2021deepcad} are less suited to this purpose: most of their models are prismatic or turned parts that are manufacturable by construction, and they come without structural labels.
For the evaluation, 150 brackets are drawn uniformly at random from the dataset; the list of indices is given in the supplementary material.
No bracket is selected or excluded on the basis of its optimization result.

\subsubsection{Performance Objective and Metrics}
\label{sec:metrics}

\begin{figure}[pos=htbp]
    \makebox[\textwidth][c]{                
                \begin{subfigure}{0.5\textwidth}
                    \includegraphics[width=\textwidth]{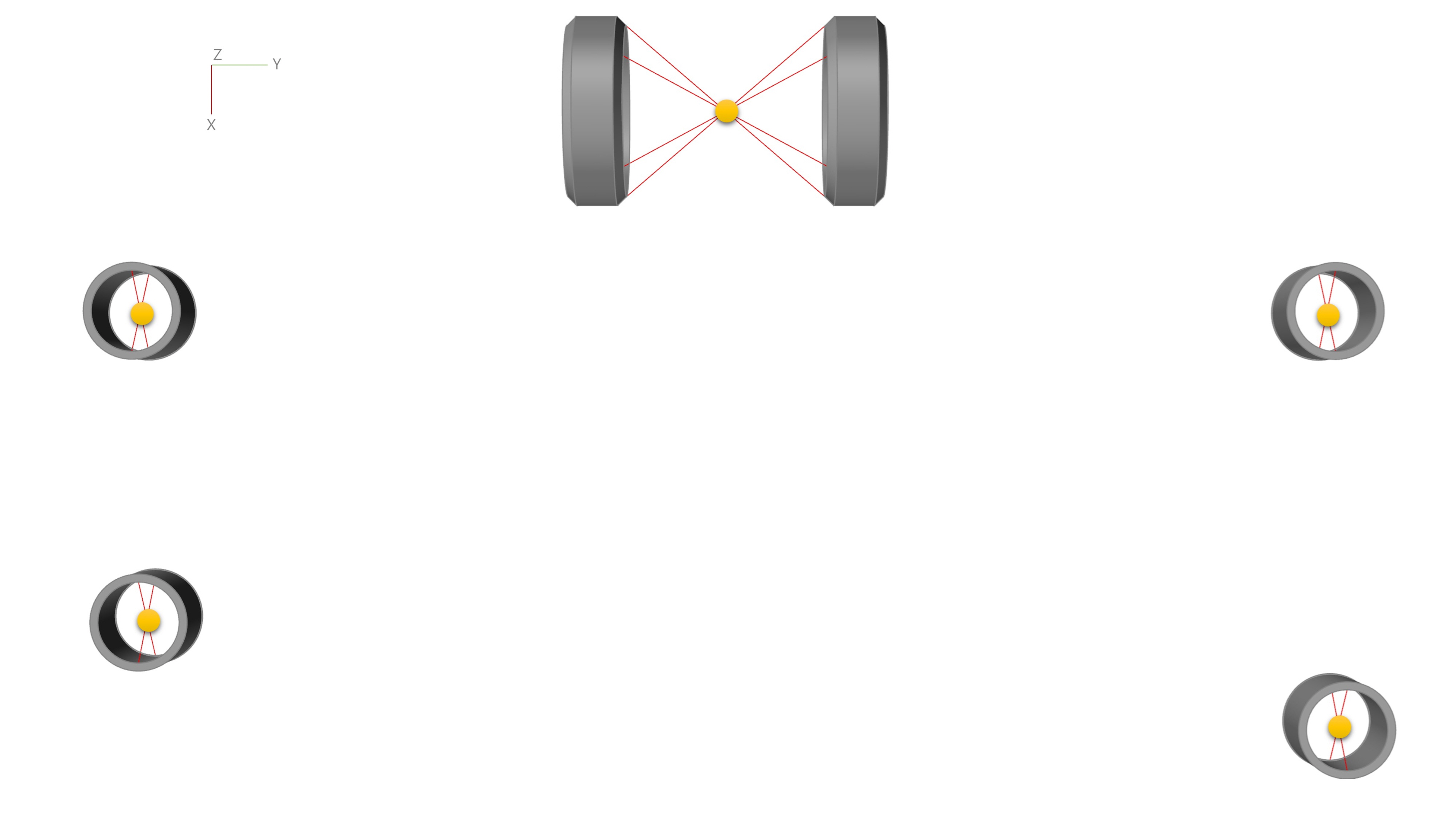}
                    \caption{Fixed and loaded regions}
                    \label{fig:bc}
                \end{subfigure}
                
                \begin{subfigure}{0.5\textwidth}
                    \includegraphics[width=\textwidth]{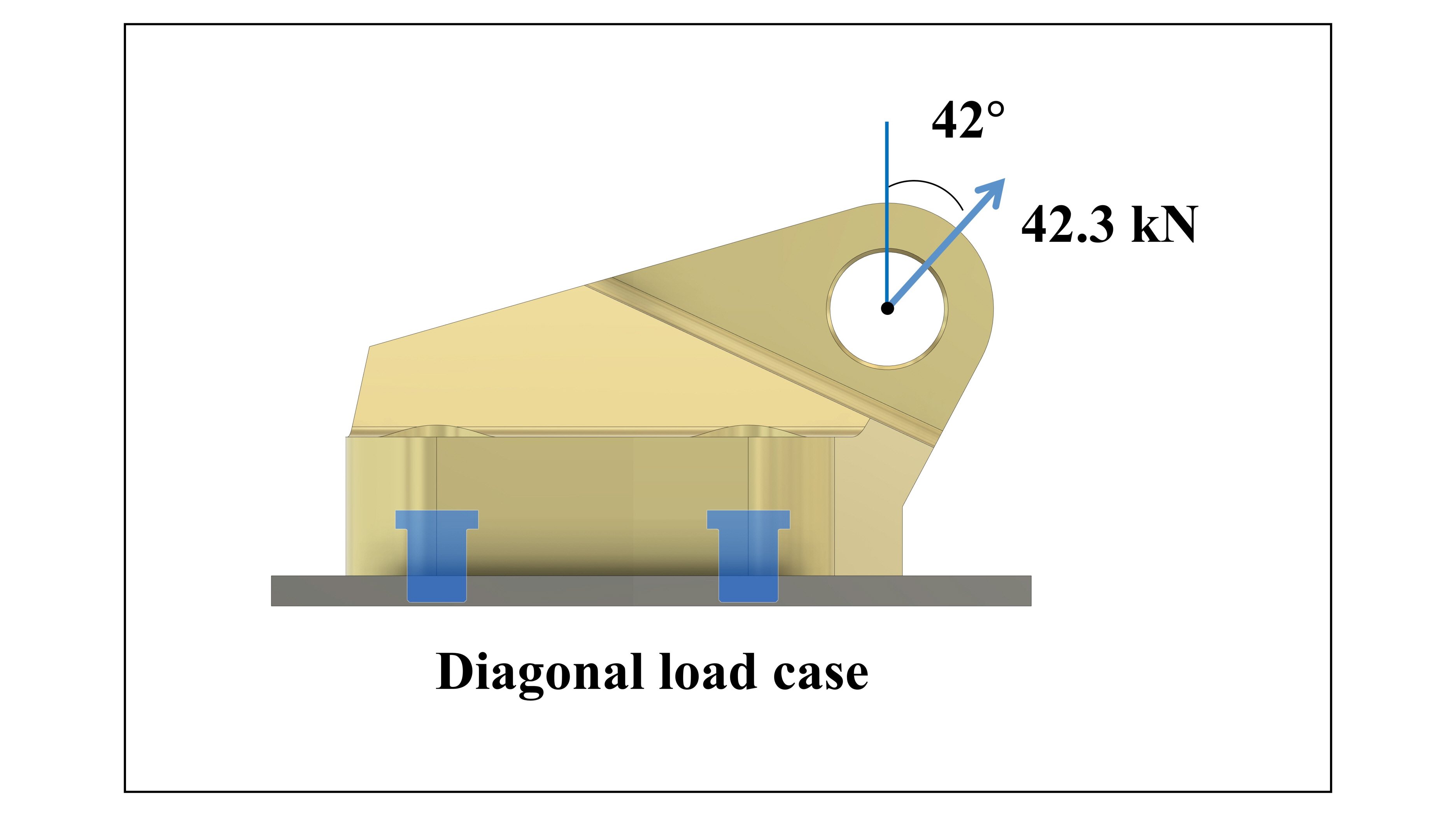}
                    \caption{Diagonal load case}
                    \label{fig:load_case}
                \end{subfigure}}
    \caption{Boundary conditions of the structural analysis. (a) The bolt holes are fixed, and the load is applied at the clevis. (b) Diagonal load case of 42.3\,kN used as the performance objective}
    \label{fig:exp_setup}
\end{figure}

The structural objective is the diagonal load case of DeepJEB: a load of 42.3\,kN is applied at the load interface in the direction shown in Figure~\ref{fig:load_case}, with the bolt holes fixed (Figure~\ref{fig:bc}).
The quantity of interest is the $x$-direction displacement $u_x$, in millimeters, which is the displacement field of this load case provided by DeepJEB and used to train the surrogate.
The surrogate (Section~\ref{sec:surrogate}) predicts $u_x$ at every mesh vertex, and the performance measure is the top-decile mean displacement
\begin{equation}
P = \frac{1}{|\mathcal{I}_{0.1}|} \sum_{i \in \mathcal{I}_{0.1}} |u_{x,i}| ,
\label{eq:perf}
\end{equation}
in millimeters, where $\mathcal{I}_{0.1}$ is the set of the 10\% of the vertices outside the boundary-condition regions with the largest $|u_{x,i}|$; lower is better.
Averaging over the largest values instead of taking the single maximum suppresses isolated peaks of the vertex-wise prediction.
$P$ is thus the mean absolute displacement of the most displaced tenth of the surface, not the maximum displacement; it is referred to as the top-decile displacement below.
For each design, the relative change with respect to the initial geometry is
\begin{equation}
\Delta P = \frac{P_{\text{init}} - P_{\text{final}}}{P_{\text{init}}} \times 100\%
\label{eq:dperf}
\end{equation}
so that a positive $\Delta P$ is a reduction of displacement (improvement) and a negative $\Delta P$ is a degradation.
Aggregate values are means (with standard deviations) and medians of $\Delta P$ over designs, and the volume change $\Delta V = (V_{\text{final}}/V_0 - 1) \times 100\%$ is reported alongside.
Other measures, such as strength or natural frequencies, are not considered.

\textbf{Manufacturability.}
All final designs, including those of the baseline, are evaluated by the same independent checker, regardless of the losses used during their optimization.
The checker rebuilds each design from its saved latent grid, with the mesh extraction, cleaning, and smoothing used for evaluation, and recomputes all violations on this mesh, independently of the masks used during the optimization.
The checker counts undercut vertices, vertices that violate tool accessibility, and thin vertices.
A design is \emph{manufacturable} if all three counts are zero and its volume increase is within the budget; the manufacturable rate is the fraction of such designs.
The checker also measures how far the interfaces have moved: for the points of the initial surface in the interface regions, the deviation of the final surface is computed, and the interfaces are \emph{preserved} if the largest deviation is at most 1\,mm.
A CNC design is counted as \emph{successful} if it is manufacturable and its interfaces are preserved. The 1\,mm threshold is a criterion for this comparison rather than a drawing tolerance, and the advantage of $Grid=5$ over $Grid=1$ holds for thresholds from 0.5 to 2\,mm ($p \le 0.011$); the changes of the individual functional dimensions are reported in Section~\ref{sec:interface}.
Constraint satisfaction and performance are reported as separate measures.
The parameters are: ball-end mill radius $r = 1$\,mm, shank length $h = 10$\,mm, minimum axial thickness $t_{\min} = 1$\,mm, and collision tolerance $\tau_{\text{tool}} = 0.25$\,mm.

\textbf{Statistics.}
Each bracket is optimized once per configuration, and the variability of the method is assessed across the 150 brackets; the main CNC study is also run with three random seeds (Section~\ref{sec:largescale}).
Configurations are compared on the same brackets with the Wilcoxon signed-rank test for $\Delta P$ and $\Delta V$ and with McNemar's test for the manufacturable and successful rates.
For the three pairwise comparisons between grid resolutions in each test, Holm-adjusted $p$-values ($p_{\text{H}}$) are reported alongside the unadjusted ones.
The $p$-values of the additional analyses (ablations, results by difficulty, and sensitivity analyses) are unadjusted and are to be read as exploratory.

\subsubsection{Surrogate Model for Performance Prediction}
\label{sec:surrogate}

\begin{table}[pos=htbp]
\caption{Accuracy of the surrogate model for the vertex-wise $x$-direction displacement $u_x$; MAE: mean absolute error, RMSE: root mean squared error, both in mm and computed after denormalization.}
\label{tab:meta_model}
\renewcommand{\arraystretch}{1.3}
\centering
\begin{tabular}{@{}llll@{}}
\toprule
                & $R^2$ score & MAE ($\times 10^{-3}$\,mm)      & RMSE ($\times 10^{-3}$\,mm) \\  
\midrule
$D_{Train}$     & 0.9821      & 1.4275 & 2.0361    \\ 
$D_{Valid}$      & 0.9373     & 2.2834 & 3.7481    \\ 
$D_{Test}$ & 0.9265     & 2.2924 & 4.1055 \\
\bottomrule
\end{tabular}

\end{table}

\begin{figure}[pos=htbp]
    \centering
    \begin{subfigure}{0.8\textwidth}\centering\includegraphics[width=\textwidth]{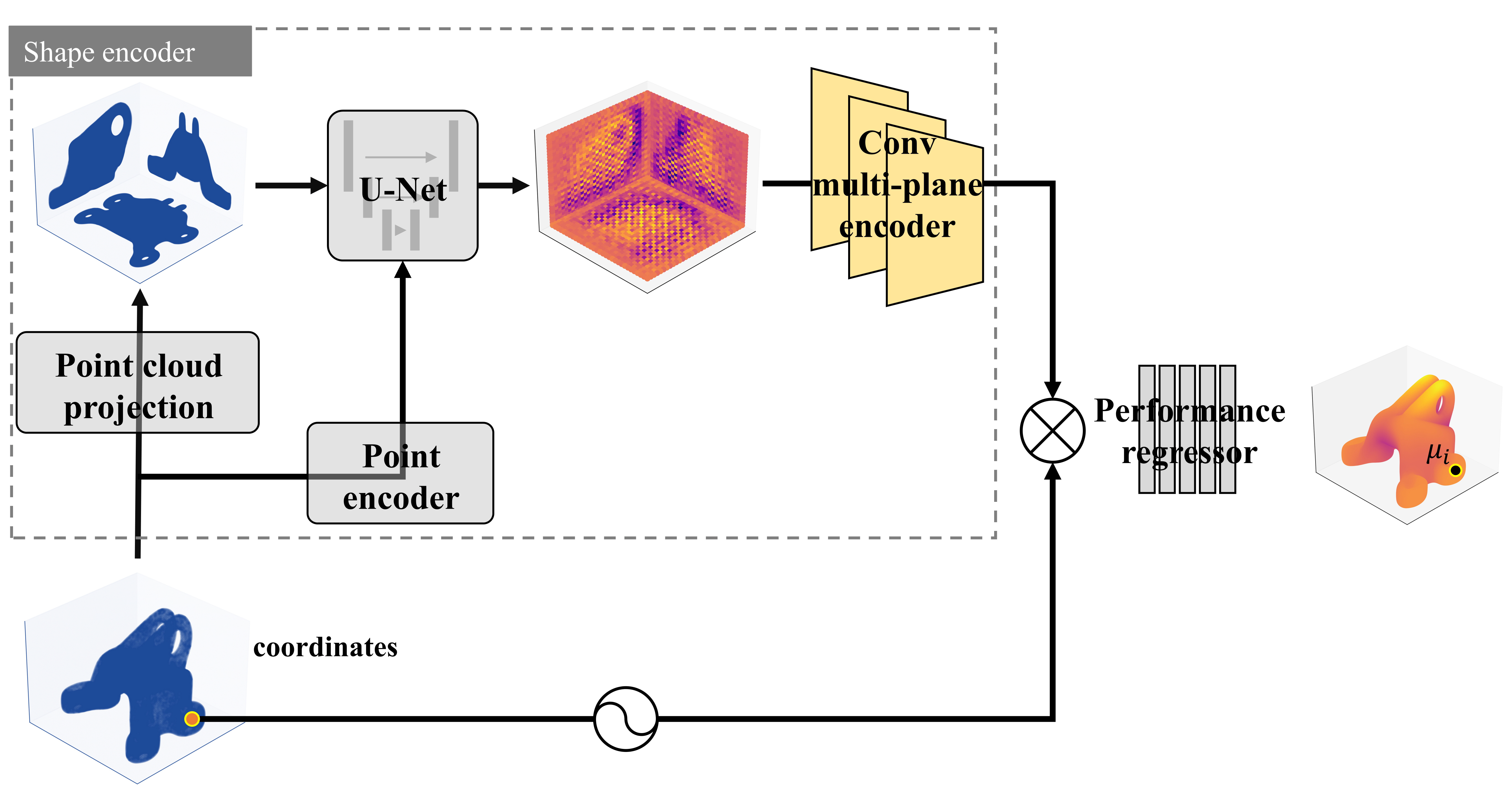}\caption{Overall architecture}\label{fig:arch}\end{subfigure}

    \medskip
    \begin{subfigure}{\textwidth}\centering\includegraphics[width=\textwidth]{slide17.jpg}\caption{Layer configuration}\label{fig:arch_detailed}\end{subfigure}
    \caption{Surrogate model for the displacement field. (a) The mesh vertices are projected onto three orthogonal planes, encoded by 2D U-Nets, and decoded into $u_x$ at every vertex. (b) Layer configuration of the encoders and the regressor}
    \label{fig:arch_all}
\end{figure}

Evaluating every optimization iterate by FE analysis is too expensive, so the performance is predicted by a surrogate.
The surrogate uses the multi-plane point-cloud encoder of ConvONet \cite{peng2020convolutional} (Figure~\ref{fig:arch_all}): the mesh vertices, normalized with the dataset bounds, are projected onto three orthogonal planes, encoded by 2D U-Nets, and decoded into the displacement $u_{x,i}$ at every vertex.
It is trained on the DeepJEB FE results with an 8:1:1 split into training, validation, and test sets and reaches $R^2 = 0.9265$ on the test set (Table~\ref{tab:meta_model}).
The test set contains only dataset geometries, whereas the optimized geometries can lie outside the training distribution, where the surrogate may be less accurate and the optimizer may exploit its errors.
The predicted performance of the final designs is therefore verified by FE analysis in Section~\ref{sec:fem}.

\subsubsection{Baseline and Implementation}
\label{sec:baselines}

The baseline is the same pipeline with a single latent vector ($Grid=1$), with the same losses, procedure, and checker, so that the comparison isolates the effect of the latent grid.
The ablations of Section~\ref{sec:ablation} separate the number of variables from their spatial arrangement.
Other methods are not compared directly, since they address different tasks: manufacturing-constrained TO creates a structure from a design domain rather than revising a given design \cite{gaynor2016topology, langelaar2016topology, mirzendehdel2020topology}, generative DfM methods sample new designs \cite{wang2024manufacturability, lutheran2025latent}, learned accessibility predictors evaluate but do not modify shapes \cite{zhong2025deepmill}, and a direct deformation of the mesh cannot change the topology.

All experiments are run on a single NVIDIA RTX 4090 GPU (24\,GB).
The SDF is evaluated on a $128^3$ grid for Marching Cubes, and the extracted mesh is smoothed by five iterations of Laplacian smoothing (step 0.2) before evaluation.

\subsection{CNC Results}
\label{sec:largescale}\label{sec:validation}

\begin{figure}[pos=htbp]
    \centering
    \begin{subfigure}{\textwidth}
        \centering\includegraphics[width=0.72\textwidth]{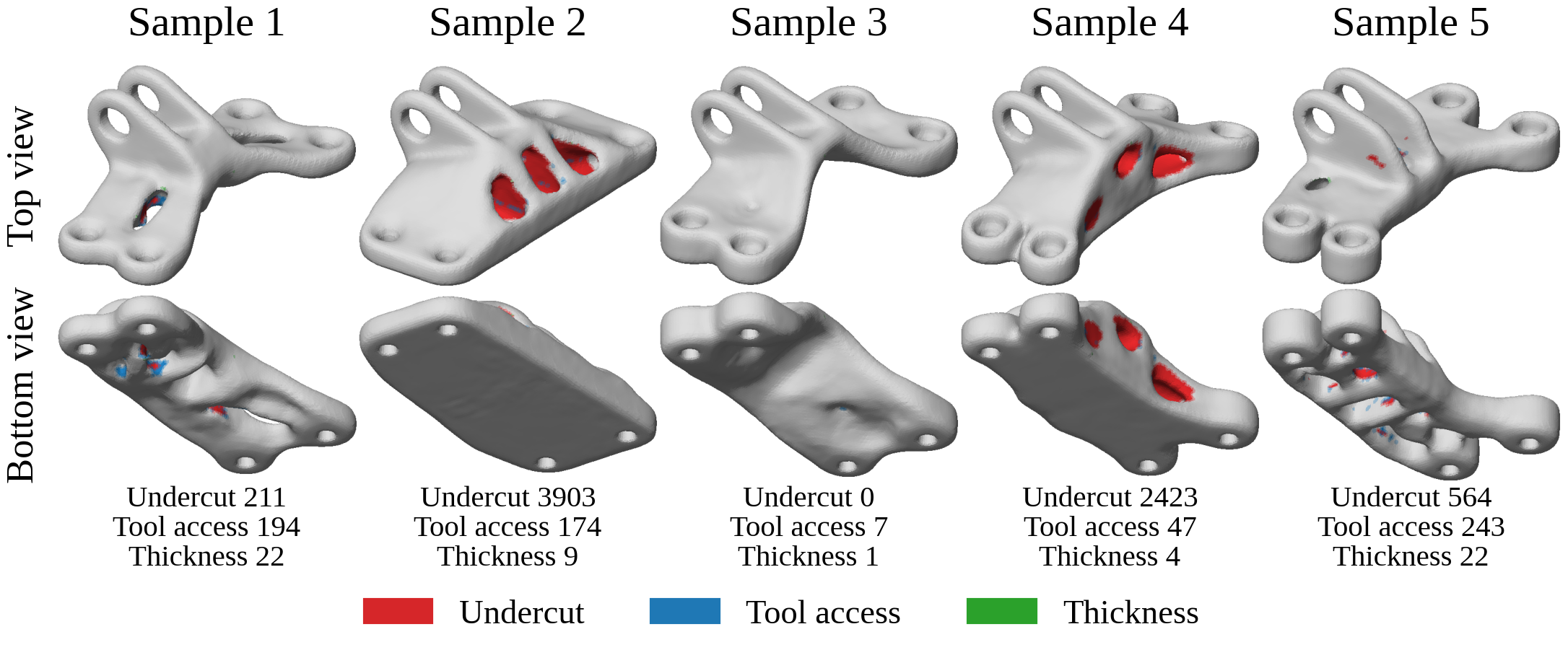}
        \caption{Initial designs: undercut (red), tool-access (blue), and thickness (green) violations}
        \label{fig:exp_initial}
    \end{subfigure}
    \begin{subfigure}{\textwidth}
        \centering\includegraphics[height=0.61\textheight,width=\textwidth,keepaspectratio]{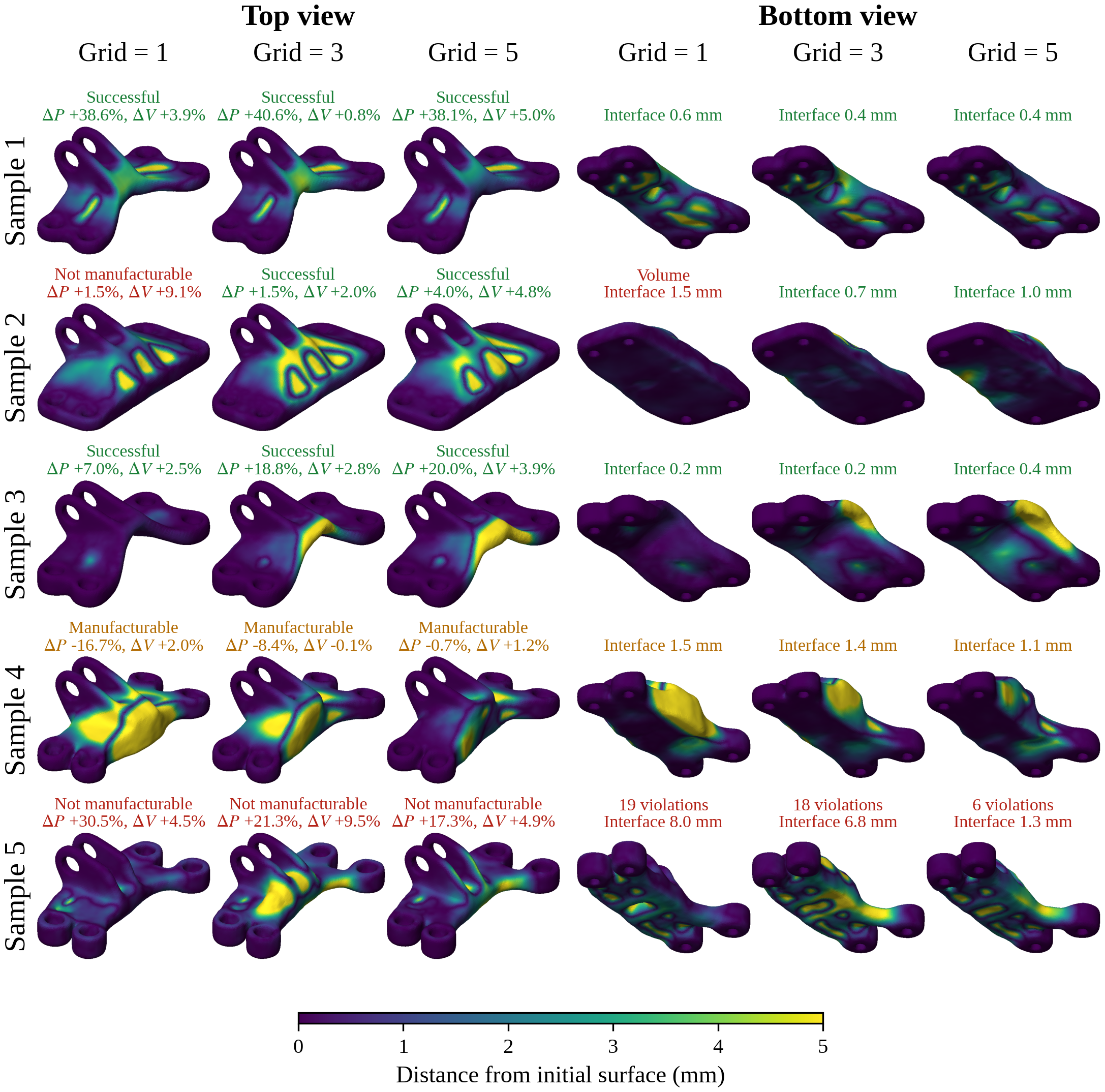}
        \caption{Optimized designs, viewed from above and from below}
        \label{fig:exp_optimized}
    \end{subfigure}
    \caption{Example CNC designs for $Grid=1, 3, 5$. Optimized designs are colored by the distance from the initial surface (0 to 5\,mm), with any remaining violations in the colors of (a); the text above each design gives the checker result, $\Delta P$, $\Delta V$, and the largest deviation of the interfaces; a manufacturable design is successful if this deviation is at most 1\,mm (green) and is otherwise marked in orange; designs that are not manufacturable are marked in red. Sample 5 is a bracket that no grid makes manufacturable.}
    \label{fig:exp_results}
\end{figure}

\begin{figure}[pos=htbp]
    \centering
    \includegraphics[width=\textwidth]{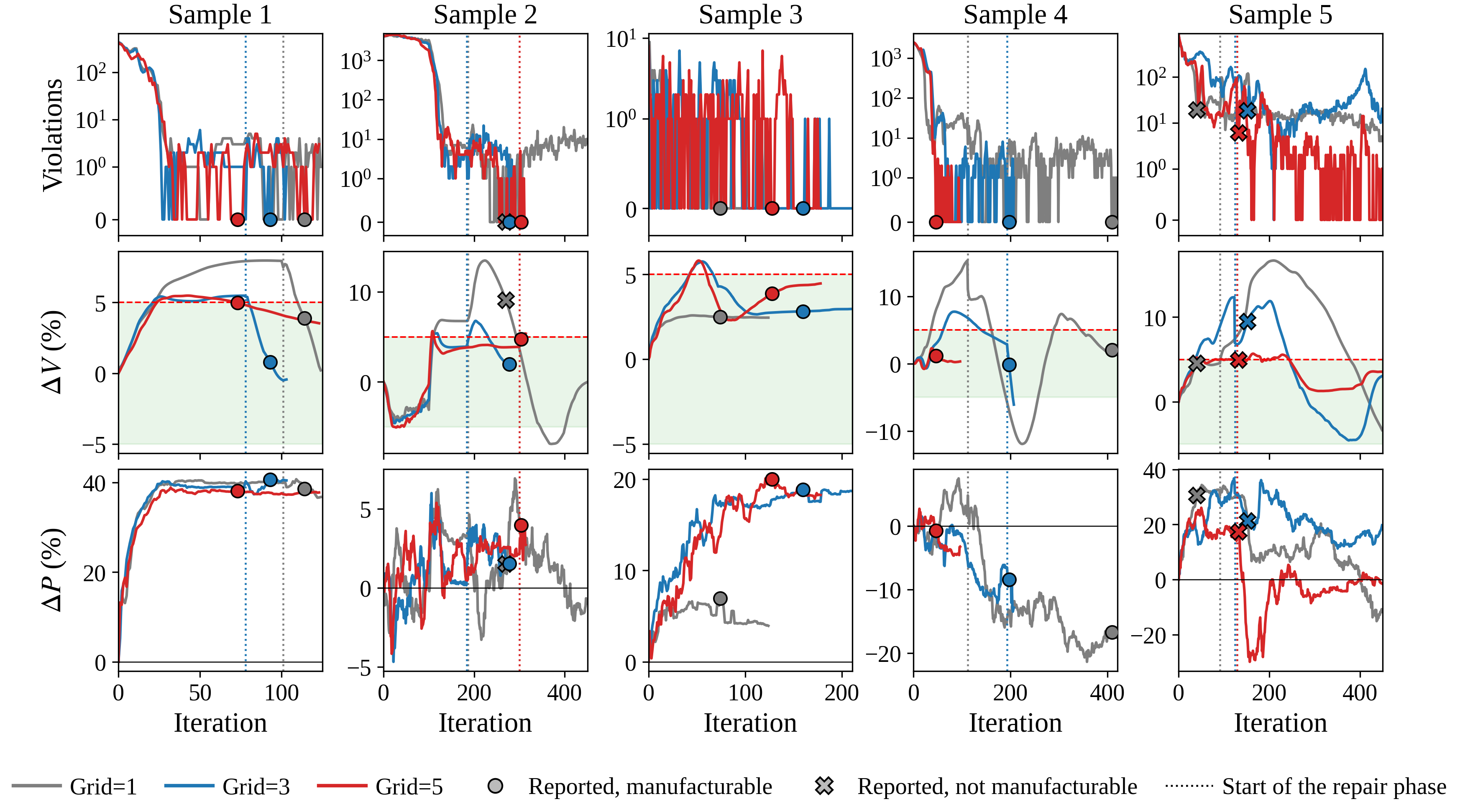}
    \caption{Optimization histories of the example brackets for $Grid=1, 3, 5$: number of violating vertices (undercut, tool access, and thickness; symmetric log scale), volume change (band of $\pm 5\%$ shaded), and $\Delta P$. Circles mark the reported iterates of the designs that the checker judges manufacturable, crosses those of the other designs, and dotted lines the start of the repair phase.}
    \label{fig:opt_results}
\end{figure}

Figures~\ref{fig:exp_results} and~\ref{fig:opt_results} show the optimization of five brackets as examples: the violations are removed by filling or opening the regions concerned, the volume is kept near the band, and the interfaces stay close to their initial geometry.
All quantitative statements below refer to the 150 brackets.

\begin{table}[pos=htbp]
\caption{CNC results over 150 brackets, evaluated by the independent checker. Manufacturable: no undercut, tool, or thickness violation and $\Delta V \le 5\%$. Interfaces preserved: largest deviation of the interface surfaces at most 1\,mm. Successful: both. $\Delta P$: mean $\pm$ standard deviation and median over all 150 designs, and median over the successful designs; $\Delta V$: median over the successful designs; iterations: median including the repair phase.}
\label{tab:largescale}
\centering
\begin{adjustbox}{max width=\textwidth}
\begin{tabular}{@{}lrrrrrrrr@{}}
\toprule
 & \multicolumn{1}{c}{Successful} & \multicolumn{1}{c}{Manufacturable} & \multicolumn{1}{c}{Interfaces} & \multicolumn{2}{c}{$\Delta P$ (\%), all} & $\Delta P$ (\%) & $\Delta V$ (\%) & Iterations \\
 & & & \multicolumn{1}{c}{preserved} & mean $\pm$ std & median & succ., median & succ., median & median \\
\midrule
$Grid=1$ & 75/150 (50.0\%) & 92 (61.3\%) & 84 (56.0\%) & $9.2 \pm 18.5$ & 3.1 & 1.8 & 1.4 & 215 \\
$Grid=3$ & 84/150 (56.0\%) & 106 (70.7\%) & 91 (60.7\%) & {\boldmath $9.7 \pm 17.2$} & 4.6 & 3.9 & 2.1 & 167  \\
$Grid=5$ & \textbf{94/150 (62.7\%)} & \textbf{107 (71.3\%)} & \textbf{109 (72.7\%)} & $8.6 \pm 16.3$ & \textbf{5.3} & \textbf{4.8} & 3.1 & \textbf{150}  \\
\bottomrule
\end{tabular}
\end{adjustbox}
\end{table}

\begin{table}[pos=htbp]
\caption{Paired comparisons of the CNC designs between grid resolutions on the same brackets. Successful, manufacturable: brackets that meet the criterion only with the first setting against only with the second (McNemar test). $\Delta P$: median paired difference in percentage points on the brackets that are successful with both settings ($n$; Wilcoxon signed-rank test). $p$: unadjusted; $p_{\text{H}}$: Holm-adjusted over the three comparisons of each row. Bold: significant ($p < 0.05$) in favor of the finer grid.}
\label{tab:paired_cnc}
\centering
\begin{adjustbox}{max width=\textwidth}
\begin{tabular}{@{}lccc@{}}
\toprule
 & $Grid=3$ vs.\ $Grid=1$ & $Grid=5$ vs.\ $Grid=1$ & $Grid=5$ vs.\ $Grid=3$ \\
\midrule
Successful & {\bfseries\boldmath 13 : 4 ($p = 0.049$, $p_{\text{H}} = 0.049$)} & {\bfseries\boldmath 22 : 3 ($p < 10^{-3}$, $p_{\text{H}} < 10^{-3}$)} & {\bfseries\boldmath 12 : 2 ($p = 0.013$, $p_{\text{H}} = 0.026$)} \\
Manufacturable & {\bfseries\boldmath 18 : 4 ($p = 0.004$, $p_{\text{H}} = 0.009$)} & {\bfseries\boldmath 18 : 3 ($p = 0.001$, $p_{\text{H}} = 0.004$)} & 5 : 4 ($p = p_{\text{H}} = 1.0$) \\
$\Delta P$ & {\bfseries\boldmath $+1.15$, $n = 71$ ($p < 10^{-3}$, $p_{\text{H}} < 10^{-3}$)} & {\bfseries\boldmath $+1.89$, $n = 72$ ($p < 10^{-4}$, $p_{\text{H}} < 10^{-4}$)} & $+0.11$, $n = 82$ ($p = p_{\text{H}} = 0.31$) \\
\bottomrule
\end{tabular}
\end{adjustbox}
\end{table}

\begin{figure}[pos=htbp]
    \centering
    \begin{subfigure}[t]{0.3\textwidth}\centering\includegraphics[width=\textwidth]{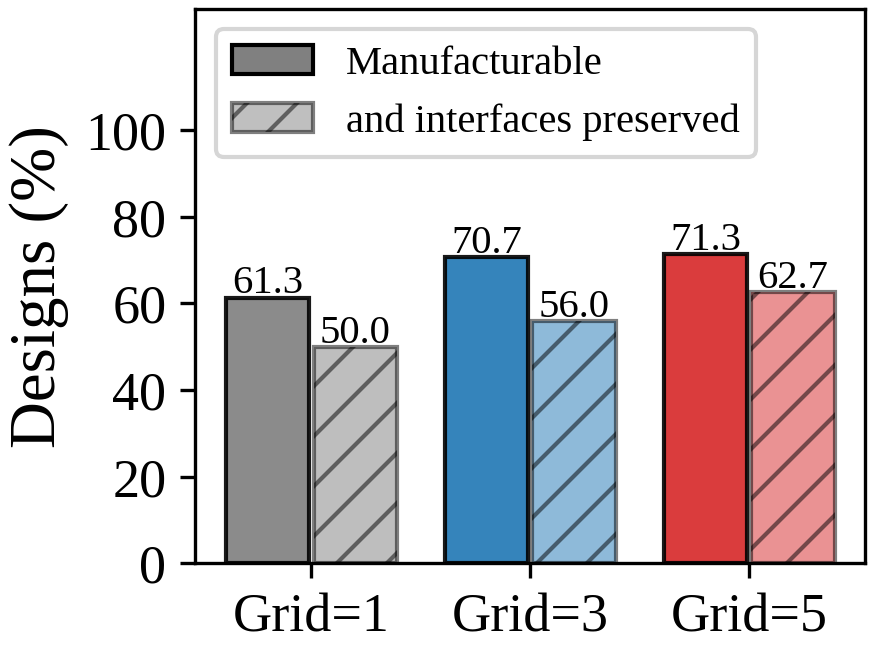}\caption{Manufacturable and successful designs}\label{fig:cnc_rate}\end{subfigure}\hfill
    \begin{subfigure}[t]{0.36\textwidth}\centering\includegraphics[width=\textwidth]{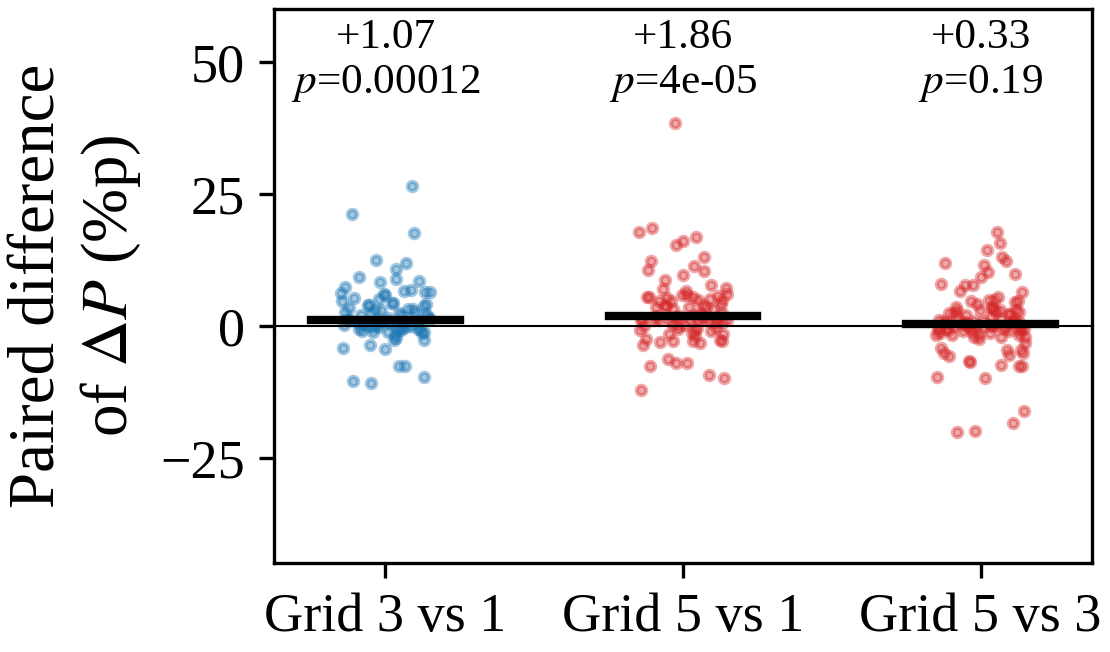}\caption{Paired differences of $\Delta P$}\label{fig:cnc_paired}\end{subfigure}\hfill
    \begin{subfigure}[t]{0.3\textwidth}\centering\includegraphics[width=\textwidth]{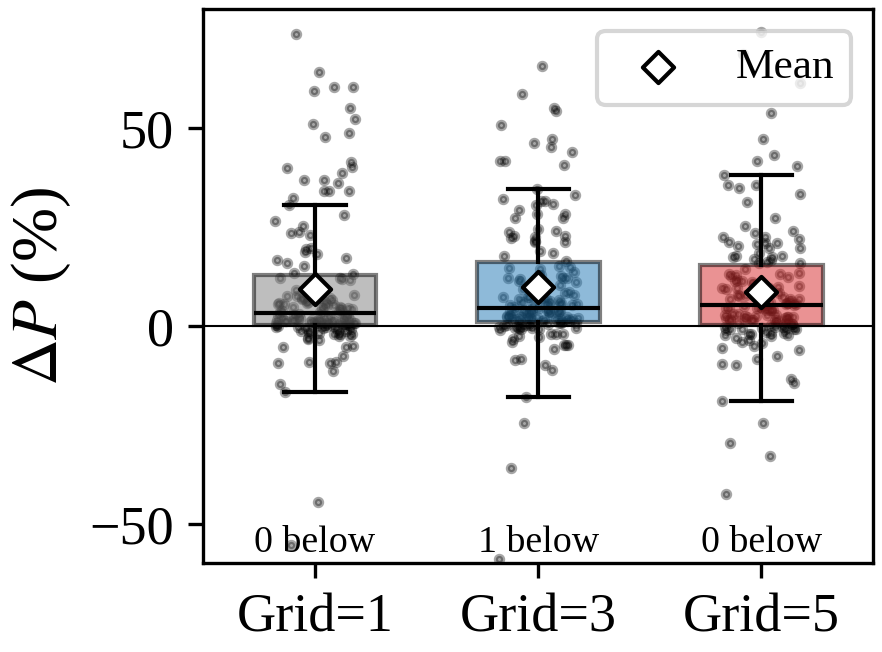}\caption{$\Delta P$ of all designs}\label{fig:cnc_dist}\end{subfigure}
    \caption{CNC results over 150 brackets. (a) Fraction of manufacturable designs (solid) and of successful designs, i.e., manufacturable with interfaces preserved (hatched). (b) Paired differences of $\Delta P$ between grid resolutions on the brackets that are manufacturable with both; bars mark the medians, and the numbers give the medians and the Wilcoxon $p$-values. (c) $\Delta P$ of all designs (boxes: quartiles, whiskers: 1.5 times the interquartile range; diamonds: means; designs below $-60\%$ are counted at the bottom).}
    \label{fig:largescale}
\end{figure}

Tables~\ref{tab:largescale} and~\ref{tab:paired_cnc} and Figure~\ref{fig:largescale} summarize the CNC results.
With the latent grid, the fraction of successful designs, which are manufacturable and keep their interfaces within 1\,mm, rises from 50.0\% ($Grid=1$) to 56.0\% ($Grid=3$) and 62.7\% ($Grid=5$), and each refinement makes more brackets successful than it loses (Table~\ref{tab:paired_cnc}).
The two parts of the criterion behave differently. Both grids make more designs manufacturable than the single latent vector and do not differ from each other, whereas the interfaces are preserved most often at $Grid=5$, so the additional gain of the finest grid comes from the preservation of the interfaces.
On the brackets that are successful with both settings, the performance gain is also larger with the grid, and $Grid=3$ and $Grid=5$ do not differ in this respect.
Over three random seeds, the study gave $75.0 \pm 2.0$, $86.0 \pm 2.6$, and $93.7 \pm 0.6$ successful designs for $Grid = 1, 3, 5$ (mean $\pm$ standard deviation over the seeds). Both grids exceeded $Grid=1$ in every seed ($p \le 0.049$), whereas the difference between $Grid=5$ and $Grid=3$ was significant in one seed only ($p = 0.013$, 0.36, and 0.12) and, over the three seeds together, in the number of seeds in which a bracket is successful (Wilcoxon $p = 0.023$); it is regarded as a tendency.

These rates should be read against the difficulty of the task.
A design counts as manufacturable only if not a single vertex violates any of the three rules within a 5\% volume budget, and a successful design must in addition keep every interface surface within 1\,mm.
Of the 150 initial designs, 143 violate at least one rule and 87 violate all three, and the rules interact: filling an undercut can create a slot that the tool cannot enter, and carving for tool access can thin a wall.
The brackets that do not become manufacturable are mostly those with the most violations, and they too are brought close to manufacturability: the median number of violating vertices of these designs falls from more than 800 initially to 15, 45, and 68 for $Grid = 1, 3, 5$, out of about 20,000 mesh vertices. The larger medians of the finer grids reflect which brackets remain: of the 53 brackets that $Grid=1$ leaves with violations, $Grid=3$ and $Grid=5$ each make 14 manufacturable, 12 and 13 of which $Grid=1$ had left with at most 50 violating vertices. The finer grids thus resolve the near misses, and their remaining failures are concentrated on the most difficult brackets. What they retain is mostly tool-access violations, often together with undercuts or thin regions.

Because the distributions of $\Delta P$ are skewed (Figure~\ref{fig:cnc_dist}), the comparison relies on medians and paired tests.

{\subsection{Ablations}
\label{sec:ablations}

\subsubsection{Interface Term}
\label{sec:interface}

\begin{table}[pos=htbp]
\caption{Change of the functional interface dimensions of the manufacturable CNC designs without and with the interface term ($Grid = 1 / 3 / 5$), measured on the rebuilt meshes: median absolute change and fraction of designs within 0.5 and 1\,mm.}
\label{tab:interface_dims}
\centering
\begin{tabular}{@{}lccc@{}}
\toprule
Dimension & Median change (mm) & Within 0.5\,mm (\%) & Within 1\,mm (\%) \\
\midrule
\multicolumn{4}{@{}l}{\textit{Without the interface term}} \\
Bolt-hole radius & 0.03 / 0.03 / 0.04 & 98 / 97 / 98 & 100 / 99 / 100 \\
Bolt-hole center position & 0.18 / 0.21 / 0.23 & 92 / 92 / 89 & 98 / 98 / 97 \\
Height of the bolt-seat face & 0.37 / 0.35 / 0.69 & 63 / 63 / 37 & 84 / 83 / 60 \\
Clevis bore radius & 0.02 / 0.02 / 0.02 & 97 / 98 / 99 & 99 / 99 / 99 \\
Clevis bore center position & 0.09 / 0.08 / 0.09 & 96 / 97 / 97 & 98 / 98 / 99 \\
Lug thickness & 0.12 / 0.11 / 0.12 & 91 / 91 / 96 & 95 / 100 / 100 \\
\midrule
\multicolumn{4}{@{}l}{\textit{With the interface term}} \\
Bolt-hole radius & 0.01 / 0.01 / 0.01 & 100 / 100 / 100 & 100 / 100 / 100 \\
Bolt-hole center position & 0.03 / 0.03 / 0.02 & 100 / 100 / 100 & 100 / 100 / 100 \\
Height of the bolt-seat face & 0.07 / 0.05 / 0.03 & 99 / 99 / 100 & 100 / 99 / 100 \\
Clevis bore radius & 0.01 / 0.01 / 0.00 & 100 / 100 / 100 & 100 / 100 / 100 \\
Clevis bore center position & 0.02 / 0.02 / 0.02 & 100 / 100 / 100 & 100 / 100 / 100 \\
Lug thickness & 0.02 / 0.02 / 0.01 & 100 / 100 / 100 & 100 / 100 / 100 \\
\bottomrule
\end{tabular}
\end{table}

\begin{table}[pos=htbp]
\caption{Effect of the interface term on the CNC designs ($Grid = 1 / 3 / 5$; 150 brackets each). Interface deviation: largest deviation of the interface surfaces from the initial design, median over designs. Severely degraded: FE displacement more than 50\% larger than that of the initial design (Section~\ref{sec:fem_fail}).}
\label{tab:interface_term}
\centering
\begin{tabular}{@{}lcc@{}}
\toprule
 & Without the term & With the term \\
\midrule
Manufacturable & 105 / 118 / 117 & 92 / 106 / 107  \\
Interface deviation, median (mm) & 2.2 / 2.5 / 4.5 & \textbf{0.92 / 0.65 / 0.51}  \\
Manufacturable with interfaces preserved & 28 / 16 / 6 & \textbf{75 / 84 / 94}  \\
Pass the tool-path simulation with interfaces preserved & 28 / 15 / 7 & \textbf{81 / 87 / 97}  \\
$\Delta P$ of the manufacturable designs, median (\%) & 4.0 / 6.6 / 7.7 & 2.1 / 3.9 / 4.9  \\
Severely degraded in the FE analysis (of 449 and 450 designs) & 15 & \textbf{2}  \\
\bottomrule
\end{tabular}
\end{table}

\begin{figure}[pos=htbp]
    \centering
    \begin{subfigure}[t]{0.42\textwidth}\centering\includegraphics[width=\textwidth]{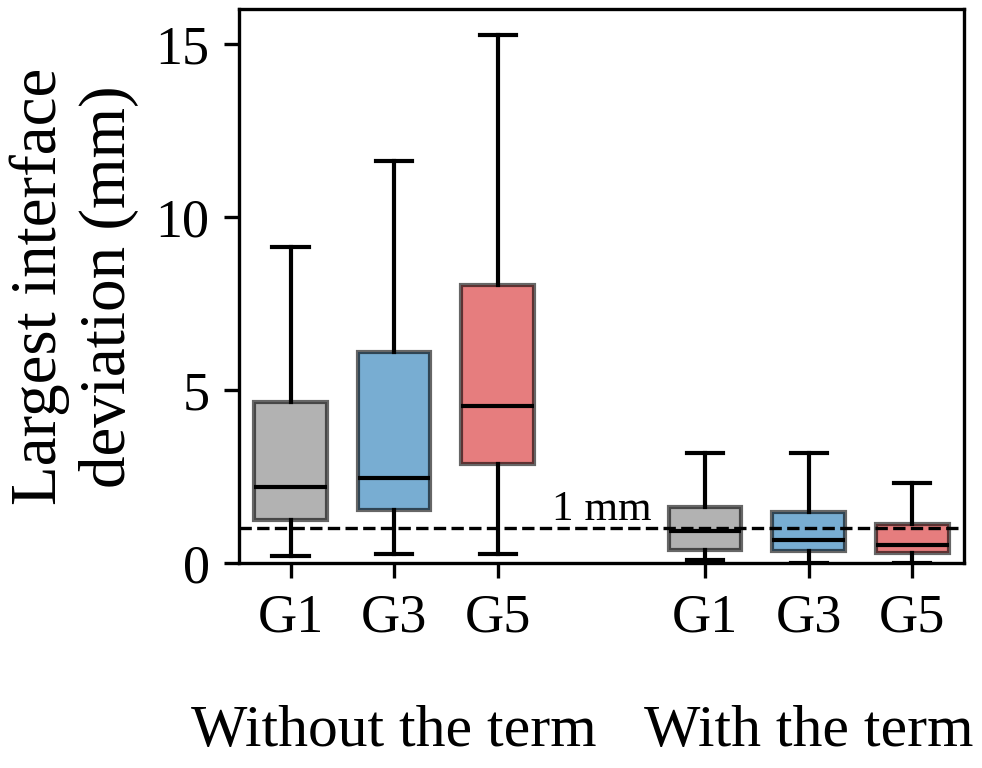}\caption{Largest deviation of the interface surfaces}\label{fig:if_dev}\end{subfigure}\hspace{0.06\textwidth}
    \begin{subfigure}[t]{0.42\textwidth}\centering\includegraphics[width=\textwidth]{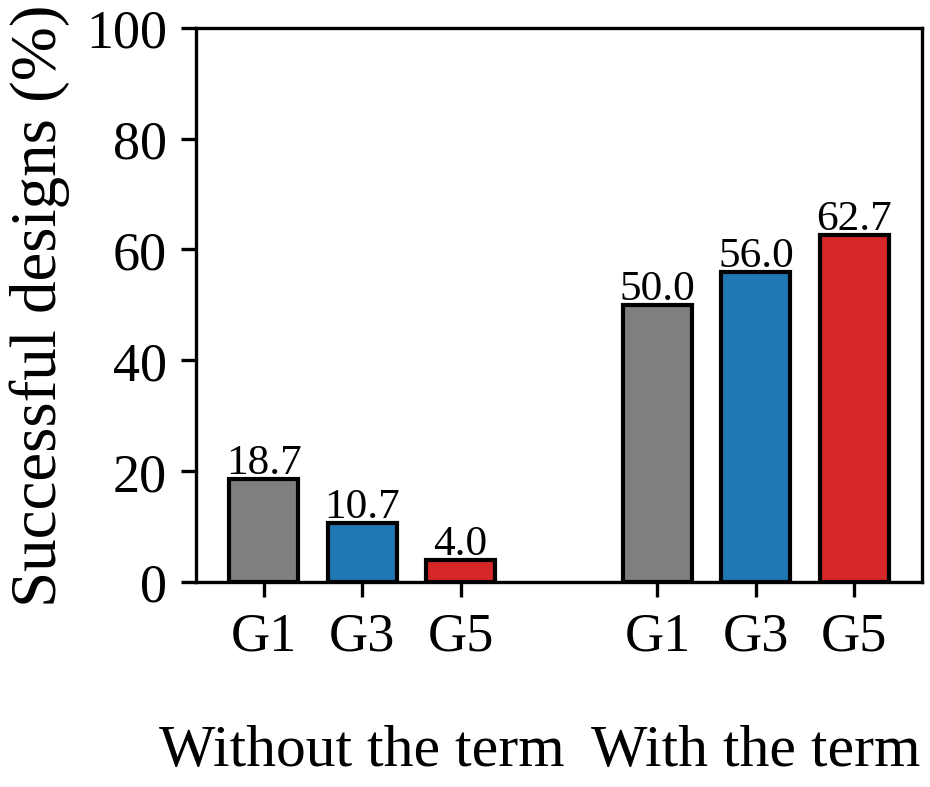}\caption{Successful designs}\label{fig:if_rate}\end{subfigure}
    \caption{Effect of the interface term on the CNC designs of the 150 brackets (G1, G3, G5: $Grid = 1, 3, 5$). (a) Largest deviation of the interface surfaces from the initial design (boxes: quartiles, whiskers: 1.5 times the interquartile range); the dashed line is the 1\,mm threshold. (b) Fraction of successful designs, i.e., manufacturable with interfaces preserved.}
    \label{fig:interface}
\end{figure}

The bolt seats and the clevis are needed for assembly.
The effect of the interface term is examined by an ablation in which the 150 brackets are optimized without it, i.e., with the interface regions only excluded from the modules, and the functional dimensions are measured before and after the optimization (Table~\ref{tab:interface_dims}).
Without the term, the radii and positions of the bolt holes and of the clevis bore and the thickness of the lugs changed little, but the height of the bolt-seat faces moved by a median of up to 0.69\,mm.
Measured over the whole surface of the interface regions, the deviations are larger, and only 28, 16, and 6 of the manufacturable designs keep all interface surfaces within 1\,mm (Table~\ref{tab:interface_term}, Figure~\ref{fig:interface}).
Excluding the interface regions from the modules is therefore not sufficient, and the finer grids, which change the surface more, are affected most.

With the interface term of Eq.~(\ref{eq:cnc_if}), the median of the largest deviation is below 1\,mm for all grids, and every functional dimension, including the height of the bolt-seat faces, stays within 0.5\,mm in at least 99\% of the manufacturable designs.
The order of the grids is the reverse of that without the term: with more variables, the manufacturing rules and the interface term are more often met together.
The term has a price: it restricts the search, so that 10 to 13 fewer designs per grid are manufacturable than without it and the median performance gain of the manufacturable designs is about two to three percentage points lower.
It also prevents most of the designs in which the optimization weakens the loaded interfaces (Section~\ref{sec:fem}).
The ablation thus shows that controlling the enlarged design space with engineering knowledge is as important as enlarging it.
All other results in this paper are obtained with the interface term.

\subsubsection{Number of Design Variables and Spatial Arrangement}
\label{sec:ablation}

\begin{table}[pos=htbp]
\caption{Ablations with matched numbers of design variables (150 brackets each). In the restricted settings, each grid vector moves only in a subspace spanned by the leading principal directions of the dataset codes. In the last two rows, 27 coefficient vectors drive the 125 vectors of a $Grid=5$ field through the trilinear weights of $Grid=3$, either as they are (contiguous) or with the 125 positions permuted at random (shuffled). $p$: McNemar test of the successful designs against the reference of the same block.}
\label{tab:ablation}
\centering
\begin{tabular}{@{}llrrrl@{}}
\toprule
Block & Setting & Variables & Successful & Manufacturable & $p$ \\
\midrule
About 130 & $Grid=1$ (reference) & 128 & \textbf{75} & \textbf{92} & --  \\
 & $Grid=2$, 16 dimensions per vector & 128 & 64 & 77 & 0.019 \\
 & $Grid=3$, 5 dimensions per vector & 135 & 60 & 69 & 0.003 \\
\midrule
About 3,500 & $Grid=3$ (reference) & 3,456 & 84 & 106 & -- \\
 & $Grid=5$, 28 dimensions per vector & 3,500 & \textbf{89} & \textbf{108} & 0.38  \\
 & 27 vectors, contiguous & 3,456 & 82 & 103 & 0.77 \\
 & 27 vectors, shuffled & 3,456 & \textbf{89} & 105 & 0.21$^{\ast}$  \\
\midrule
16,000 & $Grid=5$ & 16,000 & 94 & 107 & -- \\
\bottomrule
\multicolumn{6}{@{}l}{$^{\ast}$ against the contiguous arrangement.}
\end{tabular}
\end{table}

\begin{figure}[pos=htbp]
    \centering\includegraphics[width=0.8\textwidth]{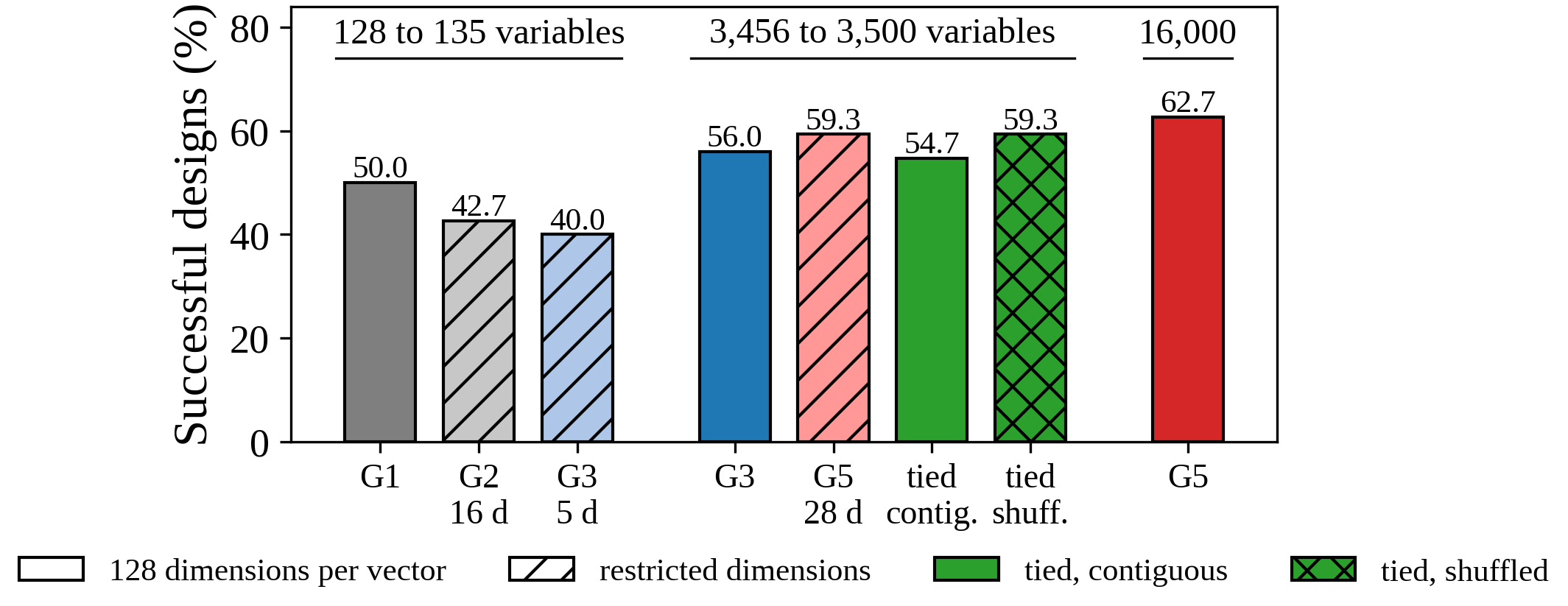}
    \caption{Successful CNC designs against the number of design variables (Table~\ref{tab:ablation}). Settings with similar numbers of variables are grouped. Hatched bars: grid vectors restricted to a subspace; green bars: 27 coefficient vectors driving a $Grid=5$ field (tied), with contiguous or randomly permuted (shuffled) positions. G1 to G5: $Grid = 1$ to 5; d: dimensions per vector.}
    \label{fig:ablation}
\end{figure}

The comparison of $Grid = 1, 3, 5$ changes the number of design variables together with their spatial arrangement.
Three further experiments separate the two (Table~\ref{tab:ablation}, Figure~\ref{fig:ablation}).

First, the number of variables of a grid was reduced to that of the single latent vector by restricting every grid vector to a low-dimensional subspace, spanned by the leading principal directions of the dataset codes (16 dimensions for $Grid=2$ and 5 for $Grid=3$, which cover 67\% and 47\% of the variance of the codes).
With about 130 variables, a partitioned latent code makes fewer designs successful than the single vector, so the number of directions available to each vector matters as well as the total number of variables.

Second, the number of variables of $Grid=5$ was reduced to that of $Grid=3$ (28 dimensions per vector).
The finer partition then does not differ significantly from $Grid=3$, neither in the number of successful designs (Table~\ref{tab:ablation}) nor in $\Delta P$ on common successful brackets ($p = 0.51$).

Third, the spatial arrangement was changed at a fixed number of variables.
The 125 vectors of a $Grid=5$ field were driven by 27 coefficient vectors through the trilinear weights of a $Grid=3$ field, which reproduces $Grid=3$, and the assignment of the 125 positions was then permuted at random, so that each variable acts on scattered positions instead of a contiguous region.
The difference was not statistically significant, neither in the number of successful designs (Table~\ref{tab:ablation}) nor in $\Delta P$ on common manufacturable brackets ($p = 0.22$).

Within these experiments, the gains follow the design freedom that the partition provides.
The contribution of the latent grid is thus the design freedom that it adds, and the spatial partition is the means of adding it: the latent dimension of a trained auto-decoder is fixed, and placing several codes in space is a way to obtain more variables without retraining, with every variable remaining a code of the learned shape model and without a measurable increase of the cost per iteration (Section~\ref{sec:cost}).
Because each of these variables is tied to a region, the gradients of the surrogate and of the manufacturing modules act on the latent vectors of the regions that have to change.
One benefit of the partition persisted at a matched number of variables: the restricted $Grid=3$ reached a larger $\Delta P$ than $Grid=1$ on common manufacturable brackets (median of $3.8\%$ against $1.5\%$, $p = 0.001$), but the restricted $Grid=2$ did not ($p \ge 0.23$), so this observation is not generalized.
The ablations have limitations: the subspaces are the principal directions of the dataset codes, a single random permutation was used, and representations other than a latent grid with a comparable number of variables were not compared.
}

\subsection{Extension to Additive Manufacturing}
\label{sec:am_exp}

To examine whether the framework transfers to a different process, the CNC modules are replaced with the AM modules; the auto-decoder, the surrogate, the performance measure, the IFT pathway, the volume handling, and the grid resolutions are kept.
The self-support angle is $\alpha_s = 45^\circ$ and the build platform is fixed to the minimum $z$-coordinate of each initial design.
The same 150 brackets are optimized once each, and all criteria are evaluated by an independent check of the rebuilt designs, as in the CNC study.
Of the initial designs, 138 require support, 78 have thermal-bottleneck layers, and 39 have material in the clearance zones of the interfaces.

\begin{table}[pos=htbp]
\caption{AM results over 150 brackets ($w_{\text{s}} = 5$), from the independent check. Successful: feasible (no material in the clearance zones, no thermal-bottleneck layer, $\Delta V \le 5\%$) and support measure reduced by at least 90\%. Support reduction: mean over all designs; $\Delta P$ and $\Delta V$: over the successful designs.}
\label{tab:am}
\centering
\begin{tabular}{@{}lrrrrr@{}}
\toprule
 & Successful & Support reduction & $\Delta P$ (\%) & $\Delta P$ (\%) & $\Delta V$ (\%) \\
 & & mean (\%) & mean $\pm$ std & median & median \\
\midrule
$Grid=1$ & 122/150 (81.3\%) & 92.0 & $9.7 \pm 21.3$ & 4.5 & 3.0 \\
$Grid=3$ & 138/150 (92.0\%) & 96.5 & $12.3 \pm 22.3$ & 5.4 & 2.4 \\
$Grid=5$ & \textbf{144/150 (96.0\%)} & \textbf{98.1} & {\boldmath $12.5 \pm 23.5$} & \textbf{6.9} & 2.6  \\
\bottomrule
\end{tabular}
\end{table}

\begin{table}[pos=htbp]
\caption{Paired comparisons of the AM designs between grid resolutions on the same brackets. Rate: brackets that are successful only with the first setting against only with the second (McNemar test). Support: mean paired difference of the reduction of the support measure over all designs; $\Delta V$, $\Delta P$: median paired difference in percentage points on the brackets that are successful with both settings ($n$; Wilcoxon signed-rank test). $p$: unadjusted; $p_{\text{H}}$: Holm-adjusted over the three comparisons of each row. Bold: significant ($p < 0.05$) in favor of the finer grid.}
\label{tab:paired_am}
\centering
\begin{adjustbox}{max width=\textwidth}
\begin{tabular}{@{}lccc@{}}
\toprule
 & $Grid=3$ vs.\ $Grid=1$ & $Grid=5$ vs.\ $Grid=1$ & $Grid=5$ vs.\ $Grid=3$ \\
\midrule
Rate & {\bfseries\boldmath 18 : 2 ($p < 10^{-3}$, $p_{\text{H}} < 10^{-3}$)} & {\bfseries\boldmath 23 : 1 ($p < 10^{-5}$, $p_{\text{H}} < 10^{-4}$)} & {\bfseries\boldmath 6 : 0 ($p = p_{\text{H}} = 0.031$)} \\
Support & {\bfseries\boldmath $+4.5$ ($p < 10^{-5}$, $p_{\text{H}} < 10^{-5}$)} & {\bfseries\boldmath $+6.1$ ($p < 10^{-7}$, $p_{\text{H}} < 10^{-6}$)} & {\bfseries\boldmath $+1.7$ ($p < 10^{-3}$, $p_{\text{H}} < 10^{-3}$)} \\
$\Delta V$ & $-0.67$, $n = 120$ ($p < 10^{-4}$, $p_{\text{H}} < 10^{-3}$) & $-0.52$, $n = 121$ ($p = 0.003$, $p_{\text{H}} = 0.006$) & $+0.03$, $n = 138$ ($p = p_{\text{H}} = 0.54$) \\
$\Delta P$ & {\bfseries\boldmath $+0.71$, $n = 120$ ($p = 0.007$, $p_{\text{H}} = 0.020$)} & $+0.13$, $n = 121$ ($p = p_{\text{H}} = 0.31$) & $-0.92$, $n = 138$ ($p = 0.015$, $p_{\text{H}} = 0.030$) \\
\bottomrule
\end{tabular}
\end{adjustbox}
\end{table}

\begin{figure}[pos=htbp]
    \centering
    \begin{subfigure}{\textwidth}
        \centering\includegraphics[width=0.72\textwidth]{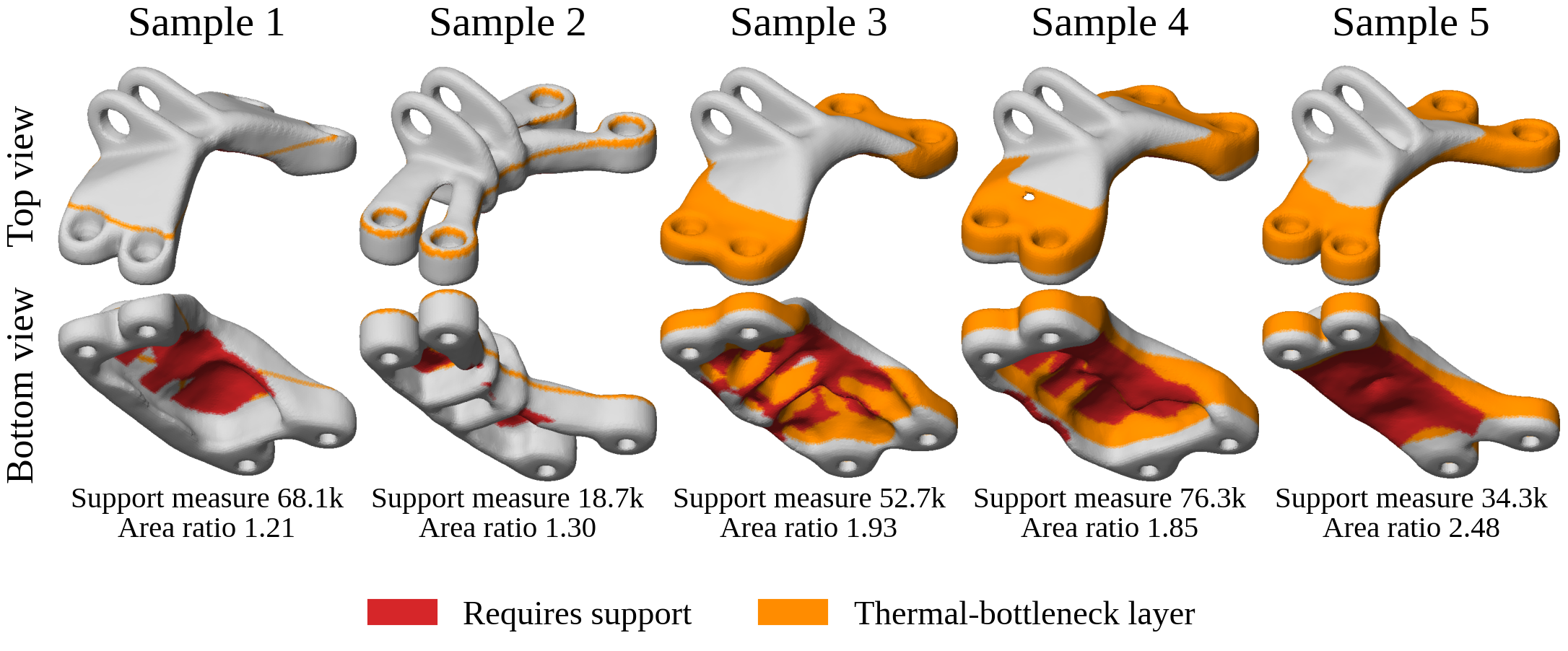}
        \caption{Initial designs: surfaces that require support (red) and thermal-bottleneck layers (orange), with the support measure $S$ and the largest ratio of a layer area to the narrowest layer below it (bottleneck if above $\kappa_{\text{th}} = 1.2$)}
        \label{fig:am_initial}
    \end{subfigure}
    \begin{subfigure}{\textwidth}
        \centering\includegraphics[height=0.61\textheight,width=\textwidth,keepaspectratio]{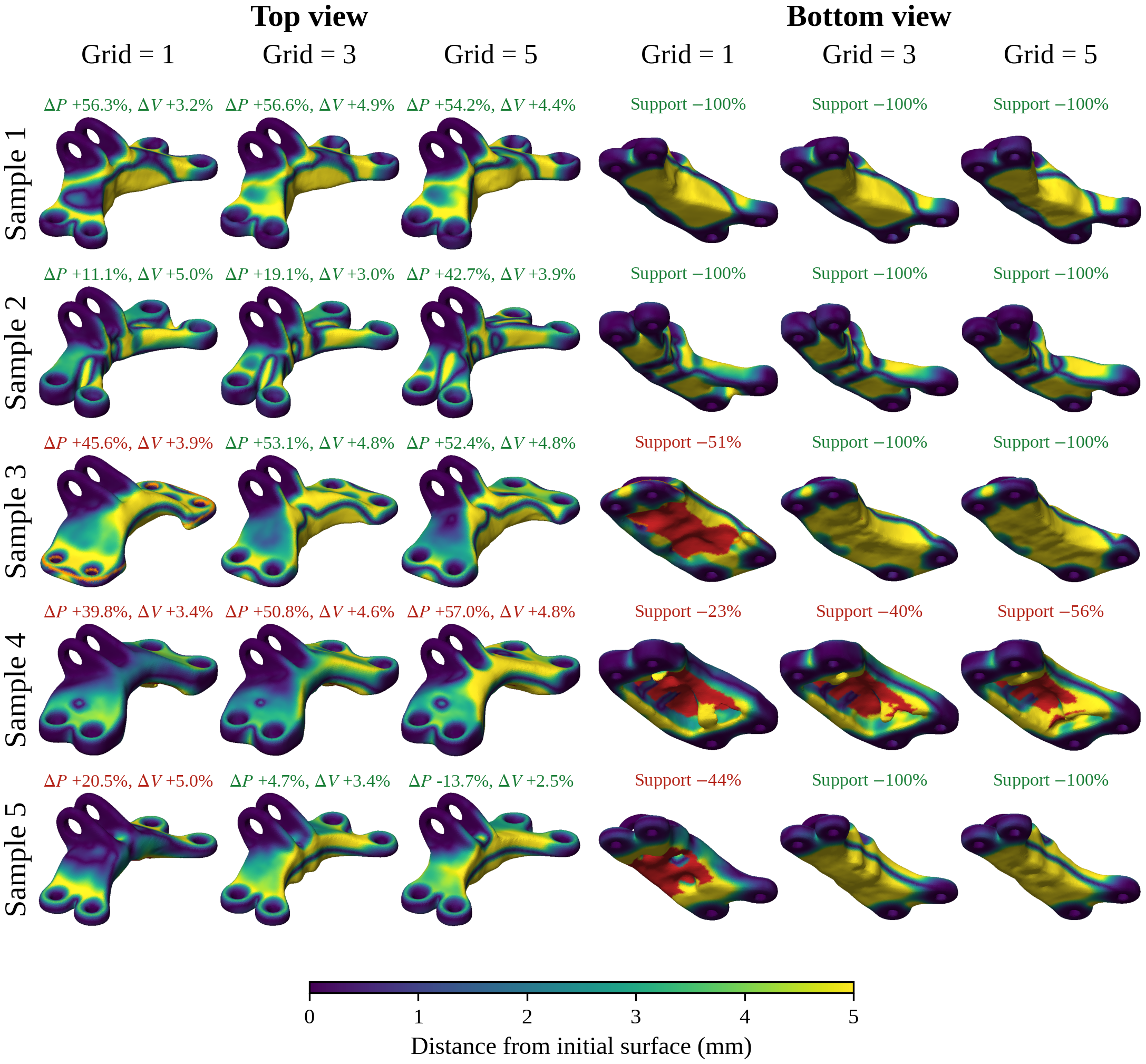}
        \caption{Optimized designs, viewed from above and from below the build platform}
        \label{fig:am_optimized}
    \end{subfigure}
    \caption{Example AM designs for $Grid = 1, 3, 5$ ($w_{\text{s}} = 5$). Optimized designs are colored by the distance from the initial surface, with surfaces that still require support in red; support reductions below 90\% are marked in red. Support reductions are from the independent check.}
    \label{fig:am_meshes}
\end{figure}

\begin{figure}[pos=htbp]
    \centering
    \begin{subfigure}{0.3\textwidth}
        \includegraphics[width=\textwidth]{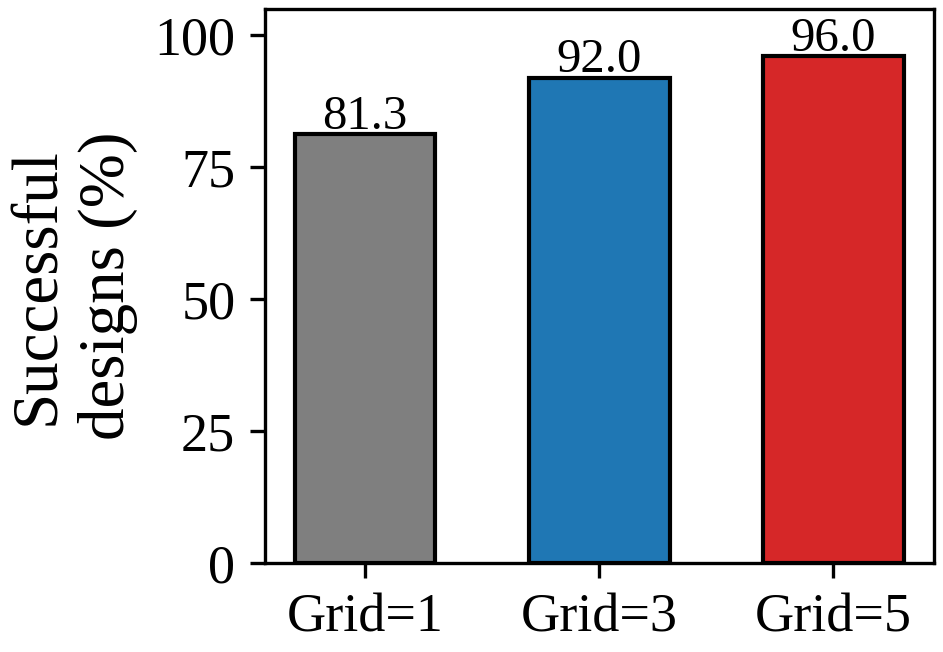}
        \caption{Successful designs}
        \label{fig:am_rate}
    \end{subfigure}
    \hfill
    \begin{subfigure}{0.34\textwidth}
        \includegraphics[width=\textwidth]{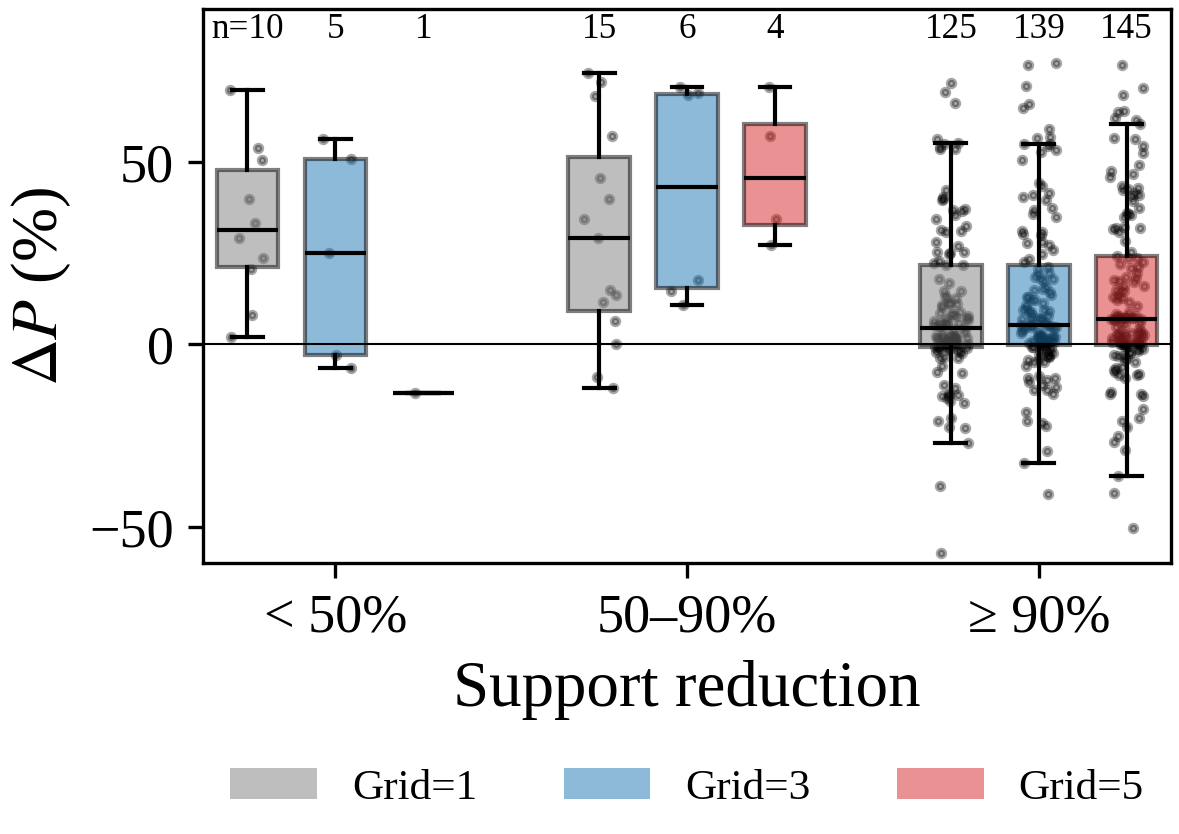}
        \caption{$\Delta P$ by support reduction}
        \label{fig:am_bins}
    \end{subfigure}
    \hfill
    \begin{subfigure}{0.34\textwidth}
        \includegraphics[width=\textwidth]{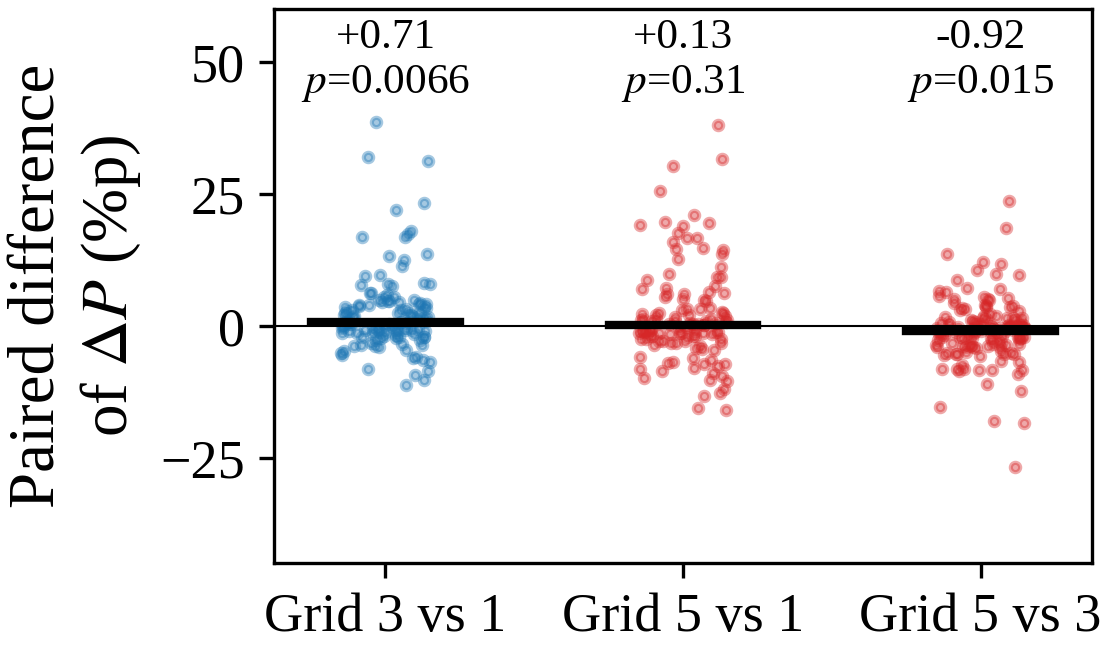}
        \caption{Paired differences of $\Delta P$}
        \label{fig:am_paired}
    \end{subfigure}
    \caption{AM results over 150 brackets ($w_{\text{s}} = 5$). (a) Fraction of successful designs. (b) $\Delta P$ of all designs grouped by support reduction (the numbers give the designs per group). (c) Paired differences of $\Delta P$ on the brackets that are successful with both grids; bars mark the medians.}
    \label{fig:am_results}
\end{figure}

Figure~\ref{fig:am_meshes} shows example designs, and Tables~\ref{tab:am} and~\ref{tab:paired_am} and Figure~\ref{fig:am_results} summarize the results.
Almost all designs satisfy the clearance zones, the thermal bottlenecks, and the volume budget (140, 145, and 148 of 150 for $Grid = 1, 3, 5$); the grids differ in how far they remove the support.
The fraction of successful designs increases with every refinement of the grid, from 81.3\% ($Grid=1$) to 92.0\% ($Grid=3$) and 96.0\% ($Grid=5$), and every step is significant (Table~\ref{tab:paired_am}). These rates are defined with the support measure $S$, a geometric proxy; they are checked against the support volume of a slicer in Section~\ref{sec:slicer}.
The finer grids reduce the support measure further and with less material than the single latent vector (Table~\ref{tab:paired_am}).

Because the support is minimized as an objective rather than enforced as a constraint, the optimizer can trade support against displacement (Eq.~(\ref{eq:am_objective})).
Designs that keep much of their support indeed reach larger predicted gains (Figure~\ref{fig:am_bins}), and most of them come from $Grid=1$ (25 of 41), so averaging $\Delta P$ over all designs would credit $Grid=1$ for the support it fails to remove; the performance is therefore compared over the successful designs.
Their median $\Delta P$ increases with the grid (Table~\ref{tab:am}), but on common successful brackets only $Grid=3$ improves on $Grid=1$, and $Grid=5$ is slightly below $Grid=3$ (Table~\ref{tab:paired_am}).
Part of the higher median of $Grid=5$ thus comes from the additional, harder brackets that only $Grid=5$ turns into successful designs, and on common brackets the finest grid trades a small amount of predicted performance for the last few percent of support.
The AM study thus shows that the pipeline transfers to a different process by replacing its modules and objective and adapting a few procedure settings.
In AM, the benefit of the finer grid is concentrated on the brackets in which support and thermal bottlenecks have to be resolved together.

\subsection{Verification}
\label{sec:fem}

\begin{figure}[pos=htbp]
    \centering
    \begin{subfigure}{0.32\textwidth}
        \includegraphics[width=\textwidth]{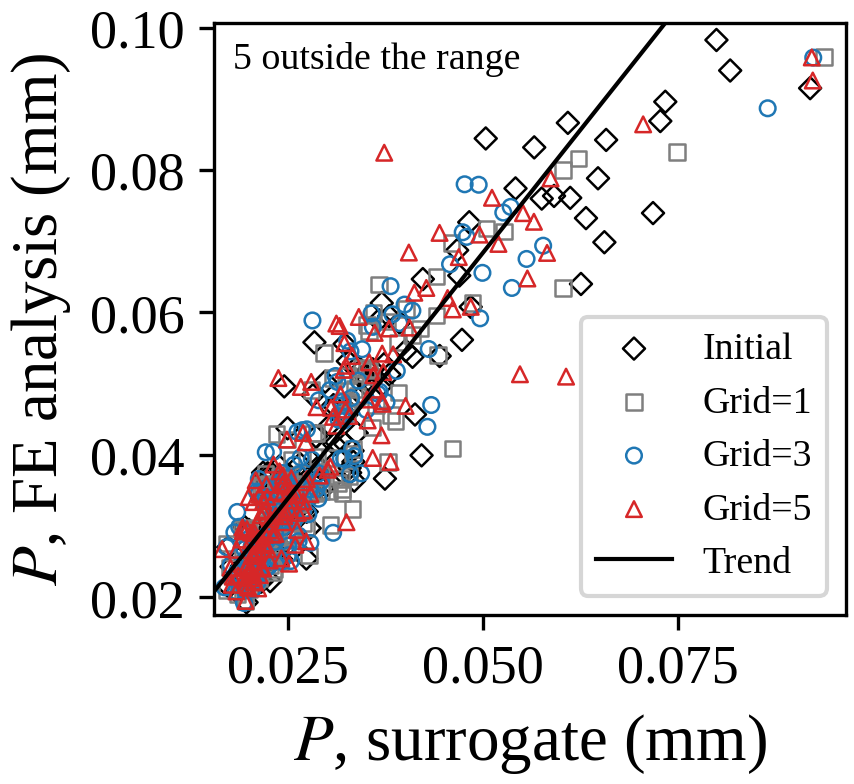}
        \caption{CNC}
        \label{fig:fem_cnc}
    \end{subfigure}
    \hfill
    \begin{subfigure}{0.32\textwidth}
        \includegraphics[width=\textwidth]{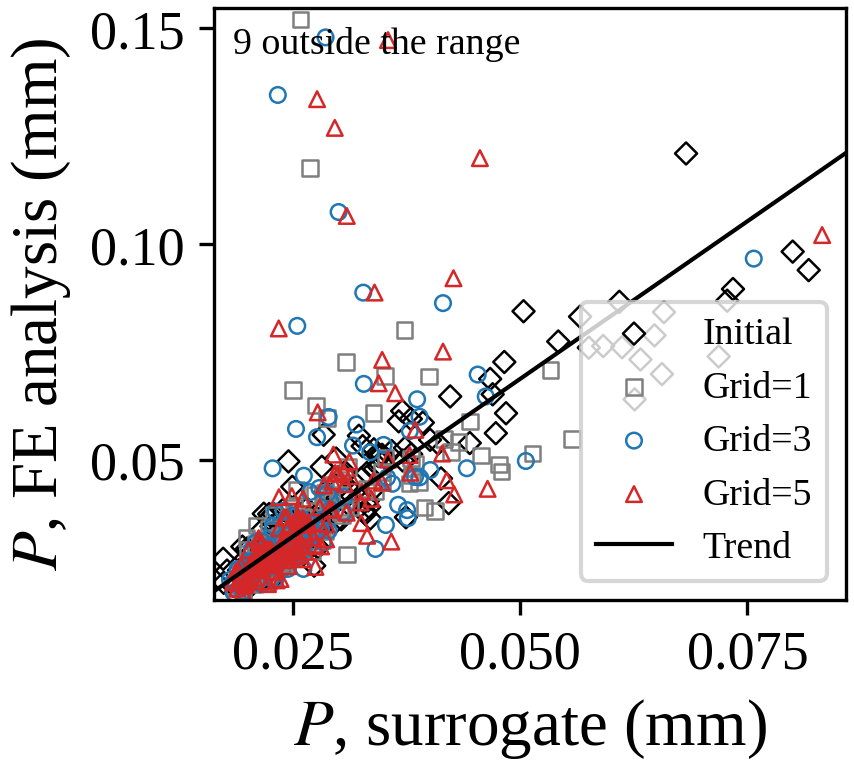}
        \caption{AM}
        \label{fig:fem_am}
    \end{subfigure}
    \hfill
    \begin{subfigure}{0.32\textwidth}
        \includegraphics[width=\textwidth]{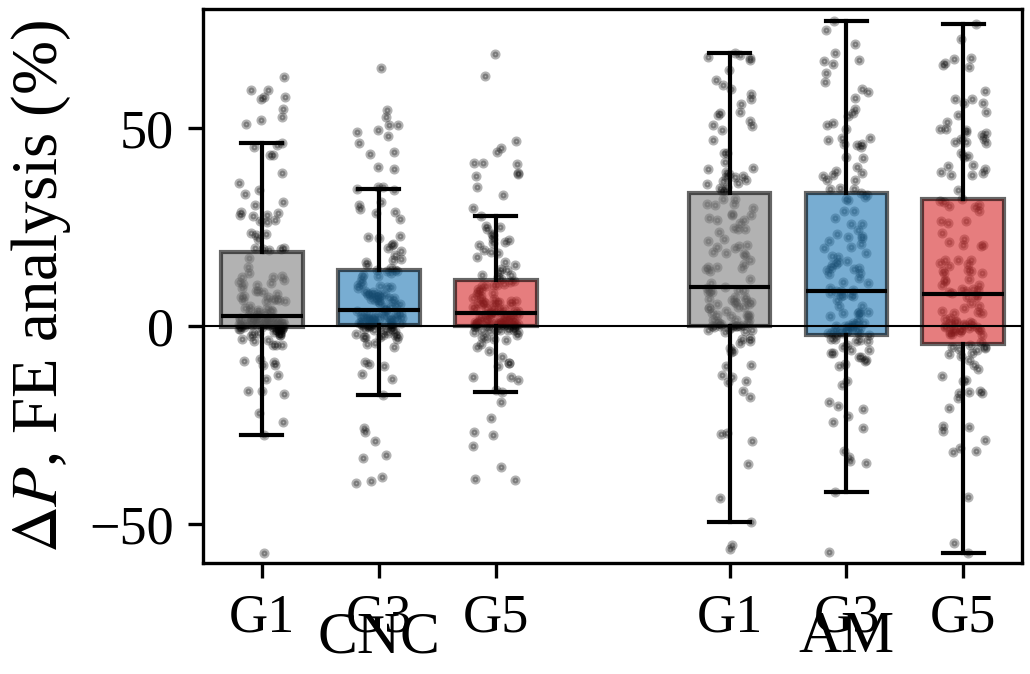}
        \caption{FE $\Delta P$ by grid}
        \label{fig:fem_grid}
    \end{subfigure}
    \caption{FE verification over all 150 brackets. (a, b) Top-decile displacement $P$ predicted by the surrogate against $P$ from FE analysis for the initial designs and the CNC and AM designs of $Grid = 1, 3, 5$; the line is a robust linear trend (Theil--Sen), and the few designs outside the plotted range are counted in each panel. (c) FE $\Delta P$ by grid resolution (all designs; boxes: quartiles, whiskers: 1.5 times the interquartile range).}
    \label{fig:fem}
\end{figure}

\begin{table}[pos=htbp]
\caption{FE verification over 150 brackets: median paired difference of $\Delta P$ (percentage points) between grid resolutions on the brackets whose designs are successful with both settings, from FE analysis and from the surrogate (Wilcoxon $p$ in parentheses). For this comparison, the surrogate was re-evaluated on the same exported meshes as the FE analysis, which explains the small differences from the values of Tables~\ref{tab:paired_cnc} and~\ref{tab:paired_am}. All differences with $p < 0.05$ remain significant after Holm adjustment within each block and column ($p_{\text{H}} \le 0.043$). Bold: significant ($p < 0.05$) in favor of the finer grid.}
\label{tab:fem}
\centering
\begin{tabular}{@{}llrrr@{}}
\toprule
 & Comparison & $n$ & FE analysis & Surrogate \\
\midrule
CNC & $Grid=3$ vs.\ $Grid=1$ & 71 & {\bfseries\boldmath $+0.71$ ($p = 0.021$)} & {\bfseries\boldmath $+1.16$ ($p < 10^{-3}$)} \\
    & $Grid=5$ vs.\ $Grid=1$ & 72 & {\bfseries\boldmath $+1.10$ ($p = 0.004$)} & {\bfseries\boldmath $+1.89$ ($p < 10^{-4}$)} \\
    & $Grid=5$ vs.\ $Grid=3$ & 82 & $+0.34$ ($p = 0.34$) & $+0.12$ ($p = 0.31$) \\
\midrule
AM  & $Grid=3$ vs.\ $Grid=1$ & 120 & $-1.50$ ($p = 0.005$) & {\bfseries\boldmath $+0.66$ ($p = 0.007$)} \\
    & $Grid=5$ vs.\ $Grid=1$ & 121 & $-1.17$ ($p = 0.002$) & $+0.14$ ($p = 0.32$) \\
    & $Grid=5$ vs.\ $Grid=3$ & 138 & $-0.88$ ($p = 0.004$) & $-0.89$ ($p = 0.015$) \\
\bottomrule
\end{tabular}
\end{table}

\subsubsection{FE Analysis and Comparison with the Surrogate}
The initial designs and all optimized CNC and AM designs of the 150 brackets (1,050 analyses) were analyzed with the FE pipeline of DeepJEB, with the same mesh generation, material, load case, and boundary conditions as the dataset labels.
The performance measure of Eq.~(\ref{eq:perf}) was evaluated on the FE displacement field at the vertices of the same surface mesh, with the same set of vertices for the FE analysis and the surrogate.
For the 150 initial designs, which are reconstructions of the auto-decoder rather than the original meshes, the surrogate ranks the performance $P$ in the same order as the FE analysis (Spearman correlation 0.93) but predicts values that are lower by a median of 22\%.
Including the optimized designs, the correlation is 0.90 for CNC and 0.87 for AM (Figure~\ref{fig:fem}a, b).
The correlation decreases as the designs move away from the dataset geometries on which the surrogate was trained: the initial designs are reconstructions of these geometries, the CNC designs change the surface by about 0.5\,mm on average, and the AM designs, in which material is grown in place of the support, by about 1.8\,mm.
With a correlation of at least 0.87 for all sets, the surrogate still orders the designs by performance largely as the FE analysis does.
A proportional offset of this kind cancels in the relative change $\Delta P$, but errors that change with the geometry do not.
The changes of performance are predicted less accurately; the sign of $\Delta P$ agrees for 75\% of the CNC designs and 68\% of the AM designs.
The changes caused by the optimization are small compared with the differences between brackets, so the error of the surrogate affects their order more, which is why the comparisons below are made on the FE results.

For CNC, the FE analysis supports the conclusions drawn from the surrogate (Table~\ref{tab:fem}).
On the brackets that are successful with both settings, the FE $\Delta P$ is larger with the grid than with the single latent vector, and $Grid=3$ and $Grid=5$ do not differ; the differences are smaller than those predicted by the surrogate.
The median FE $\Delta P$ of the successful designs is 0.9, 2.2, and 3.0\% for $Grid = 1, 3, 5$, and 68, 77, and 81\% of them are stiffer than the initial design; counting only designs that are successful and not less stiff than the initial design in the FE analysis, the rate is 34.0, 43.3, and 50.7\% of the 150 brackets.

For AM, the FE analysis and the surrogate disagree on the small differences between the grids: on the brackets that are successful with both settings, the FE $\Delta P$ is lower with the grid than with the single latent vector, whereas the surrogate predicted equal or better values (Table~\ref{tab:fem}).
The median FE $\Delta P$ of the successful designs nevertheless remains positive for all grids (6.7, 7.8, and 7.6\%).
The finer grids thus remove more support with less material at a small cost in stiffness, consistent with the larger departure of the AM designs from the dataset geometries noted above.

\subsubsection{Reliability of Surrogate-Based Optimization}\label{sec:fem_fail}
An optimizer can exploit the errors of a surrogate, so the designs that are severely degraded, i.e., whose FE displacement is more than 50\% larger than that of the initial design while the surrogate predicts an improvement or a small change, were examined.
Among the CNC designs optimized without the interface term, 15 of the 449 analyzed designs are severely degraded, 11 of them at $Grid=5$. In 9 of them the wall of the clevis bore, which carries the load, is reduced to between 2 and 70\% of its initial area, a change that lies outside the geometries on which the surrogate was trained. With the interface term, 2 of the 450 designs are (McNemar $p = 0.001$), neither of them a successful design.
In the AM study, 22 of the 450 designs are severely degraded (6, 7, and 9 for $Grid = 1, 3, 5$), although the clevis is preserved. They come from 10 of the 150 brackets, all among the lightest third (at most 209\,cm$^3$), and the initial volume alone separates them with an area under the receiver operating characteristic curve of 0.94 (a post hoc analysis). Of the 22 designs, 20 are counted as successful in the AM study, because the AM criterion has no structural part; without them, the successful rates are 77.3, 88.0, and 90.7\% for $Grid = 1, 3, 5$.

In both studies, the degradation occurs where the search departs far from the initial geometry, which the interface term prevents at the loaded interfaces. To investigate the relationship between material removal and structural reliability in AM, the 10 brackets were also optimized with a bound on the removal of material, which requires points at a depth $\delta_r$ below the initial surface to stay inside the part. With $\delta_r = 1$, 2, 3, and 4\,mm, 0, 0, 3, and 3 of the 30 designs are severely degraded, against 22 without the bound, while 3, 12, 18, and 22 of them remain feasible with a reduction of the support measure of at least 90\%, against 26. In light brackets, the removal of support and the stiffness therefore compete, and the bound sets the balance between them.

The predictive uncertainty of the surrogate was assessed with a deep ensemble \cite{lakshminarayanan2017simple} of five models, the surrogate used in the optimization and four further models trained with other random seeds (coefficient of determination on the test brackets between 0.927 and 0.937), which were evaluated on all 1,469 designs with an FE result.
The spread of the predicted change of the displacement over the models grows with the error of the single surrogate against the FE analysis (Spearman correlation 0.53) and identifies the severely degraded designs, with an area under the curve of 0.91 for CNC without the interface term and of 0.90 for AM; the tenth of the designs with the largest spread contains 11 of the 15 and 15 of the 22. The mean of the five models is also closer to the FE analysis than the single surrogate (median error of the predicted change 4.7 against 6.5 percentage points).
The influence of this uncertainty on the optimization was evaluated by using the mean of the five predictions plus their standard deviation as the performance term: of the 30 AM designs of the 10 brackets, 14 are then severely degraded, against 22, also with a second random seed, whereas in CNC the change is not larger than the variation between repeated runs.

Engineering-informed constraints on the search space were thus the more effective means of maintaining structural reliability, and the designs at risk can be identified without FE analysis, by the mean surface deviation in CNC (area under the curve of 0.94 without the interface term), by the initial volume in AM, or by the spread of an ensemble; such designs are to be verified by FE analysis.

\subsubsection{Support Volume from a Slicer}
\label{sec:slicer}\label{sec:verify}

The manufacturing measures are computed with the same geometric rules that drive the optimization.
They were therefore checked on the exported designs with two independent tools: a slicer for the support in AM and a tool-path simulation for CNC machining.

\begin{table}[pos=htbp]
\caption{Support volume generated by a slicer (PrusaSlicer 2.8.1) for the 150 AM designs per grid, counted in the same region as the support measure (outside the boundary-condition regions and above the 4\,mm platform zone), compared with the support measure of Section~\ref{sec:am_loss}.}
\label{tab:slicer}
\centering
\begin{tabular}{@{}lrrrr@{}}
\toprule
 & \multicolumn{3}{c}{Slicer support volume} & Support measure \\
 & reduction, median (\%) & reduction, mean (\%) & reduced by $\ge 90\%$ & reduction, mean (\%) \\
\midrule
$Grid=1$ & 85.3 & 68.4 & 53 & 92.0 \\
$Grid=3$ & 88.8 & 72.9 & 57 & 96.5 \\
$Grid=5$ & \textbf{89.6} & \textbf{75.2} & \textbf{70} & \textbf{98.1}  \\
\bottomrule
\end{tabular}
\end{table}

All initial and optimized AM designs were sliced with PrusaSlicer 2.8.1 (automatic support for surfaces inclined less than $45^\circ$ from the build platform, including support that rests on the part; layer height 0.3\,mm), and the support volume was taken from the generated G-code in the same region as the support measure.
The slicer confirms that the optimization removes most of the support (Table~\ref{tab:slicer}) and that $Grid=3$ and $Grid=5$ remove more of it than $Grid=1$ on the same brackets (mean paired difference of 4.5 and 6.7 percentage points; Wilcoxon $p = 0.004$ and 0.009), whereas $Grid=5$ and $Grid=3$ do not differ significantly ($p = 0.11$).
The amounts differ systematically: the support measure reaches zero for most designs, whereas the slicer still generates a small support (median of about 1,500\,mm$^3$, about 10\% of the median initial support) for small overhangs and rounded edges that the vertex-based measure does not resolve.
This remainder also explains the weak correlation between the relative reductions of the two measures (Spearman correlation 0.23): the measure is exactly zero for 80.7\% of the optimized designs, which leaves their order undetermined. The measure itself follows the support volume: the Spearman correlation is 0.97 for the 150 initial designs and for the absolute reductions over the 450 optimized designs, and 0.83 for the latter with the initial support volume held fixed; between two grids on the same bracket, the differences of the two quantities have the same sign in 117 of the 140 pairs in which the measure differs.
Because the proxy and the support volume must be distinguished when the grids are compared, the success criterion was also evaluated on the support volume, with a remaining volume of at most 3,000\,mm$^3$ (117, 136, and 142 feasible designs for $Grid = 1, 3, 5$) and with a relative reduction of at least 80\% (84, 99, and 105) and 90\% (51, 56, and 69). Compared with the single latent vector, $Grid=5$ gives more successful designs under all three criteria ($p \le 0.002$), and $Grid=3$ under the first two ($p \le 0.004$; at 90\%, $p = 0.50$). Between the two latent grids, $Grid=5$ exceeds $Grid=3$ under the first and the third criterion ($p = 0.031$ and 0.004; at 80\%, $p = 0.070$).
The support measure therefore indicates the support that the optimization removes and the order of the grids, but not the amount of support that a slicer generates.

\subsubsection{Machinability from a Tool-Path Simulation}
\label{sec:cam}

\begin{table}[pos=htbp]
\caption{Verification of the CNC designs with a tool-path simulation and a finer grid of the tool check ($128^3$: spacing of about 1.6\,mm; $256^3$: about 0.8\,mm). Successful: no violating vertex under the judging grid, $\Delta V \le 5\%$, and interfaces preserved. Simulation: OpenCAMLib drop-cutter with a ball-end mill of radius 1\,mm from $+z$ and $-z$; a design passes if the unmachinable area is at most 2\,mm$^2$.}
\label{tab:cam}
\centering
\begin{tabular}{@{}lccc@{}}
\toprule
 & $Grid=1$ & $Grid=3$ & $Grid=5$ \\
\midrule
\multicolumn{4}{@{}l}{\textit{Optimized with the $128^3$ grid}} \\
\quad Successful, judged with $128^3$ & 75 & 84 & \textbf{94} \\
\quad Pass the simulation, interfaces preserved & 81 & 87 & \textbf{97} \\
\quad Successful, judged with $256^3$ & 65 & \textbf{67} & 64 \\
\multicolumn{4}{@{}l}{\textit{Optimized with the $256^3$ grid}} \\
\quad Successful, judged with $256^3$ & 70 & 85 & \textbf{87} \\
\quad Pass the simulation, interfaces preserved & 82 & \textbf{94} & 93 \\
\bottomrule
\end{tabular}
\end{table}

The CNC checker detects undercuts and tool collisions on the SDF grid with a spacing of about 1.6\,mm.
Its decisions were compared with a tool-path simulation with OpenCAMLib, in which a ball-end mill of radius 1\,mm is dropped onto every design from $+z$ and from $-z$ on a grid of cutter locations with a spacing of 0.1\,mm.
A column is unmachinable if more than 1.25\,mm of material remains, which excludes the fillets that a ball-end mill leaves in concave corners, and a design passes if the unmachinable area is at most 2\,mm$^2$, a value below the cross-section of the tool ($\pi$\,mm$^2$).
The boundary-condition regions are excluded as in the checker, and the minimum thickness is not part of this check.

The simulation confirms the decisions of the checker: of the 305 designs that the checker judges manufacturable, 290 (95.1\%) also pass the simulation; with a threshold of 1, 3, or 5\,mm$^2$ instead of 2\,mm$^2$, the share is 79.7, 98.0, or 99.7\%.
The remaining 15 designs contain small, deep pockets of the size of one or two cells of the SDF grid, which the checker does not detect.
The disagreement in the other direction is more frequent (40, 28, and 23 designs that the checker rejects pass the simulation), so the checker is the stricter of the two. Judged by the simulation together with the interfaces, the grids keep the order of the checker (Table~\ref{tab:cam}; $Grid=5$ against $Grid=1$: 20 against 4, $p = 0.002$), and this advantage of $Grid=5$ holds for thresholds from 1 to 5\,mm$^2$ ($p \le 0.023$).

\paragraph{Sensitivity to the resolution of the detection.}
The spacing of the SDF grid (about 1.6\,mm) is coarse relative to the tool radius of 1\,mm, so the designs are also judged with the tool check on a $256^3$ grid, and a second set of designs is optimized with the $256^3$ grid in the tool module (Table~\ref{tab:cam}).
The agreement with the simulation remains comparable (94.2\% for the $256^3$ runs), so the pockets that the checker misses are not explained by the spacing of the grid alone.
When designs optimized with the $128^3$ grid are judged with the $256^3$ grid, fewer are accepted and the grids do not differ; the designs that change their status retain a median of two violating vertices out of about 20,000, because the optimization stops at the decision boundary of the detection that drives it.
When the optimization and the judgment use the same grid, the advantage of $Grid=3$ and $Grid=5$ over $Grid=1$ is recovered ($p = 0.004$ and $p < 10^{-3}$), and the simulation, which uses neither grid, also gives more successful designs for both latent grids than for $Grid=1$.
The comparison between the latent grid and the single latent vector thus holds when the optimization and the judgment use the same resolution, whereas the reported rates are tied to the discretization of the checker.

\paragraph{Practical reliability of the modules.}
The modules are differentiable signals that steer the optimization toward manufacturable geometry, and their decisions agree with the independent tools on the advantage of the latent grid over the single latent vector. They do not replace process planning: the checker misses small, deep pockets, and the support measure does not give the amount of support that a slicer generates. The final design is therefore to be verified with a slicer or CAM software, as is done here for all designs.

\subsection{Computational Cost}
\label{sec:cost}

The number of design variables is $128\,G^3$ (128, 3,456, and 16,000 for $Grid = 1, 3, 5$).
The cost of an iteration is dominated by Marching Cubes, the surrogate, and the ray casts of the detection modules, which do not depend on $G$.
With four optimizations sharing one RTX 4090, an iteration takes a median of 3.8 to 3.9\,s for every grid in the CNC study and 3.5\,s in the AM study, and a design takes a median of 12.6, 9.8, and 8.9 minutes for $Grid = 1, 3, 5$ in the CNC study (over the 120 brackets with timing logs) and 11.8, 12.1, and 11.2 minutes in the AM study.
Most of this time is spent on improving the performance after the constraints have been met: in the 89, 98, and 104 of the 150 CNC runs that find a feasible iterate, the first one occurs after about 1.4, 0.8, and 1.0 minutes (median iteration 22, 13, and 16).
The peak GPU memory of a single optimization, measured for two brackets, was 1.7 and 2.2\,GB and the same for the three grids to within 2\,MB. In these measurements, the latent grid therefore increased the number of design variables from 128 to 16,000 without a measurable increase of the time per iteration or of the memory.
With four optimizations sharing one 24\,GB GPU, roughly 20 to 30 designs are processed per GPU-hour, which is suited to revising existing designs in batches or overnight but too slow for interactive editing.
The time could be reduced by updating the detection masks every few iterations, by evaluating Marching Cubes and the tool check on a coarse grid in the early iterations and refining them only near the surface or near violations, by replacing the ray-casting detection with learned accessibility predictors \cite{zhong2025deepmill}, or by refining the latent grid adaptively where violations persist; these measures were not tested here.

\section{Discussion}
\label{sec5}

\subsection{How the Latent Grid Changes the Design}
\label{sec:mechanism}

\begin{figure}[pos=htbp]
    \centering
    \begin{subfigure}{0.32\textwidth}\includegraphics[width=\textwidth]{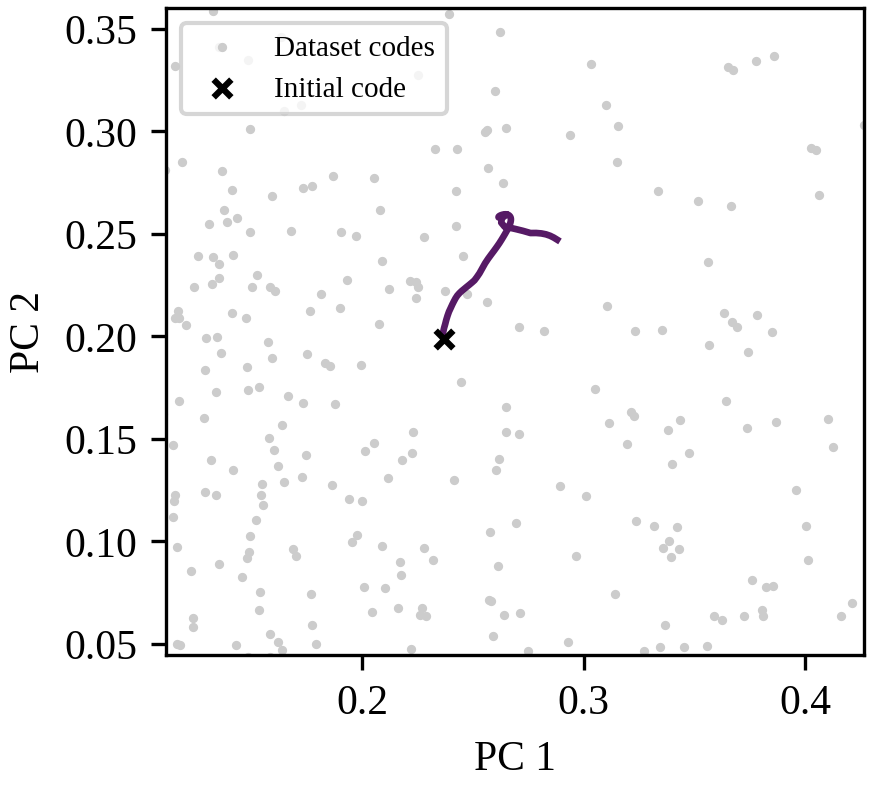}\caption{$Grid=1$}\label{fig:pca1}\end{subfigure}
    \hfill
    \begin{subfigure}{0.32\textwidth}\includegraphics[width=\textwidth]{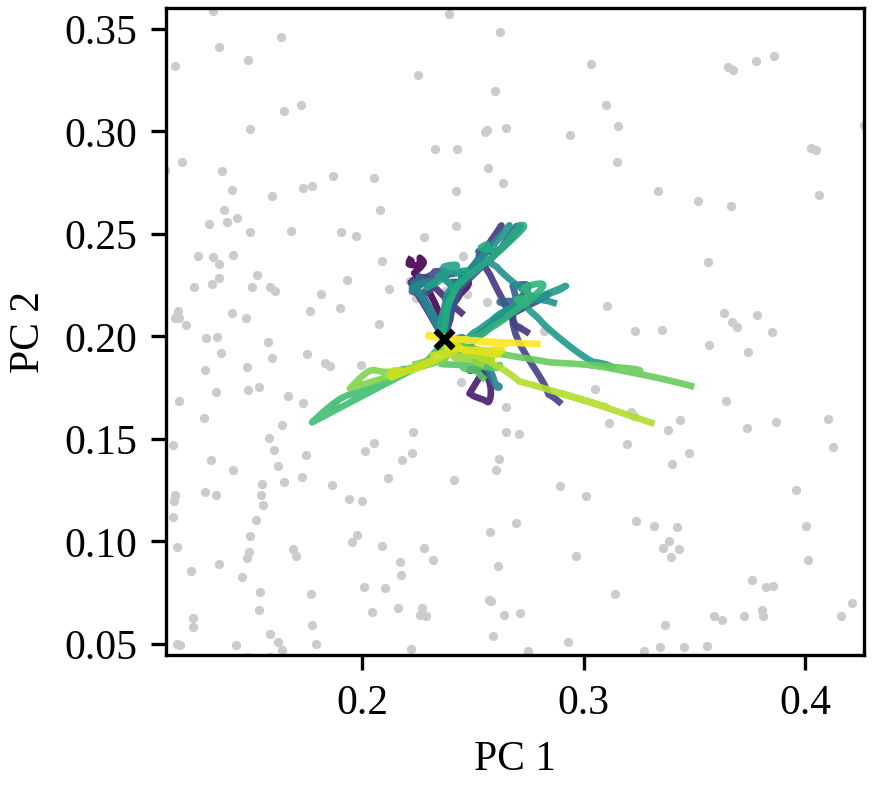}\caption{$Grid=3$}\label{fig:pca3}\end{subfigure}
    \hfill
    \begin{subfigure}{0.32\textwidth}\includegraphics[width=\textwidth]{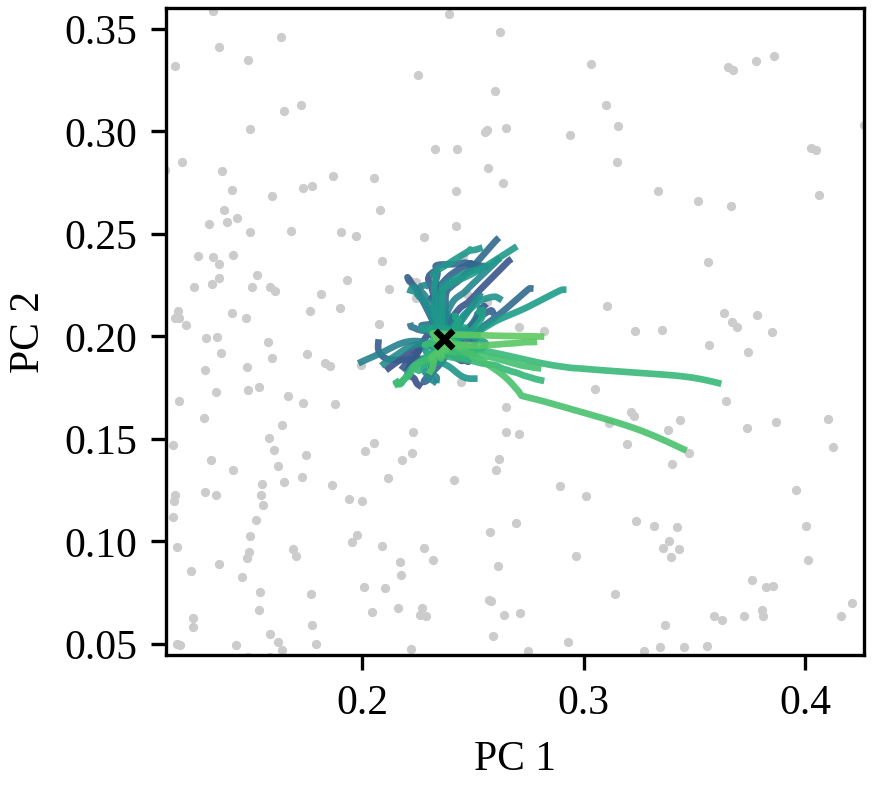}\caption{$Grid=5$}\label{fig:pca5}\end{subfigure}
    \caption{Trajectories of the latent vectors during the CNC optimization of Sample 1 (Figure~\ref{fig:exp_results}), projected onto the first two principal components of the dataset codes (gray; 19.3\% and 12.8\% of the variance). Each line is one latent vector of the grid, from the initial code (cross) to the selected iterate.}
    \label{fig:lc_traj}
\end{figure}

\begin{figure}[pos=htbp]
    \centering
    \begin{subfigure}{0.49\textwidth}\includegraphics[width=\textwidth]{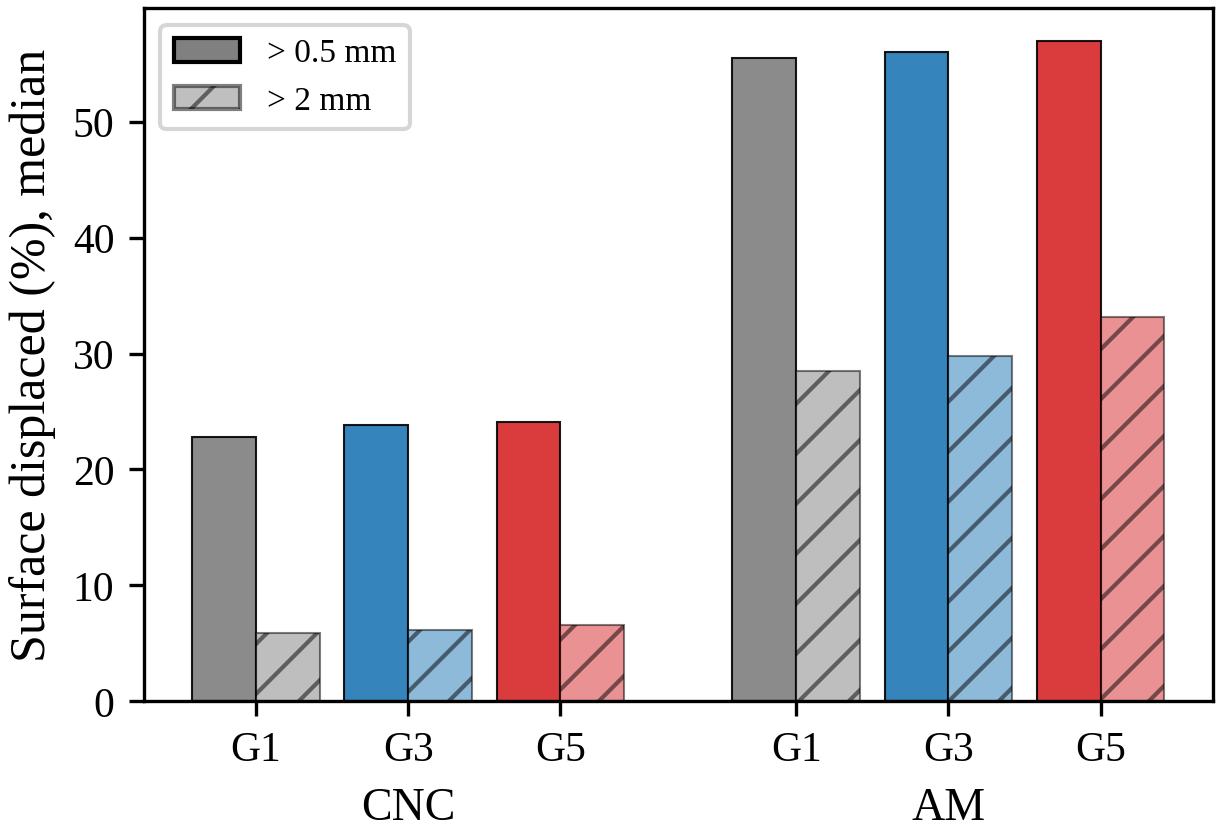}\caption{Surface displaced}\label{fig:mech_disp}\end{subfigure}
    \hfill
    \begin{subfigure}{0.43\textwidth}\includegraphics[width=\textwidth]{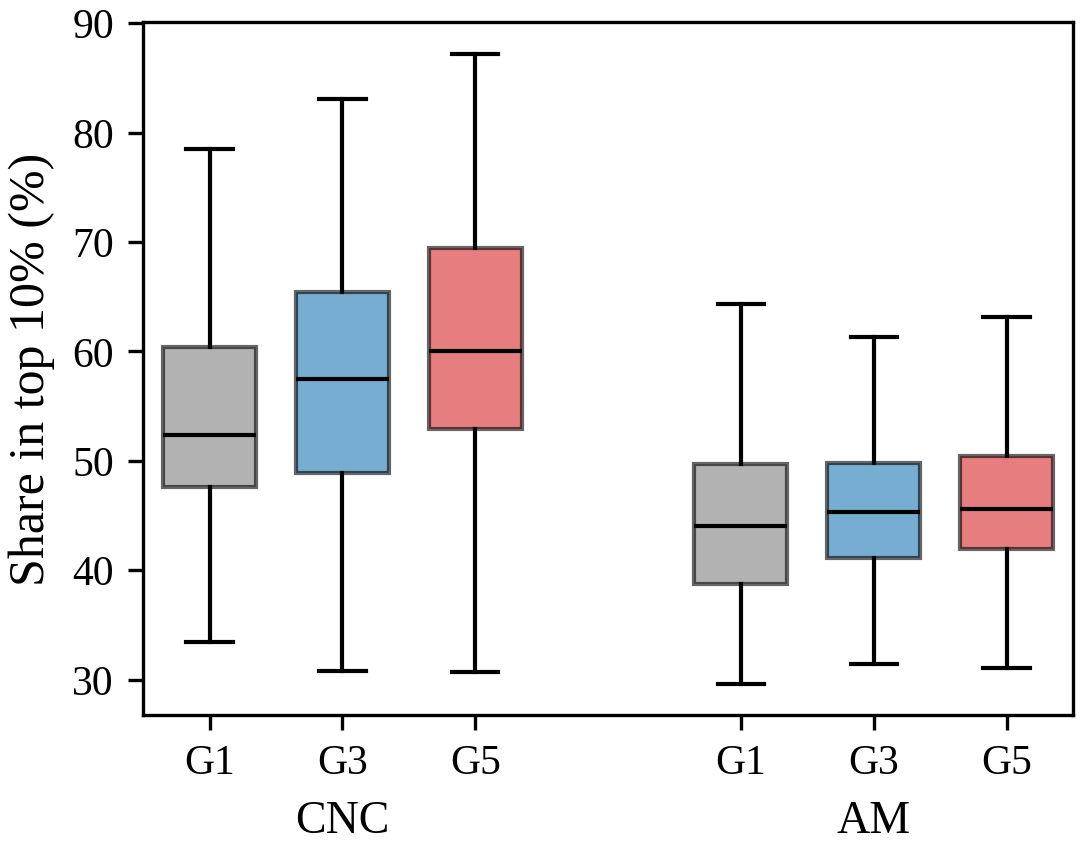}\caption{Concentration of the change}\label{fig:mech_conc}\end{subfigure}
    \caption{Geometric change of the selected designs relative to the initial design over all 150 brackets. (a) Median fraction of the surface displaced by more than 0.5\,mm and 2\,mm. (b) Share of the total displacement carried by the 10\% most-displaced part of the surface.}
    \label{fig:heatmap}
\end{figure}

The grid changes how the optimizer can respond to a violation.
With a single latent vector, every update moves the whole shape, so that resolving a violation in one region can also change regions that were already satisfactory.
With a grid, the gradient of a violation reaches only the latent vectors of the cells around it (Eq.~(\ref{eq:chain})), and the update concentrates on a few vectors (Figure~\ref{fig:lc_traj}): at $Grid=5$, the tenth of the vectors that move most accounts for 33\% of the total path in the CNC study and 35\% in the AM study.
This concentration in the latent space does not mean that less of the surface is changed (Figure~\ref{fig:heatmap}): the finer grids change slightly more of the surface, and for all grids the mean deviation within 10\,mm of the initial violations is about four times that elsewhere.
The grid therefore does not confine the change to a smaller area; it allows different regions to change in different ways, for example to fill an undercut in one region and to stiffen another with the remaining volume budget (Samples 2 and 3 in Figure~\ref{fig:exp_results}).
The spatial partition thus does two things: it increases the design freedom, and it lets the gradients of the surrogate and of the manufacturing modules act on the latent vectors of the regions that have to change. The ablations of Section~\ref{sec:ablation} relate the gain in the number of successful designs to the first.

{%

\begin{table}[pos=htbp]
\caption{Successful designs (\%) by the difficulty of the initial design. CNC: manufacturable with interfaces preserved; AM: feasible with the support measure reduced by at least 90\%. Finer vs.\ coarser: brackets successful only with the finer against only with the coarser grid (McNemar $p$), for $Grid=5$ against $Grid=1$ (CNC) and $Grid=3$ against $Grid=1$ (AM). Post hoc comparisons.}
\label{tab:strata}
\centering
\begin{tabular}{@{}llrrrrl@{}}
\toprule
 & Initial design & $n$ & $Grid=1$ & $Grid=3$ & $Grid=5$ & Finer vs.\ coarser \\
\midrule
CNC & Few violating vertices ($\le 10$) & 49 & 93.9 & 93.9 & \textbf{98.0} & 2 : 0  \\
 & Intermediate & 51 & 41.2 & 51.0 & \textbf{60.8} & 13 : 3 (0.02)  \\
 & Many violating vertices ($> 601$) & 50 & 16.0 & 24.0 & \textbf{30.0} & 7 : 0 (0.016)  \\
 & All three rules violated & 87 & 21.8 & 31.0 & \textbf{39.1} & 18 : 3 (0.001)  \\
\midrule
AM & Little initial support & 50 & 96.0 & \textbf{100} & \textbf{100} & 2 : 0  \\
 & Much initial support & 50 & 58.0 & 80.0 & \textbf{90.0} & 11 : 0 ($< 10^{-3}$)  \\
 & Thermal bottleneck initially & 78 & 64.1 & 85.9 & \textbf{93.6} & 18 : 1 ($< 10^{-3}$)  \\
\bottomrule
\end{tabular}
\end{table}

\begin{figure}[pos=htbp]
    \centering
    \begin{subfigure}[t]{0.54\textwidth}\centering\includegraphics[width=\textwidth]{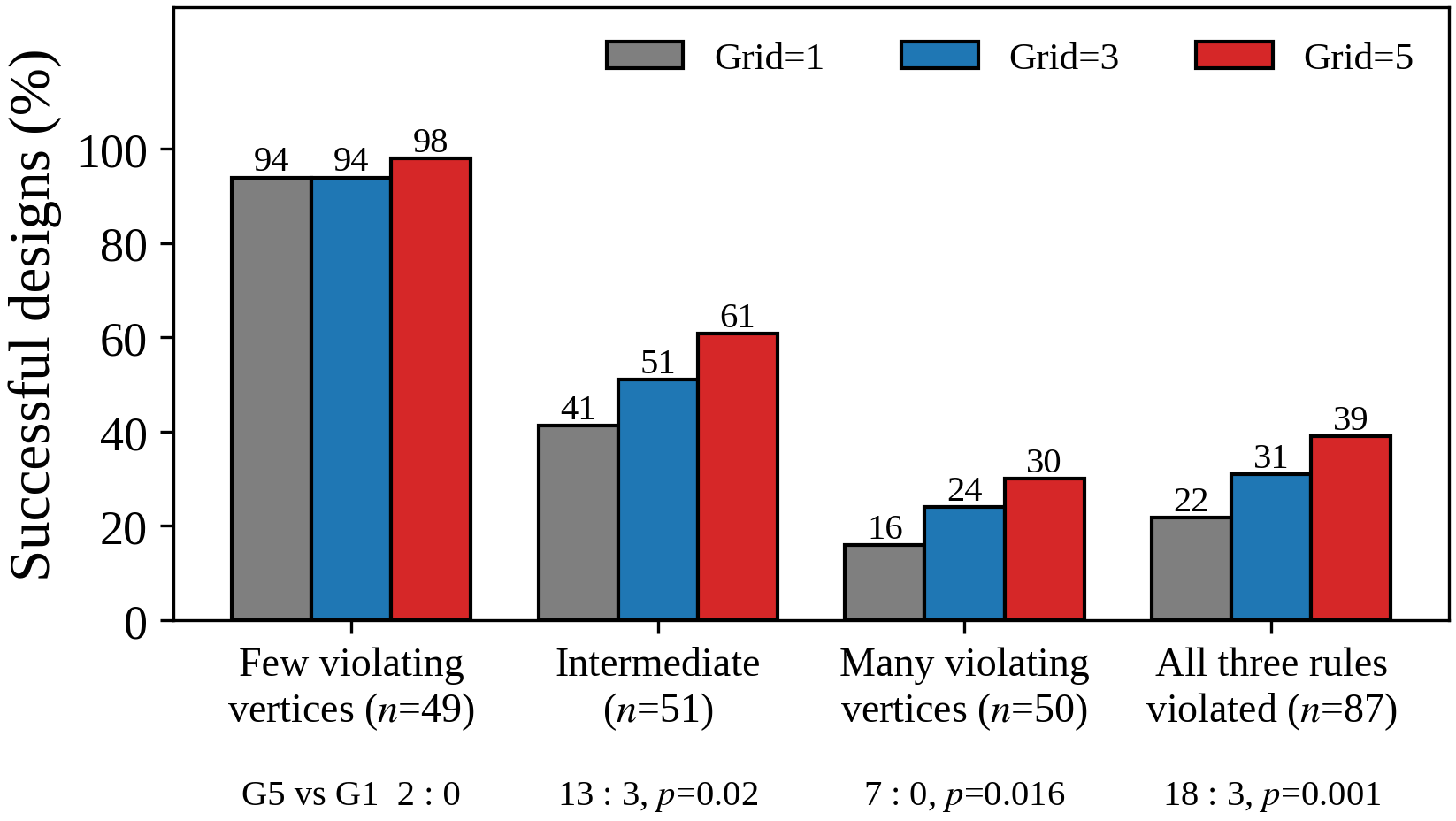}\caption{CNC}\label{fig:strata_cnc}\end{subfigure}\hfill
    \begin{subfigure}[t]{0.43\textwidth}\centering\includegraphics[width=\textwidth]{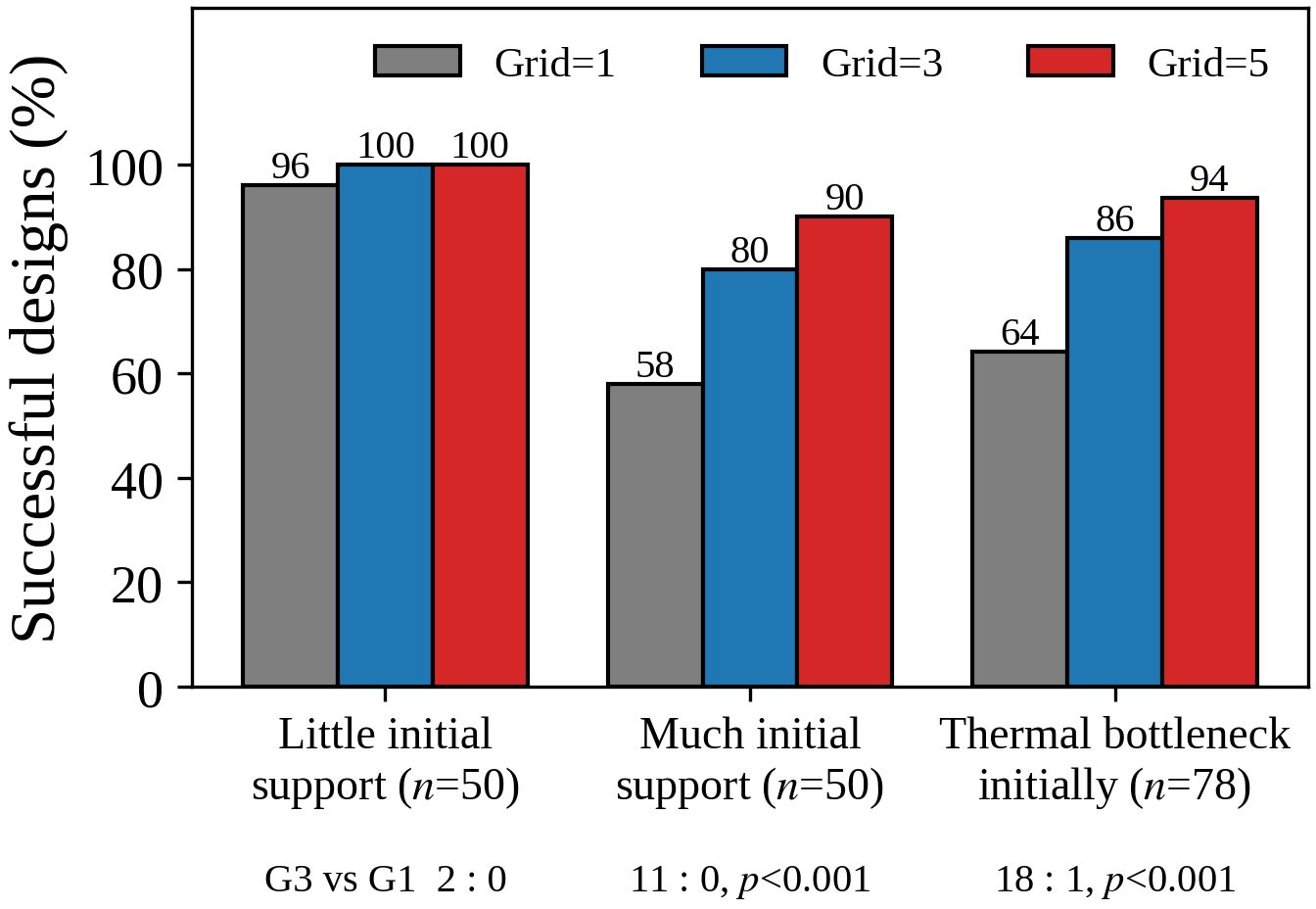}\caption{AM}\label{fig:strata_am}\end{subfigure}
    \caption{Successful designs by the difficulty of the initial design (Table~\ref{tab:strata}). Below each group: brackets that are successful only with the finer against only with the coarser setting (McNemar test), for $Grid=5$ against $Grid=1$ in (a) and $Grid=3$ against $Grid=1$ in (b).}
    \label{fig:strata}
\end{figure}

How much design freedom is needed depends on how difficult the initial design is (Table~\ref{tab:strata}, Figure~\ref{fig:strata}).
Brackets with few violations are solved by all grids, including the single vector, and the benefit of the grid is concentrated on the difficult brackets, those with many violating vertices or with all three rules violated.
In AM, the pattern is the same, and the additional benefit of $Grid=5$ over $Grid=3$ appears for the brackets in which support has to be removed while a thermal bottleneck is resolved (6 against 0 brackets, $p = 0.031$).
Even the finest grid solves only about a third of the most difficult CNC brackets, so the grid extends, but does not remove, the limits of the approach.

These results give a guideline for choosing the resolution: since finer grids add no measurable computational cost within the tested range, the resolution can be selected primarily according to the difficulty of the task.
A single latent vector is usually sufficient if the initial design violates a single rule in a small region (of the order of ten violating vertices), and $Grid=3$ or higher should be used if the violations are extensive or several rules are violated at once.
$Grid=5$ is preferable when further requirements have to be met together with the manufacturing rules, such as the preservation of the interfaces in the CNC study or the thermal bottlenecks in the AM study, although its advantage over $Grid=3$ is a tendency.
More freedom has to be accompanied by engineering constraints that protect what must not change: without the interface term, $Grid=5$ deforms the interfaces most and yields most of the severely degraded designs.
}

\subsection{Validity of the Decoded Field under a Spatially Varying Latent Code}
\label{sec:validity}

The decoder was trained with one latent code per shape, whereas SLIM evaluates it with a code that varies in space.
Three properties keep the decoded field meaningful.
First, at every point the interpolated code is a convex combination of grid vectors (Eq.~(\ref{eq:trilinear})).
The interpolated codes thus lie within the convex hull of the grid vectors; this does not guarantee that they lie in a region of trained codes, since the distribution of trained codes need not be convex.
Second, the Lipschitz regularization bounds the change of the decoded field per unit change of the latent code, so that a code that varies slowly in space produces a field that varies slowly in addition to the variation due to $\textbf{x}$.
Third, within a cell the code varies trilinearly and thus smoothly with $\textbf{x}$, so the spatial gradient of the field has an additional term $\partial F / \partial \textbf{z} \cdot \partial \textbf{z} / \partial \textbf{x}$, which is small when the code differences between neighboring grid vertices are small compared with the cell size.
These arguments do not guarantee a valid SDF, because the decoder has never seen spatially varying codes during training, so the validity of the optimized fields is checked empirically on 30 randomly chosen brackets of each study.
For the initial designs and the optimized designs of $Grid = 1, 3, 5$, the field is evaluated on the extracted surface and 0.5, 1, and 2\,mm inside and outside of it.
The gradient norm remains close to one.
The median Eikonal residual $|\|\nabla_{\textbf{x}} F\| - 1|$ is 0.017 for the initial designs and 0.018, 0.019, and 0.020 for the CNC designs of $Grid = 1, 3, 5$ (0.023, 0.024, and 0.027 for AM), and its 95th percentile grows from 0.07 to 0.11 (CNC) and 0.19 (AM) at $Grid = 5$.
The direction of the field gradient agrees with the normals of the extracted mesh (median angle 1.8 to 1.9$^\circ$ for all grids, as for the initial designs), and the sign of the field agrees with the inside/outside test of the mesh at more than 99.9\% of the points 1\,mm inside and outside the surface.
The spatially varying code thus increases the deviation from the Eikonal condition slightly, mostly at a few points, but leaves the field a consistent signed distance near the surface, which justifies the use of the unit normal in Eq.~(\ref{eq:ift}).

The same arguments bear on artifacts at cell boundaries.
The latent field is continuous across cell faces, but its derivative is not, so the decoded surface can in principle show creases along cell boundaries.
To test for such creases, the mean dihedral angle between adjacent faces of the evaluated meshes was compared between edges within 1.5\,mm of an interior cell face of the grid and edges farther than 5\,mm from it.
The surfaces are not sharper near the cell faces: for $Grid=5$, the difference between the two regions is the same as for the initial designs at the same locations (median difference $-0.02^\circ$ for CNC and $+0.05^\circ$ for AM; Wilcoxon $p \ge 0.38$), and for $Grid=3$ the surface near the cell faces is even slightly smoother.
Stress concentrations that such features could cause would not necessarily be captured by the surrogate, which is one reason for the FE verification.

These measurements also describe in what sense the optimization extrapolates. The shape model was trained on brackets generated without regard to manufacturing: of the 150 evaluated designs, 7 satisfy the three machining rules initially, whereas 92 to 107 of the optimized designs do (Table~\ref{tab:largescale}). The optimized designs thus have a property that is rare in the training data, while they stay close to it geometrically (a mean surface change of about 0.5\,mm in the CNC study) and their fields remain consistent signed distances. This can be interpreted as semantic extrapolation: the learned prior provides geometrically plausible designs, while explicit manufacturing guidance enables the acquisition of an engineering property that is rarely represented in, and not explicitly learned from, the training data.

\subsection{Generalizability to Other Manufacturing Processes and Tools}
\label{sec:generalizability}

Two kinds of generalization are relevant.
The first concerns manufacturing processes.
The AM study replaces the CNC modules with support, post-machining access, and thermal-bottleneck modules and leaves the latent grid, the surrogate, the IFT pathway, and the optimizer unchanged; only a few procedure settings (the weights of the objective, the decay of the volume multipliers, and the early-stopping patience) are adapted.
The support module is a vertex penalty like the thickness module, and the other two are SDF-point penalties like the carving term.
The IFT pathway does not depend on the manufacturing rule: it requires only that a module provide either SDF-point penalties or vertex penalties.
Other processes can be addressed in the same way, for example draft angles for injection molding or parting-direction visibility for casting.

The second concerns tools.
The tool module evaluates collisions as a comparison between the SDF and the tool radius at points on the tool axis (Eq.~(\ref{eq:tool_collision})).
A tapered end mill is represented by a radius that grows along the axis, $F(\textbf{p}_{ik}) < r(a_k) - \tau_{\text{tool}}$, and the carving penalty becomes $\text{ReLU}(r(a_k) - F(\textbf{p}_{ik}))^2$.
A T-slot cutter has a disk-shaped head wider than its shank; its head can be represented by several sample points around the axis at the head height, each tested against the head thickness.
In both cases only the detection geometry changes, not the gradient pathway.
Undercuts that are intended to be machined with such tools would also have to be exempted from the undercut module.

\section{Conclusion}\label{sec6}

This study presented SLIM, a framework for manufacturable shape optimization that treats the latent code of a pretrained implicit shape model as a spatial variable.

Replacing a single global latent code with a trilinearly interpolated grid of local latent codes turns the code of a pretrained decoder into a field of design variables, each tied to a region of the part. The optimization starts exactly from the input design, and the gradients of the objective and of the manufacturing rules act on the latent vectors of the regions that have to change, so that one region can be filled while another is stiffened. The number of design variables grows from 128 to 16,000 without retraining the decoder and without a measurable increase of the cost per iteration.

Manufacturing rules are detected by geometric checks that are not differentiable. SLIM converts each detection into differentiable penalties: SDF-point penalties act on the implicit field directly, and vertex penalties on the extracted mesh reach the latent grid through the implicit function theorem. Manufacturability is thereby optimized by gradient descent together with the structural performance predicted by a surrogate, within one objective and under a volume budget. On 150 brackets, the latent grid raised the fraction of CNC designs that are manufacturable with preserved interfaces from 50.0\% to 62.7\% while improving the predicted performance, and the designs that did not become manufacturable retained only a small fraction of their initial violations.

The manufacturing modules are independent of the learned shape prior. Replacing the CNC modules with support, post-machining access, and thermal-bottleneck modules transferred the same decoder, surrogate, and optimizer to AM, where 96.0\% of the designs became feasible with the support measure reduced by at least 90\%. Independent tools, a tool-path simulation for CNC and a slicer for AM, confirm the advantage of the latent grid over the single latent vector.

The shape model was trained on brackets designed without regard to manufacturing, of which only 7 of the 150 evaluated ones satisfied the three machining rules. Guided by explicit manufacturing rules, the optimization produced designs that satisfy them while remaining geometrically close to the training data. A learned shape prior can thus be steered toward an engineering property that it has not learned, which is a semantic extrapolation beyond the data rather than a reproduction of it.

An enlarged design space has to be accompanied by engineering constraints. Where the search departs far from the initial geometry, the surrogate can be exploited; an interface term and a bound on the removal of material prevent most such designs, the spread of a surrogate ensemble identifies them, and targeted FE verification completes the optimization.

The limitations of this study also indicate the directions of future work.
The evaluation is restricted to one part family, one load case, and one structural measure, and the manufacturing modules use fixed tools and machining directions; further part families, processes, and tools are natural extensions.
The detection parts of the modules are not differentiable, are tied to the resolution of the SDF grid, and are geometric proxies that do not replace a slicer or CAM software, and the decoder is used outside its training regime when the latent code varies in space; these properties are checked empirically rather than guaranteed.
The structural performance is predicted by a surrogate whose errors grow where the search departs from the training geometries. A multi-fidelity surrogate, which corrects the fast model with a few high-fidelity analyses, would keep the prediction reliable along the search and lead the optimization to valid shapes quickly.
The design freedom is defined here by a uniform grid, which also allocates latent vectors to empty or simple regions. This is one of several possible ways of defining the degrees of freedom of a latent shape model; adaptive grids, partitions that follow the structure of the part, or other parameterizations of the latent field could place the freedom where it is needed.
Most importantly, the optimized designs are implicit fields and meshes rather than CAD models, so their dimensions cannot be specified or annotated directly. Converting them into parametric CAD models, with features and dimensions that can be toleranced and drawn, is the step that would bring such designs into engineering practice.

\section*{Declaration of competing interest}
The authors declare that they have no known competing financial interests or personal relationships that could have appeared to influence the work reported in this paper.

\section*{Funding}
This work was supported by grants from the Ministry of Science and ICT (GTL24033-000, N1026002, and RS-2025-25444634), the Ministry of Trade, Industry and Energy (RS-2025-02317327), the Ministry of Oceans and Fisheries (PET0050), and Korea Hydro \& Nuclear Power Co., Ltd. (No. 8-Tech-07).

\section*{Data availability}
The DeepJEB dataset used in this study is publicly available \cite{hong2025deepjeb}.
The implementation code and the optimized geometries developed for this study will be made available by the corresponding author upon reasonable request for non-commercial research use.

\section*{Declaration of generative AI and AI-assisted technologies in the manuscript preparation process}
During the preparation of this work the authors used Claude (Anthropic) to check the grammar and readability of the text. After using this tool, the authors reviewed and edited the content as needed and take full responsibility for the content of the published article.

\printcredits

\bibliographystyle{unsrtnat}

\bibliography{cas-refs}

\end{document}